\documentclass{article}

\PassOptionsToPackage{noend}{algorithmic}

\usepackage{microtype}
\usepackage{graphicx}
\usepackage{subcaption}
\usepackage{booktabs} 

\usepackage{hyperref}

\let\savedaddcontentsline\addcontentsline
    \usepackage[preprint]{icml2027}
\let\addcontentsline\savedaddcontentsline

\usepackage{amsmath}
\usepackage{amssymb}
\usepackage{mathtools}
\usepackage{amsthm}

\usepackage{bm,mathrsfs,dsfont,xfrac,pifont,wasysym,stmaryrd}
\SetSymbolFont{stmry}{bold}{U}{stmry}{m}{n}
\usepackage{thmtools,thm-restate}
\makeatletter
\@ifundefined{newcounteralias}{}{%
  \renewcommand\thmt@autorefsetup{%
    \@xa\def\csname\thmt@envname autorefname\@xa\endcsname\@xa{\thmt@thmname}%
  }%
}
\makeatother
\usepackage{array,multirow,tabularx,makecell}
\usepackage{enumitem,soul,xparse,verbatim,siunitx}
\usepackage{xcolor}
\usepackage[most]{tcolorbox}
\usepackage{tikz,pgf,ifthen,pgfplots}
\pgfplotsset{compat=1.18}
\usepackage{xurl}

\usepackage[table]{xcolor}

\usepackage[capitalize,noabbrev]{cleveref}

\Crefname{claim}{Claim}{Claims}
\Crefname{corollary}{Cor.}{Corollaries}
\Crefname{figure}{Fig.}{Figs.}
\Crefname{section}{Sec.}{Secs.}
\Crefname{equation}{Eq.}{Eqs.}
\Crefname{proposition}{Prop.}{Props.}
\Crefname{theorem}{Thm.}{Theorems}
\Crefname{lemma}{Lemma}{Lemmas}
\Crefname{definition}{Def.}{Definitions}
\Crefname{algorithm}{Alg.}{Algs.}
\Crefname{remark}{Remark}{Remarks}
\Crefname{assumption}{Assumption}{Assumptions}
\crefname{appendix}{appendix}{appendices}
\Crefname{appendix}{Appendix}{Appendices}

\theoremstyle{plain}
\newtheorem{theorem}{Theorem}
\newtheorem{proposition}{Proposition}
\newtheorem{lemma}{Lemma}
\newtheorem{corollary}{Corollary}

\theoremstyle{definition}
\newtheorem{definition}{Definition}

\newtheorem{example}{Example}

\theoremstyle{remark}

\usepackage[textsize=tiny]{todonotes}

\def\*#1{\mathbf{#1}}

\newcommand{\ctf}{\textsc{ctf}}

\newcommand{\IDP}{\textsc{IDP}}
\newcommand{\ctfIDPc}{\textsc{ctfIDPc}}
\newcommand{\ctfIDP}{\textsc{ctfIDP}}

\newcommand{\Pa}{\mathtt{Pa}}

\newcommand{\De}{\mathtt{De}}

\newcommand{\An}{\mathtt{An}}

\newcommand{\Ch}{\mathtt{Ch}}

\newcommand{\Poss}{\mathtt{Poss}}
\newcommand{\mf}[1]{\mathbf{#1}}
\newcommand{\mc}[1]{\mathcal{#1}}

\newcommand{\pc}{\mathsf{pc}}
\newcommand{\cc}{\mathsf{cc}}

\newcommand{\Bern}{\mathtt{Bern}}

\newcommand{\indicate}{\mathds{1}}
\newcommand{\adj}{\mathtt{Adj}}
\newcommand{\Adj}{\mathtt{Adj}}
\newcommand{\Bu}{\mathtt{Bu}}

\newcommand{\True}{\textsf{\small True}}
\newcommand{\False}{\textsf{\small False}}

\newcommand{\FAIL}{\textsf{\small FAIL}}

\newcommand{\zero}{\textsc{zero}}
\newcommand{\Identify}{\textsc{Identify}}

\newcommand{\cutReduce}{\textsc{cut-reduce}}

\newcommand{\cedge}{\mathrel{\!\circ \!\! - \!\! \circ\!}}

\newcommand{\caedge}{\mathrel{\!\circ \!\! - \!\!\ast\!}}
\newcommand{\acedge}{\mathrel{\!\ast \!\! - \!\!\circ\!}}

\newcommand{\cdedge}{\mathrel{\!\circ \!\! \to}}

\newcommand{\daedge}{\mathrel{\gets \!\! \ast\!}}
\newcommand{\adedge}{\mathrel{\!\ast \!\! \to}}

\newcommand{\ucedge}{\mathrel{- \! \circ \!}}

\newcommand{\bedge}{\leftrightarrow}

\newenvironment{talign*}
 {\let\displaystyle\textstyle\csname align*\endcsname}
 {\endalign}

\definecolor{darkblue}{rgb}{0.0, 0.0, 0.5}

\definecolor{betterred}{RGB}{228,26,28}
\definecolor{betterblue}{RGB}{55,126,184}
\definecolor{bettergreen}{RGB}{77,175,74}
\definecolor{betterpurple}{RGB}{152,78,163}
\definecolor{betterorange}{RGB}{255,127,0}
\definecolor{betteryellow}{RGB}{242,177,61} 
\definecolor{betterpink}{RGB}{218, 94, 156}

\definecolor{xgreen}{RGB}{77,175,74}
\definecolor{xblue}{RGB}{0,161,255} 
\definecolor{xred}{RGB}{242,46,95} 
\definecolor{xpurple}{RGB}{156,113,183}  

\definecolor{ftbglight}{RGB}{255,249,245}
\definecolor{ftbg}{RGB}{255,241,228}
\definecolor{ftbgdark}{RGB}{242,223,206}
\definecolor{ftbgdarker}{RGB}{252,208,177}
\definecolor{ftdarkgray}{RGB}{38,42,51}
\definecolor{ftgreen}{RGB}{12,118,128}
\definecolor{ftmagenta}{RGB}{204,20,82}
\definecolor{ftred}{RGB}{254,28,102}
\definecolor{ftblue}{RGB}{4,165,233}

\definecolor{dbpeach}{RGB}{254,175,164}
\definecolor{dbgreen}{RGB}{7,87,68}

\definecolor{lilight}{RGB}{252,250,246}
\definecolor{limid}{RGB}{232,230,224}
\definecolor{liblue}{RGB}{47,102,188}
\definecolor{lilightblue}{RGB}{222,230,240}
\definecolor{libeige}{RGB}{247,226,191}
\definecolor{ligray}{RGB}{90,104,120}

\usetikzlibrary{positioning,shapes,shapes.misc,arrows,calc,arrows.meta,fit, backgrounds,quotes,intersections,patterns,decorations.pathmorphing,decorations.pathreplacing,decorations.markings,tikzmark,shapes.geometric}
\tikzset{
  >={Latex[width=1.4mm,length=1.7mm]},
  font=\scriptsize,
  RR/.style={draw,circle,inner sep=0mm, minimum size=4.mm,font=\sffamily\scriptsize},
  intervened/.style={RR,draw=red,red,thin},
  AUX/.style={draw=none,inner sep=0mm,font=\sffamily\scriptsize},
  unobserved/.style={RR,fill=black!40,text=white,draw=black!40},
  every picture/.style=semithick,
  snakey/.style={decorate, decoration={snake,segment length=2mm, amplitude=.25mm,pre length=.5mm, post length=.5mm}},
  given/.style={fill=gray!50},
  ggiven/.style={RR,draw=bettergreen,thick,fill=bettergreen!50},
  regime/.style={rectangle,draw=betteryellow,very thick,draw=betteryellow,minimum size=2.5mm},
  transp/.style={regime,fill=betteryellow,minimum size=1mm,draw=none,inner sep=1mm},
  regime line/.style={draw=betteryellow, very thick},
  regime induced/.style={draw=betterpurple, very thick},
  oo/.tip={Circle[open,length=4.5pt,width=4.5pt]}
}

\usetikzlibrary{arrows.meta}
\makeatletter
\pgfarrowsdeclare{ast}{ast}
{
  \pgfutil@tempdima=2pt
  \advance\pgfutil@tempdima by.5\pgflinewidth
  \pgfarrowsleftextend{-\pgfutil@tempdima}
  \pgfarrowsrightextend{\pgfutil@tempdima}
}
{
  \pgfsetlinewidth{0.4pt}
  \pgfpathmoveto{\pgfqpoint{-2pt}{0pt}}
  \pgfpathlineto{\pgfqpoint{2pt}{0pt}}
  \pgfpathmoveto{\pgfqpoint{0pt}{-2pt}}
  \pgfpathlineto{\pgfqpoint{0pt}{2pt}}
  \pgfpathmoveto{\pgfqpoint{-1.5pt}{-1.5pt}}
  \pgfpathlineto{\pgfqpoint{1.5pt}{1.5pt}}
  \pgfpathmoveto{\pgfqpoint{-1.5pt}{1.5pt}}
  \pgfpathlineto{\pgfqpoint{1.5pt}{-1.5pt}}
  \pgfusepathqstroke
}
\makeatother

\def\centerarc[#1](#2)(#3:#4:#5){\draw[#1] ($(#2)+({#5*cos(#3)},{#5*sin(#3)})$) arc (#3:#4:#5);}

\pgfdeclarelayer{back}
\pgfsetlayers{background,back,main}

\makeatletter
\pgfkeys{%
  /tikz/on layer/.code={
    \def\tikz@path@do@at@end{\endpgfonlayer\endgroup\tikz@path@do@at@end}%
    \pgfonlayer{#1}\begingroup%
  }%
}
\makeatother

\renewcommand{\algorithmicensure}{\textbf{Return:}}

\allowdisplaybreaks 

\icmltitlerunning{Counterfactual Identification under Markov Equivalence}
\begin{document}
\twocolumn[
\icmltitle{Counterfactual Identification under Markov Equivalence}
\begin{icmlauthorlist}
    \icmlauthor{Min Woo Park}{snu}
    \icmlauthor{Sanghack Lee}{snu}
\end{icmlauthorlist}
\icmlaffiliation{snu}{Causality Lab, Seoul National University}
\icmlcorrespondingauthor{Sanghack Lee}{sanghack@snu.ac.kr}
\icmlkeywords{Causal inference, Markov equivalence class, counterfactual identification, partial ancestral graphs}
\vskip 0.3in
]
\printAffiliationsAndNotice{}

\begin{abstract}
Counterfactual identification asks whether the answer to a counterfactual query---a ``what if'' question about a hypothetical scenario---is uniquely determined by the available data and causal assumptions. Existing work provides complete counterfactual identification algorithms when the true causal diagram is known. However, observational causal discovery in the presence of latent confounding may provide only a Markov equivalence class (MEC) of the causal diagram, represented by a \textit{partial ancestral graph} (PAG). In this paper, we introduce a \textit{sound and complete} algorithm for identifying joint counterfactual queries from a PAG and a positive observational distribution in the absence of selection variables. We further extend our results to joint counterfactual queries conditioned on factual evidence. 

\end{abstract}

\section{Introduction}
\label{sec:introduction}
The Pearl Causal Hierarchy (PCH) provides a foundational framework for causal reasoning \citep{pearl2018book,bareinboim2022pearl}. The hierarchy formalizes three progressively richer modes of reasoning---``seeing'', ``doing'', and ``imagining''---which correspond to \textit{observational}, \textit{interventional}, and \textit{counterfactual} regimes.

\begin{example}[Natural direct effect of treatment]\label{ex: nde}
    A clinician may ask \textit{``How would a treatment change the probability of recovery if each patient's biomarker were held at the value it would have taken without treatment?''} Let $X$ denote treatment, $Z$ a biomarker, and $Y$ recovery, with $Y = 1$ indicating recovery. Let $x$ and $x'$ denote treatment and no treatment, respectively. This question concerns the natural direct effect (NDE) \citep{pearl2001direct,correa2025counterfactual}:
    $P(Y_{x,Z_{x'}} = 1) - P(Y_{x'} = 1)$. The nested counterfactual $Y_{x,Z_{x'}}$ describes recovery $Y$ under treatment $x$ while keeping the biomarker at its value under no treatment $Z_{x'}$. Thus, the NDE captures the effect of treatment that does not operate through the biomarker.

    The first layer of the PCH ($\mc{L}_1$) captures observational distributions such as $P(Y = 1 \mid x)$, the probability of recovery among patients who receive treatment $x$. The second layer ($\mc{L}_2$) concerns interventional distributions, such as $P(Y_x = 1)$, the probability of recovery if treatment were set to $x$, for example through a randomized experiment \citep{fisher1935design}. The third layer ($\mc{L}_3$) addresses counterfactual distributions, including the nested quantity $P(Y_{x,Z_{x'}}=1)$ appearing in the NDE.
\end{example}

Higher layers subsume lower layers, but lower-layer data alone do not generally determine higher-layer quantities; causal assumptions are also required \citep{ibeling2020probabilistic,bareinboim2022pearl}.

\begin{figure}[t]
  \centering
  \begin{subfigure}[b]{0.48\linewidth}
    \centering
    \begin{tikzpicture}[
      x=0.8cm,y=0.8cm,
      >={Latex[width=1.4mm,length=1.7mm]},
      line width=0.25mm,
      R/.style={draw=none,circle,inner sep=0mm,minimum size=4mm},
      D/.style={draw=none,font=\sffamily\tiny,inner sep=0pt,align=center}]
      \node[R] (B) at (0,2.2) {$B$};
      \node[R] (A) at (2,2.2) {$A$};
      \node[R] (X) at (0,0.95) {$X$};
      \node[R] (Z) at (2,0.95) {$Z$};
      \node[R] (Y) at (1,0) {$Y$};
      \node[D,anchor=north east,yshift=-1pt] at (X.south east) {(Treatment)};
      \node[D,anchor=north west,yshift=-1pt] at (Z.south west) {(Biomarker)};
      \node[D,anchor=south west,xshift=6pt, yshift=2pt] at (Y.south) {(Recovery)};
      \draw[->] (B) -- (X);
      \draw[dashed,<->] (A) to[bend right=20] (X);
      \draw[->] (A) -- (Z);
      \draw[->] (X) -- (Z);
      \draw[->] (X) -- (Y);
      \draw[->] (Z) -- (Y);
    \end{tikzpicture}
    \caption{Causal diagram}
    \label{fig:intro-causal-diagram_a}
  \end{subfigure}
  \hfill
  \begin{subfigure}[b]{0.48\linewidth}
    \centering
    \begin{tikzpicture}[
      x=0.8cm,y=0.8cm,
      >={Latex[width=1.4mm,length=1.7mm]},
      line width=0.25mm,
      R/.style={draw=none,circle,inner sep=0mm,minimum size=4mm},
      D/.style={draw=none,font=\sffamily\scriptsize,inner sep=0pt,align=center}]
      \node[R] (B) at (0,2.2) {$B$};
      \node[R] (A) at (2,2.2) {$A$};
      \node[R] (X) at (0,0.95) {$X$};
      \node[R] (Z) at (2,0.95) {$Z$};
      \node[R] (Y) at (1,0) {$Y$};
      \draw[{oo}->] (B) -- (X);
      \draw[{oo}->] (A) -- (X);
      \draw[->] (A) -- (Z);
      \draw[->] (X) -- (Z);
      \draw[->] (X) -- (Y);
      \draw[->] (Z) -- (Y);
    \end{tikzpicture}
    \caption{PAG}
    \label{fig:intro-causal-pag_b}
  \end{subfigure}
  \caption{\small The dashed bidirected edge represents an unobserved common cause.}
  \label{fig:intro-causal-pag}
\end{figure}

\textit{Causal effect identification} asks whether a query in $\mc{L}_2$ can be uniquely determined from $\mc{L}_1$ data and a causal diagram. Foundational work developed graphical conditions and complete algorithms for this task \citep{tian2002general,shpitser2006identification}. Subsequent work generalized the available data to collections of $\mc{L}_2$ distributions \citep{lee2019general,kivva2022revisiting}.

To answer queries in $\mc{L}_3$, \textit{counterfactual (\ctf) identification} must additionally account for outcomes under different interventions for the same individual. \citet{shpitser2008complete} developed complete algorithms assuming access to all $\mc{L}_2$ distributions. \citet{malinsky2019potential} established a complete procedure for conditional path-specific effects from $\mc{L}_1$ data, while \citet{correa2021nested} addressed counterfactual queries using all $\mc{L}_2$ distributions for selected target sets. More recently, \citet{raghavan2026counterfactual} extended identification to collections of physically realizable counterfactual distributions \citep{raghavan2025counterfactual,yang2025hierarchy}. These methods assume a known causal diagram. 

In practice, however, observational data alone may not determine one uniquely. Under standard causal discovery assumptions, conditional independences in the presence of latent confounding can instead determine a Markov equivalence class (MEC) represented by a \textit{partial ancestral graph} (PAG) \citep{richardson2002ancestral,ali2005towards,zhang2006causal,zhang2008a}. A PAG records shared edge marks, with circles indicating unresolved endpoints. Identification therefore requires an expression valid across all compatible causal models. For $\mc{L}_2$ queries, \citet{jaber2019causal} developed the complete \textsc{IDP} algorithm, and \citet{jaber2022causal} established a complete procedure for conditional $\mc{L}_2$ queries.

A natural next step is to extend this reasoning to counterfactual queries given a PAG. We ask whether a counterfactual query admits a single expression that uses only the observational distribution and is valid in every causal model compatible with the PAG. \Cref{tab:identification-comparison} compares the graphical assumptions, query types, and available data considered by existing identification algorithms and our approach.

\begin{table}[t]
  \centering
  \caption{\small Scope of related identification algorithms. Here, $\mf{Y}_\star$ and $\mf{Z}_\star$ denote counterfactual variables, possibly under different interventions. \textsc{PS-IDC} is restricted to counterfactuals under the same path intervention.}
  \label{tab:identification-comparison}
  \small
  \setlength{\tabcolsep}{3pt}
  \renewcommand{\arraystretch}{1.2}
  \begin{tabularx}{0.99\columnwidth}{
    c
    l
    >{\centering\arraybackslash}X
    c}
    \toprule
    \textbf{Graph}
      & \multicolumn{1}{c}{\textbf{Method}}
      & \textbf{Query type}
      & \textbf{Given data} \\
    \midrule
    \multirow{4}{*}{\makecell{Causal\\diagram}}
      & \textsc{IDC}$^{\ast}$
      & $P(\mf{Y}_\star {=} \mf{y} \mid \mf{Z}_\star {=} \mf{z})$
      & Full $\mc{L}_2$ \\
      & \textsc{PS-IDC}
      & $P(\mf{Y}_\star {=} \mf{y} \mid \mf{Z}_\star {=} \mf{z})$
      & $\mc{L}_1$ \\
      & \textsc{ctfID}
      & $P(\mf{Y}_\star {=} \mf{y} \mid \mf{Z}_\star {=} \mf{z})$
      & Selected $\mc{L}_2$ \\
      & \textsc{ctfIDu}$^{\text{+}}$
      & $P(\mf{Y}_\star {=} \mf{y})$
      & \mbox{Realizable $\mc{L}_{3}$} \\
    \midrule
    \multirow{4}{*}{PAG}
      & \textsc{IDP}
      & $P(\mf{Y}_\mf{x} {=} \mf{y})$
      & \multirow{4}{*}{$\mc{L}_1$} \\
      & \textsc{CIDP}
      & $P(\mf{Y}_\mf{x} {=} \mf{y} \mid \mf{Z}_\mf{x} {=} \mf{z})$\\
    \cmidrule(l){2-3} 
      & \mbox{{\ctfIDP{}} {\scriptsize(ours)}}
      & $P(\mf{Y}_\star {=} \mf{y})$
      \\
      & \mbox{{\ctfIDPc{}} {\scriptsize(ours)}}
      & $P(\mf{Y}_\star {=} \mf{y} \mid \mf{Z} {=} \mf{z})$\\
    \bottomrule
  \end{tabularx}
\end{table}

To illustrate this setting, we return to the treatment example above. \Cref{fig:intro-causal-diagram_a} shows a causal diagram with two additional observed variables: baseline health $A$ and prescribing preference $B$. The dashed bidirected edge represents an unobserved common cause of $A$ and $X$, creating confounding along $X \bedge A \to Z$. However, observational causal discovery (e.g., FCI \citep{spirtes2000causation,zhang2008b}) may recover only the PAG in \Cref{fig:intro-causal-pag_b}. Its circles leave unresolved whether the associations of $A$ and $B$ with treatment arise from causation, latent confounding, or both. Despite this uncertainty, the NDE is identifiable:
\begin{align*}
    \sum_{az} P(a) P(z \mid x',a) \Bigl[P(Y {=} 1 \mid x,z) - P(Y {=} 1 \mid x',z)\Bigr]. 
\end{align*}
The same expression holds in \textit{every} causal model compatible with the PAG. Thus, the NDE can be recovered without knowing which compatible causal diagram generated the data. Motivated by this example, we introduce an algorithm for identifying counterfactual queries from a PAG and a positive observational distribution in the absence of selection variables. Specifically, our contributions are as follows: 
\begin{itemize}
    \item We first provide five systematic query processing tools for counterfactual identification over a PAG. 
    
    \item We develop the {\ctfIDP} algorithm, which identifies a counterfactual quantity using observational data ($\mc{L}_1$), or returns {\FAIL} if the query is non-identifiable. We establish soundness and \textit{completeness} of {\ctfIDP} for unnested joint queries. 

    \item We extend identification to nested counterfactual queries and to joint counterfactual queries conditioned on factual evidence~({\ctfIDPc}). 
\end{itemize}
All omitted proofs are provided in \Cref{app:proofs}. 

\section{Preliminaries}
\label{sec:preliminaries}
Following standard conventions, capital letters denote variables, lowercase letters denote their realizations, and boldface letters denote sets of variables or their assignments. The domain of $X$ is denoted by $\Omega_X$, and $\Omega_{\mf{X}}=\bigtimes_{X\in\mf{X}}\Omega_X$. We write $P(\mf{x})$ as shorthand for $P(\mf{X}=\mf{x})$, and $\indicate\{\mf{X}=\mf{x}\}$ for the corresponding indicator. We use $\mf{x} \cap \mf{Z}$ and $\mf{x} \setminus \mf{Z}$ to retain only the values that $\mf{x}$ assigns to variables in $\mf{X} \cap \mf{Z}$ and $\mf{X}\setminus\mf{Z}$, respectively. 


\paragraph{Structural causal models.} We represent the system by a recursive \textit{structural causal model} (SCM) \citep{pearl:2k}, $\mc{S} = \langle \mf{U},\mf{V},\mc{F},P^{\mc{S}}(\mf{U}) \rangle$, where $\mf{V}$ is the set of observed endogenous variables and $\mf{U}$ is the set of latent exogenous variables. The functions $\mc{F} = \{f_V\}_{V \in \mf{V}}$ specify $v \gets f_V(\mf{pa}_V,\mf{u}_V)$, where $\mf{Pa}_V \subseteq \mf{V}\setminus \{V\}$ and $\mf{U}_V \subseteq \mf{U}$. Exogenous variables have no parents and are mutually independent. The same exogenous variable may appear in the structural equations of several observed variables. We consider all finite, non-empty observed domains containing the values specified in the query. We assume $P^{\mc{S}}(\mf{v}) > 0$ for every $\mf{v} \in \Omega_{\mf{V}}$ and exclude selection variables. We omit the superscript $\mc{S}$ when the model is clear. 

\paragraph{Causal diagrams and ancestral graphs.}
The full graphical representation of an SCM is a directed acyclic graph (DAG) on $\mf{U} \cup \mf{V}$, with an edge into each endogenous variable from every listed argument of its structural function. Latent projection \citep{verma1990equivalence} onto $\mf{V}$ yields a \textit{causal diagram} $\mc{G}$ \citep{pearl:95}. 

Ancestral projection \citep{zhang2008a} instead yields a \textit{maximal ancestral graph} (MAG) $\mc{M}$ on $\mf{V}$. In the absence of selection variables, a MAG contains directed ($\to$) and bidirected $(\bedge)$ edges. It is \textit{ancestral} if it has no directed cycles and, whenever $A \leftrightarrow B$ is present, neither endpoint is an ancestor of the other. It is \textit{maximal} if every pair of non-adjacent vertices can be m-separated by a subset of the remaining vertices. Here, a path is m-connecting given $\mf{Z}$ if every internal non-collider lies outside $\mf{Z}$ and every internal collider is an ancestor of a vertex in $\mf{Z}$; m-separation means that no such path exists. A collider is an internal vertex at which both adjacent path edges have arrowheads.

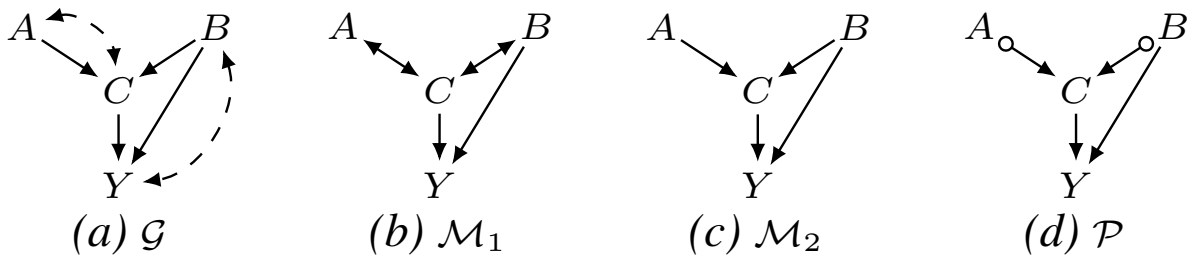
\begin{figure}[t]
  \centering
  \captionsetup[subfigure]{font=scriptsize,skip=1pt}
  \tikzset{prelimnode/.style={draw=none,circle,inner sep=0pt,
    minimum size=3mm,font=\scriptsize,text=black},
    prelimgraph/.style={x=0.8cm,y=1.05cm, line width=0.45pt,
      >={Latex[width=1mm,length=1.2mm]},draw=black},
    prelimcircle/.tip={Circle[open,length=3pt,width=3pt]}}
  \begin{subfigure}[b]{0.235\linewidth}
    \centering
    \begin{tikzpicture}[prelimgraph]
      \node[prelimnode] (A) at (0,1.2) {$A$};
      \node[prelimnode] (B) at (1.6,1.2) {$B$};
      \node[prelimnode] (C) at (0.8,0.8) {$C$};
      \node[prelimnode] (Y) at (0.8,0.2) {$Y$};
      \draw[->] (A) -- (C);
      \draw[->] (B) -- (C);
      \draw[->] (C) -- (Y);
      \draw[->] (B) -- (Y);
      \draw[dashed,<->] (A) to[bend left=50] (C);
      \draw[dashed,<->] (B) to[bend left=50] (Y);
    \end{tikzpicture}
    \caption{$\mc{G}$}
    \label{fig:prelim-causal}
  \end{subfigure}\hfill
  \begin{subfigure}[b]{0.235\linewidth}
    \centering
    \begin{tikzpicture}[prelimgraph]
      \node[prelimnode] (A) at (0,1.2) {$A$};
      \node[prelimnode] (B) at (1.6,1.2) {$B$};
      \node[prelimnode] (C) at (0.8,0.8) {$C$};
      \node[prelimnode] (Y) at (0.8,0.2) {$Y$};
      \draw[<->] (A) -- (C);
      \draw[<->] (B) -- (C);
      \draw[->] (C) -- (Y);
      \draw[->] (B) -- (Y);
    \end{tikzpicture}
    \caption{$\mc{M}_1$}
    \label{fig:prelim-mag-one}
  \end{subfigure}\hfill
  \begin{subfigure}[b]{0.235\linewidth}
    \centering
    \begin{tikzpicture}[prelimgraph]
      \node[prelimnode] (A) at (0,1.2) {$A$};
      \node[prelimnode] (B) at (1.6,1.2) {$B$};
      \node[prelimnode] (C) at (0.8,0.8) {$C$};
      \node[prelimnode] (Y) at (0.8,0.2) {$Y$};
      \draw[->] (A) -- (C);
      \draw[->] (B) -- (C);
      \draw[->] (C) -- (Y);
      \draw[->] (B) -- (Y);
    \end{tikzpicture}
    \caption{$\mc{M}_2$}
    \label{fig:prelim-mag-two}
  \end{subfigure}\hfill
  \begin{subfigure}[b]{0.235\linewidth}
    \centering
    \begin{tikzpicture}[prelimgraph]
      \node[prelimnode] (A) at (0,1.2) {$A$};
      \node[prelimnode] (B) at (1.6,1.2) {$B$};
      \node[prelimnode] (C) at (0.8,0.8) {$C$};
      \node[prelimnode] (Y) at (0.8,0.2) {$Y$};
      \draw[{prelimcircle}->] (A) -- (C);
      \draw[{prelimcircle}->] (B) -- (C);
      \draw[->] (C) -- (Y);
      \draw[->] (B) -- (Y);
    \end{tikzpicture}
    \caption{$\mc{P}$}
    \label{fig:prelim-pag}
  \end{subfigure}
  \caption{\small The causal diagram $\mc{G}$ induces the MAG $\mc{M}_2$. The MAGs $\mc{M}_1$ and $\mc{M}_2$ are Markov equivalent and belong to the class represented by $\mc{P}$. Dashed edges denote bidirected edges in the causal diagram. }
  \label{fig:prelim-graphs}
\end{figure}

Two MAGs are \textit{Markov equivalent} if they encode the same m-separation relations. A \textit{partial ancestral graph} (PAG) $\mc{P}=\langle\mf{V},\mf{E}\rangle$ represents a Markov equivalence class (MEC) of MAGs, denoted by $[\mc{P}]$. It has the common adjacencies of these MAGs and records their invariant endpoint marks: an endpoint is a tail ($-$) or an arrowhead ($\mathord{>}$) precisely when that mark occurs in every MAG in $[\mc{P}]$; otherwise, it is a circle ($\circ$). We use an asterisk ($\ast$) as a wildcard for any endpoint mark. An edge ${\cedge}$ is a \textit{circle edge}, and an edge ${\cdedge}$ is a \textit{partially directed edge}. A \textit{bucket} is a maximal set of vertices connected by circle edges; a vertex incident to no circle edge forms a singleton bucket. Throughout, $\mc{P}$ is a PAG without selection variables. An SCM is \textit{compatible} with $\mc{P}$ if the induced MAG belongs to $[\mc{P}]$. 

\Cref{fig:prelim-graphs} illustrates these representations. The causal diagram
$\mc{G}$ induces $\mc{M}_2$ but not $\mc{M}_1$, while both $\mc{M}_1$ and $\mc{M}_2$ belong to the MEC represented by $\mc{P}$.

\paragraph{Graphical notation.}
We use kinship notation for graphical relationships: parents ($\Pa$), children ($\Ch$), ancestors ($\An$), and descendants ($\De$). Ancestors and descendants include the variable itself. For a set of variables, we define the ancestral set as $\An(\mf{X})_{\mc{G}} = \bigcup_{X\in\mf{X}} \An(X)_{\mc{G}}$, and similarly for other relationships. The graph $\mc{G}_{\overline{\mf{X}}}$ deletes all edges with an arrowhead at a vertex in $\mf{X}$. We denote the set of variables in $\mc{G}$ by $\mf{V}(\mc{G})$. A subgraph $\mc{G}[\mf{V}']$, where $\mf{V}' \subseteq \mf{V}(\mc{G})$, is defined as a vertex-induced subgraph in which all edges among the vertices in $\mf{V}'$ are preserved. We define $\mc{G}\setminus \mf{V}'$ as $\mc{G}[\mf{V}(\mc{G}) \setminus \mf{V}']$ for $\mf{V}' \subseteq \mf{V}(\mc{G})$. 

A path from $X$ to $Y$ is \textit{possibly directed} if no edge has an arrowhead at its earlier endpoint or a tail at its later endpoint. Such paths define \textit{possible ancestors} ($\Poss\An$) and \textit{possible descendants} ($\Poss\De$). Similarly, $X$ is a \textit{possible parent} ($\Poss\Pa$) of $Y$ if an edge joins them with neither an arrowhead at $X$ nor a tail at $Y$. 

\paragraph{Counterfactuals.} An intervention $do(\mf{X} = \mf{x})$ replaces the structural equation of each $X \in \mf{X}$ with its assigned constant. For an exogenous realization $\mf{u}$, $Y_{\mf{x}}(\mf{u})$ denotes the \textit{potential response} \citep{pearl:2k} of $Y$ in the resulting model. Counterfactuals under different interventions are evaluated at the same exogenous realization. For a collection of counterfactuals $\mf{Y}_{\star} =\{Y_{1[\mf{x}_1]},\cdots,Y_{k[\mf{x}_k]}\}$ and an assignment $\mf{y}=\langle y_1,\cdots,y_k \rangle$, we write:
\begin{align*}
    P(\mf{y}_{\star}) &:= P(\mf{Y}_{\star}=\mf{y}) \\
    & = 
    \int
    \prod_{i=1}^{k}
    \indicate\{
        Y_{i[\mf{x}_i]}(\mf{u})=y_i
    \}
    \,dP(\mf{u}).
\end{align*}
Each counterfactual $Y_{i[\mf{x}_i]}$ is indexed by both its underlying variable $Y_i$ and its intervention $\mf{x}_i$. The underlying variables $Y_1, \cdots,Y_k$ need not be distinct; their set is denoted by $\mf{V}(\mf{Y}_\star)$. With no intervention, a counterfactual equals its factual variable. Under a common intervention, $P(\mf{Y}_{\mf{x}}=\mf{y}) = P(\mf{y} \mid do(\mf{x}))$. 

For an assignment $\mf{w}$ to $\mf{W}_{\star}$ and $\mf{Y}_{\star} \subseteq \mf{W}_{\star}$, $\mf{w} \cap \mf{Y}_{\star}$ and $\mf{w}\setminus\mf{Y}_{\star}$ retain the response values assigned to the counterfactuals in $\mf{Y}_{\star}$ and $\mf{W}_{\star}\setminus\mf{Y}_{\star}$, respectively. For example, if $\mf{W}_{\star} = \{X, Y_x, Y_{x'}\}$ with $x \neq x'$, $\mf{w} = \langle x, y, y'\rangle$, and $\mf{Y}_{\star} = \{Y_x\}$, then $\mf{w} \cap \mf{Y}_{\star} = \langle y \rangle$ and $\mf{w} \setminus \mf{Y}_{\star} = \langle x,y'\rangle$.  

$\mf{Y}_\star$ may include counterfactuals under recursively defined
regimes \citep{correa2025counterfactual}. For instance, in \Cref{ex: nde},
the \textit{nested} counterfactual $Y_{x,Z_{x'}}$ denotes the value of $Y$ under a regime in which $X$ is set to $x$ and $Z$ is set to the value it would take if $X$ were set to $x'$. Such nesting can be arbitrarily deep.

\section{Counterfactual Identification under MEC}
\label{sec:Counterfactual_Identification}
We first formulate counterfactual identification over a PAG and develop the tools used by {\ctfIDP}. We consider unnested counterfactual queries in this section and extend the procedure to nested queries in \Cref{sec:nested}. 

\paragraph{Counterfactual identification over a PAG.}
Counterfactual identification requires agreement on the query probability among \textit{all} SCMs compatible with a given PAG that induce the same observational distribution, even when their underlying causal diagrams differ. 

\begin{definition}[Counterfactual identification]
    A query $P(\mf{y}_{\star})$ is identifiable from $P(\mf{V})$ and $\mc{P}$ if every pair of compatible SCMs $\mc{S}_1, \mc{S}_2$ on common observed domains of any finite size, with positive observational distributions, satisfies that if $P^{\mc{S}_1}(\mf{V}) = P^{\mc{S}_2}(\mf{V})$ then $P^{\mc{S}_1}(\mf{y}_{\star}) = P^{\mc{S}_2}(\mf{y}_{\star})$. 
\end{definition}

When the meaning is clear from context, we use identification for short. To identify such queries, we develop five tools. Each tool preserves the query probability in every SCM compatible with $\mc{P}$ or detects that it is zero. 

\subsection{Tools for \ctf{} Identification}\label{sec: Tools for ctf id}


\paragraph{\ding{182}~Effectiveness.} If $Y \in \mf{X}$, then $Y_{\mf{x}}(\mf{u}) = \mf{x} \cap \{Y\}$ for every $\mf{u}$ \citep{pearl:2k}. Thus, a requirement $Y_{\mf{x}} = y$ is removed when $y = \mf{x} \cap \{Y\}$; otherwise, the query is zero. Below, each remaining counterfactual satisfies $Y \notin \mf{X}$. 

\paragraph{\ding{183}~Minimization.} Minimization retains only interventions that may affect the underlying variable \citep{correa2021nested}. We first extend this notion to a PAG. 
\begin{lemma}\label{lem: minimization over pag}
   Let $\lVert Y_{\mf{x}} \rVert_{\mc{P}} := Y_{\mf{x} \cap \mf{Z}}$ where $\mf{Z} \subseteq \mf{X}$ is the set of all vertices having a possibly directed path to $Y$ whose internal vertices avoid $\mf{X}$. Then $Y_{\mf{x}} = \lVert Y_{\mf{x}} \rVert_{\mc{P}}$. 
\end{lemma}
For a collection, we write $\lVert \mf{Y}_\star \rVert_{\mc{P}} := \{\lVert Y_\mf{x} \rVert_{\mc{P}} : Y_{\mf{x}} \in \mf{Y}_\star \}$. We keep each assigned value when replacing its counterfactual by the normalized form, remove duplicate requirements, and return zero if one normalized counterfactual is assigned distinct values. An empty query has probability one. 

We call the collection \textit{normalized} when $\mf{Y}_\star = \lVert \mf{Y}_\star \rVert_{\mc{P}}$. Henceforth,
$P(\mf{Y}_\star = \mf{y})$ denotes the normalized query.

\paragraph{\ding{184}~Counterfactual possible ancestors.} 
We next extend counterfactual ancestry to a PAG. For each $Y_{i[\mf{x}_i]} \in \mf{Y}_\star$, let: 
\begin{align}
    \mf{W}_\star &:= \bigcup_i \{ \lVert W_{\mf{x}_i} \rVert_{\mc{P}} : W \in \Poss\An(Y_i)_{\mc{P} \setminus \mf{X}_i} \}. \label{eq: possan counterfactual affecting target}
\end{align}
Thus, each added counterfactual retains only the interventions that can affect its own underlying variable. Let $\mf{W}_\star = \{W_{i[\mf{t}_i]}\}_{i=1}^m$ with $\mf{t}_i \in \Omega_{\mf{T}_i}$ be the normalized counterfactuals, and let $\mf{w} = \langle w_1, \cdots , w_m \rangle$. For each $i$ and each $T \in \Poss\Pa(W_i)_{\mc{P}}$, define the intervention assignment $\mf{p}_i$ componentwise by: 
\begin{align}
\mf p_i \cap \{T\} :=
    \begin{cases}
        \mf{t}_i \cap \{T\} &\text{if~} T \in \mf{T}_i,\\
        \mf{w} \cap \{\lVert T_{\mf{t}_i} \rVert_{\mc{P}} \} & \text{o.w}.
    \end{cases}\label{eq: past parent assignment}
\end{align}
The following extension of \textit{ancestral set transformation} (AST) \citep{correa2021nested} expresses each joint ancestral event by intervening on the possible parents of each counterfactual's underlying variable.
\begin{lemma}[Possible ancestral set transformation (PAST)] \label{lem: past}
For the normalized collection $\mf{W}_\star$ and assignments $\mf{p}_i$ in \Cref{eq: past parent assignment}, every compatible SCM satisfies:
\begin{align}
    P(\mf{W}_\star = \mf{w}) = P\big(\bigwedge_{i=1}^m  W_{i[\mf{p}_i]} = w_i \big). \label{eq: past result}
\end{align}
\end{lemma}

Since $\mf{Y}_\star \subseteq \mf{W}_\star$, summing over the added counterfactuals recovers the original query:
\begin{align}
    P(\mf{y}_\star) 
    & = \sum _{\mf{w} \setminus \mf{Y}_\star} P(\mf{W}_\star = \mf{w}) \nonumber\\
    & = \sum _{\mf{w} \setminus \mf{Y}_\star} P\big(\bigwedge_{i=1}^m  W_{i[\mf{p}_i]} = w_i \big), \label{eq: past result2}
\end{align}
where $\mf{w} \cap \mf{Y}_\star = \mf{y}$. The sum ranges over assignments to the added counterfactuals $\mf{W}_\star \setminus \mf{Y}_\star$, while the queried counterfactuals $\mf{Y}_\star$ retain their queried values $\mf{y}$. For each assignment $\mf{w}$, the intervention assignments $\mf{p}_i$ are evaluated using \Cref{eq: past parent assignment}. Thus, when a summation index in $\mf{w} \setminus \mf{Y}_\star$ changes, it also changes in every intervention value that its counterfactual supplies.

\paragraph{\ding{185}~Structural zero detection.}
We next determine whether the given query can occur in any compatible SCM, accounting for all its requirements \textit{jointly}. {\zero} (\Cref{alg:zero}) returns {\True} exactly when the query has probability zero in every compatible SCM. A {\False} result means that some compatible SCM assigns positive probability to the query. 


We use the normalized counterfactuals $\mf{W}_\star$ and assignments $\mf{p}_i$ from \Cref{eq: possan counterfactual affecting target,eq: past parent assignment}. For a compatible SCM $\mc{S}$ with causal diagram $\mc{G}$, we have:
\begin{equation}
    \begin{aligned}
    P^{\mc{S}}&(\mf{W}_\star = \mf{w}) 
    = \prod_{i < j: W_i = W_j} \indicate \big\{ w_i = w_j \text{~or~} \\
    &\mf{p}_i \cap \Pa(W_i)_{\mc{G}} \neq \mf{p}_j \cap \Pa(W_i)_{\mc{G}} \big\} 
    \\
    & \qquad \times P^\mc{S} \big( \bigwedge_{i=1}^m W_{i[\mf{p}_i]} = w_i \big).
\end{aligned}
\label{eq: PAST zero form}
\end{equation}
Two counterfactuals of the same underlying variable with the same actual parent intervention cannot have different values at the same exogenous realization. The indicator makes this constraint explicit. {\zero} checks whether values can be assigned to the remaining counterfactuals so that these constraints and the queried values $\mf{y}$ all hold, without enumerating assignments to the summation indices. 

\textit{Local transformations.} Let $\mf{R}$ be the set of underlying variables with more than one counterfactual in $\mf W_\star$. 

In {\zero}, starting from $\mc{Q} = \mc{P}$, a local transformation at $W \in \mf{R}$ replaces all circle marks at $W$ by tails or arrowheads. We retain exactly the transformations passing the graphical validity characterization of \citet{wang2023sound}, and apply their orientation rules after each choice until none applies. These tests and rules apply to each resulting partial mixed graph (PMG) $\mc{Q}$, with $[\mc{Q}]$ denoting the MAGs in $[\mc{P}]$ that agree with every resolved endpoint mark of $\mc{Q}$. 

We branch only at vertices in $\mf{R}$ that still have a circle mark. A branch is terminal when no such mark remains; circles at other vertices $\mf{V} \setminus \mf{R}$ need not be resolved. At a terminal $\mc{Q}$, we compare the restrictions $\mf{p}_i \cap \Poss\Pa(W_i)_{\mc{Q}}$. The following lemma shows that one compatible MAG preserves all distinctions between these restricted intervention assignments. 
\begin{lemma}\label{lem:zero-parent-assignment}
Let $\mc Q$ be a terminal PMG of \zero, and fix an assignment $\mf w$ to $\mf W_\star$. There exists a MAG $\mc{M} \in [\mc Q]$ such that, for every $i \neq j$ with $W_i = W_j$:
\begin{equation}
    \begin{aligned}
    \textit{If~} &\mf{p}_i \cap \Poss\Pa(W_i)_{\mc Q}
     \neq \mf{p}_j\cap\Poss\Pa(W_i)_{\mc Q},\\
    &\qquad \textit{then~}
     \mf{p}_i\cap\Pa(W_i)_{\mc M}
     \neq \mf p_j\cap\Pa(W_i)_{\mc M}.
\end{aligned}
\end{equation}

\end{lemma}
We initially treat only identical specified values of the same variable as equal, and then repeatedly apply:
\begin{equation}
    \begin{aligned}
    \textit{If~} &W_i = W_j  \textit{~and~} \\
    &\mf{p}_i \cap \Poss\Pa(W_i)_{\mc{Q}} = \mf{p}_j \cap \Poss\Pa(W_i)_{\mc{Q}}, \\
    &\qquad \textit{then~~\textbf{force}~} w_i = w_j.
    \end{aligned}
    \label{eq:zero-forced-equality}
\end{equation}

After each forced equality, we replace equal symbols consistently in every response value and intervention assignment before comparing again. 



\begin{proposition}\label{prop: zero}
    {\zero} terminates and returns {\True} if and only if $P(\mf{y}_\star) = 0$ for every SCM compatible with $\mc{P}$. 
\end{proposition}

\textit{Complexity of \zero.}
Let $n = \lvert \mf{V} \rvert$, $m = \lvert \mf{W}_\star \rvert$, and let $\kappa$ count the input PAG $\mc{P}$ and all local transformation candidates examined, including rejected candidates. Each validity check takes $\mc{O}(n^3)$ time \citep{wang2023sound}. Let $\mc{T}_{\mathtt{Rule}}$ denote the worst-case cost of subsequent orientation closure for one accepted candidate. This cost is polynomial in $n$ (see \Cref{sec: complexity of zero}). 

A straightforward implementation of forced equality closure takes $\mc{O}(m^3n)$ time at each terminal PMG. Thus, given the PAST representation, the search takes $\mc{O}(\kappa(n^3+\mc{T}_{\mathtt{Rule}}+m^3n))$ time. The potentially exponential factor $\kappa$ reflects the search over orientations left unresolved by the PAG. This structural ambiguity is intrinsic to the supplied causal information: a PAG can represent super-exponentially many MAGs \citep{pmlr-v202-wang23ag,wang2023sound,wangpolynomial,park2025structural}. Structural zero detection is coNP-complete. Consequently, unless $\text{P} = \text{NP}$, no algorithm solves all instances in polynomial time (see \Cref{sec:computational hardness of structural zero}).

\begin{algorithm}[t]
    \caption{\ding{185}~\zero$(\mf Y_\star,\mf y,\mc P)$}
    \label{alg:zero}
    \begin{algorithmic}[1]
    \small
    \REQUIRE A non-empty normalized query remaining after \ding{182}~effectiveness and \ding{183}~minimization. 
    \ENSURE {\True} iff the query is zero in every compatible SCM.
    
    
    
    \STATE Set $\mf W_\star,\mf p_i$ from \ding{184}~PAST; form $\mf R$ and set $\mathds{Q} = \{\mc{P}\}$.
    
    \WHILE{$\mathds{Q} \neq \varnothing$}
     
     \STATE Remove a PMG $\mc{Q}$ from $\mathds{Q}$.
     
     \IF{some $W \in\mf R$ has a circle mark in $\mc Q$}
      \STATE Append to $\mathds{Q}$ the orientation closure of every valid local transformation at $W$ in $\mc{Q}$. 
     
     \ELSE
      \STATE Starting afresh from the original $w_i,\mf{p}_i$, repeatedly apply \Cref{eq:zero-forced-equality} until no new equality is forced or two distinct specified values are forced to be equal. 
      
      \STATE \textbf{if} no two distinct specified values are forced to be equal\\ \textbf{then return} {\False}.
     \ENDIF
    \ENDWHILE
    
    \STATE \textbf{return} {\True}.
    
    \end{algorithmic}
\end{algorithm}

\paragraph{\ding{186}~Merging.} We now simplify the joint ancestral event and its marginalization using the following operations. 

\begin{itemize}[leftmargin = 3.5mm]
    \item \textit{Consistency} \citep{correa2021nested}. 
    For a common intervention $\mf{z}$ on $\mf{Z}$, with distinct variables $X,Y \notin \mf{Z}$, and any other joint counterfactual event $\{\mf{T}_\star = \mf{t}\}$:
    \begin{align}
        P(y_{\mf{z}x}, x_{\mf{z}}, \mf{T}_\star = \mf{t}) = P(y_{\mf{z}}, x_{\mf{z}}, \mf{T}_\star = \mf{t}).\label{eq: merging consistency}
    \end{align}
    Consistency may be applied repeatedly in either direction. 

    \item \textit{Duplicate and conflicting assignments.}
    Retain identical requirements once; distinct response
    values of the same counterfactual give zero: 
    \begin{align}
        P(Y {=} y, Y {=} y', \mf{T}_\star {=} \mf{t}) = \indicate\{y {=} y'\} P(y, \mf{T}_\star {=} \mf{t}). \label{eq: merging duplicate}
    \end{align}
    \item \textit{Forced summation values.} 
    If an equality fixes a summation index, substitute its value in every response value and intervention assignment, then eliminate that index from the sum: 
    \begin{align}
            \sum_{y'} P(y'_x,y_x,z_{y'})
            &=\sum_{y'}\indicate\{y'=y\} P(y_x,z_{y'}) \nonumber\\
            &\quad=P(y_x,z_y). \label{eq: merging forced summation}
    \end{align}
\end{itemize}
We use \textsc{merge} (\Cref{alg: merging}) to apply them jointly to the PAST equalities in \Cref{eq: past result2}. The algorithm returns the retained counterfactuals $\mf{T}_\star$, their assignment $\mf{t}$, and the remaining summation indices $\mf{b}$. 


\begin{proposition}\label{prop: merging}
    If \textsc{merge} returns zero, the query has probability zero in every compatible SCM. Otherwise, every compatible SCM satisfies:
    \begin{align*}
        P(\mf{y}_\star) = \sum_{\mf{b}}P(\mf{T}_\star = \mf{t}).
    \end{align*}
\end{proposition}

\textit{Complexity of {\textsc{merge}}.} Let $n=\lvert\mf{V}\rvert$ and $m=\lvert\mf{W}_\star\rvert$. Given the PAST representation, \textsc{merge} takes $\mc{O}(m^2n\log(m+1))$ time and $\mc{O}(mn)$ space (see \Cref{sec: complexity of merge}). 

\subsection{Counterfactual Factors and Possible Confounding}\label{sec: ctf factors and possible confounding}

We next define counterfactual factors and the graphical notions used in their identification.

\paragraph{Counterfactual factor over PAGs.} For $\mf{T} \subseteq \mf{V}$ and an ordinary assignment $\mf{v}$, write:
\begin{align*}
    Q[\mf{T}](\mf{v}) := P(\mf{v} \cap \mf{T} \mid do(\mf{v} \setminus \mf{T})),
\end{align*}
which is called a \textit{c-factor} \citep{tian:02}. A \textit{counterfactual factor} (\ctf-factor) over a PAG is:
\begin{align*}
    Q[\mf{T}_\star](\mf{t}) := P(\mf{T}_\star = \mf{t}),
\end{align*}
where each counterfactual intervenes on exactly the possible parents of its underlying variable in $\mc{P}$. For the output of \textsc{merge}, \Cref{prop: merging} gives: 
\begin{align*}
    P(\mf{y}_\star) = \sum_{\mf{b}}P(\mf{T}_\star = \mf{t}) = \sum_{\mf{b}}Q[\mf{T}_\star](\mf{t}). 
\end{align*}

For a \ctf-factor $Q[\mf{T}_\star](\mf{t})$, let $\mf{T} = \mf{V}(\mf{T}_\star)$. For $\mf{A} \subseteq \mf{T}$, let $\mf{A}_\star := \{V_{\mf{s}} \in \mf{T}_\star : V \in \mf{A}\}$ and $\mf{a}:= \mf{t} \cap \mf{A}_\star$. 

\paragraph{Possible confounding.} A directed edge $X \to Y$ is \textit{visible} if this edge is unconfounded in every compatible causal diagram \citep{zhang2008a}. Its graphical characterization is shown in \Cref{lem: visible}. For $T \in \mf{T}$, let $\pc(T)_{\mc{P}[\mf{T}]}$ be the \textit{pc-component} \citep{jaber2018causal}, which contains $T$ and the vertices joined to it by a collider path with no visible edge in $\mc{P}[\mf{T}]$. For a set $\mf{A} \subseteq \mf{T}$, $\pc(\mf{A})_{\mc{P}[\mf{T}]} := \bigcup_{A \in \mf{A}}\pc(A)_{\mc{P}[\mf{T}]}$. Note that paths are restricted to $\mf{T}$, while visibility is always inherited from the original PAG $\mc{P}$. 

In a causal diagram, a \textit{c-component} \citep{tian:02} is a maximal set joined by bidirected paths. Let $\cc(T)_{\mc{G}[\mf{T}]}$ be the c-component containing $T$ in $\mc{G}[\mf{T}]$, and $\cc(\mf{A})_{\mc{G}[\mf{T}]} := \bigcup_{A \in \mf{A}} \cc(A)_{\mc{G}[\mf{T}]}$. Its counterpart in a PAG satisfies: 
\begin{lemma}[Proposition~1 in \citet{jaber2019causal}]\label{lem:prop1 in jaber2019}
    Let $\mc{G}$ be a causal diagram compatible with $\mc{P}$. For every $\mf{T} \subseteq \mf{V}$ and $T \in \mf{T}$, $\cc(T)_{\mc{G}[\mf{T}]} \subseteq \pc(T)_{\mc{P}[\mf{T}]}$. 
\end{lemma}

The pc relation need not be transitive. Thus, the sets of pc-related vertices need not form a disjoint decomposition of the vertex set. For example, in \Cref{fig:prelim-pag}, $A \in \pc(B)_{\mc{P}}$ and $B \in \pc(Y)_{\mc{P}}$, but $A \notin \pc(Y)_{\mc{P}}=\{B,Y\}$. 

To obtain a valid decomposition of c-factors, {\Identify} (\Cref{alg:identify}) uses the \textit{region} \citep{jaber2022causal} $\mc{R}_{\mf{A}}^{\mf{T}}$, the union of buckets of $\mc{P}[\mf{T}]$ intersecting $\pc(\mf{A})_{\mc{P}[\mf{T}]}$. For every compatible causal diagram $\mc{G}$, the region contains every c-component of $\mc{G}[\mf{T}]$ that intersects $\mf{A}$. 

\subsection{Identification of Counterfactual Factors}

Let $P(\mf{y}_\star) = \sum_{\mf{b}} Q[\mf{T}_\star](\mf{t})$ be the expression produced by tools \ding{182}--\ding{186}\footnote{Cases already resolved by the tools are excluded.}, and let $\mf{T} = \mf{V}(\mf{T}_\star)$. The following proposition gives two necessary conditions for identifiability. 
\begin{proposition}\label{prop: necessary conditions after tool processing}
    If $P(\mf{y}_{\star})$ is identifiable from $P(\mf{V})$ and $\mc{P}$, then $\lvert \mf{T}_\star \rvert = \lvert \mf{T} \rvert$ and $\mf{T}$ is a union of buckets of $\mc{P}$. 
\end{proposition}
Henceforth in this subsection, we consider \ctf-factors $Q[\mf{T}_\star](\mf{t})$ satisfying $\lvert \mf{T}_\star \rvert = \lvert \mf{T} \rvert$. Thus, each underlying variable in $\mf{T}$ has exactly one retained counterfactual in $\mf{T}_\star$. 

Let $Q[\mf{T}_\star](\mf{t})$ be a \ctf-factor with $\mf{T}_\star=\{T_{i[\mf{p}_i]}\}_{i=1}^{\lvert \mf{T} \rvert}$, where each $\mf{p}_i$ is an assignment to $\Poss\Pa(T_i)_{\mc{P}}$. We first call $\Identify(\mf{T}, \mf{V}, P(\mf{V}))$ to identify the c-factor $Q[\mf{T}]$. If this call succeeds, $\mf{T}$ is a union of buckets of $\mc{P}$. We order these buckets as $\mf{B}_1 \prec \cdots \prec \mf{B}_k$ so that every edge between different buckets has an arrowhead at its endpoint in the later bucket, and define: 
\begin{align}
    \mf{H}^{\leq 0} := \varnothing,~~
    \mf{H}^{\leq i} := \bigcup_{j\leq i}\mf{B}_j,~~
    \mf{J}_i := \pc(\mf{B}_i)_{\mc{P}[\mf{H}^{\leq i}]}.
 \label{eq: bucket prefix sets}
\end{align}
The sets $\mf{H}^{\leq i}$ are ancestral in every compatible $\mc{G}[\mf{T}]$. 

\paragraph{Two assignment checks for each bucket.} For each bucket $\mf{B}_i$, we use $\mf{v}^i \in \Omega_{\mf{V}}$ to denote an assignment to $\mf{V}$, including those outside $\mf{T}$. We perform the following two checks. 

First, we check that intervention and response values agree within each bucket. Every circle edge $T_i \cedge T_j$ within $\mf{T}$ must satisfy:
\begin{align}
    \mf{p}_i \cap \{T_j\} &=\mf{t} \cap \{T_{j[\mf{p}_j]}\}. \label{eq: circle input agreement}
\end{align}
We impose this equality with $i$ and $j$ interchanged as well. 

Second, for each bucket $\mf{B}_i$, we seek an assignment $\mf{v}^i$ to all observed variables $\mf{V}$ that satisfies the following conditions. The first equality is required for every $T_j \in \mf{J}_i$, and the second is required for every such $T_j$ and every $V \in \Poss\Pa(T_j)_{\mc{P}}\setminus \Bu(T_j)_{\mc{P}}$, where $\Bu(T_j)_{\mc{P}}$ is the bucket of $\mc{P}$ containing $T_j$: 
\begin{align}
    \mf{v}^i\cap\{T_j\} &= \mf{t}\cap\{T_{j[\mf{p}_j]}\},\nonumber\\
    \mf{v}^i\cap\{V\} &=\mf{p}_j\cap\{V\}.
    \label{eq: prefix assignment agreement}
\end{align}
In words, $\mf{v}^i$ matches the response values $\mf{t} \cap \{T_{j[\mf{p}_j]}\}$ for $T_j \in \mf{J}_i$ and the intervention values $\mf{p}_j\cap\{V\}$ assigned by $\mf{p}_j$ to the indicated possible parents $V$, including those in $\mf{V} \setminus \mf{T}$. If such an assignment $\mf{v}^i$ exists, the value assigned to any variable $V \in \mf{V}$ not constrained by \Cref{eq: prefix assignment agreement} may be chosen arbitrarily from $\Omega_V$. 

We now form the marginal c-factors as functions of $\mf{v}$ before evaluating them at a chosen assignment: 
\begin{align}
    Q[\mf{H}^{\leq i}](\mf{v})
     = 
     \!\!\!\!\!\!
     \sum_{\mf{v} \cap (\mf{T} \setminus \mf{H}^{\leq i})}Q[\mf{T}](\mf{v}), \quad
    Q[\varnothing] = 1.
 \label{eq: prefix factor marginal}
\end{align}

\begin{theorem}\label{thm: identification of a counterfactual factor}
The \ctf-factor $Q[\mf{T}_\star](\mf{t})$ is identifiable if and only if $\Identify(\mf{T}, \mf{V}, P(\mf{V}))$ returns an identifying expression for $Q[\mf{T}]$ and the two assignment checks are satisfied. In that case, we have:
\begin{align}
    Q[\mf{T}_\star](\mf{t}) = \prod_{i=1}^{k}
   \frac{Q[\mf{H}^{\leq i}](\mf{v}^i)}
        {Q[\mf{H}^{\leq i-1}](\mf{v}^i)}.
 \label{eq: counterfactual factor identification}
\end{align}
\end{theorem}
Both the numerator and denominator of the ratio for $\mf{B}_i$ are evaluated at the same assignment $\mf{v}^i$. The assignment checks ensure that the response values and intervention values used in this ratio agree with that assignment. Different bucket ratios may use different assignments, so the product need not telescope. 

\begin{algorithm}[!t]
\caption{$\ctfIDP(\mf{Y}_\star,\mf{y},P(\mf{V}),\mc{P})$}
\label{alg: ctfIDP}
\small
\begin{algorithmic}[1]

\REQUIRE A PAG $\mc{P}$, a positive observational distribution $P(\mf{V})$,
and an unnested joint query $P(\mf{Y}_\star = \mf{y})$. 

\ENSURE An expression for $P(\mf{Y}_\star = \mf{y})$ or $\FAIL$.

\STATE Apply \ding{182}~effectiveness and \ding{183}~minimization, keeping each queried value assigned to its normalized counterfactual. 

\STATE \textbf{Return} $0$ for a contradiction, remove satisfied and duplicate
requirements, and \textbf{return} $1$ if no requirement remains.

\STATE \ding{184}~Construct $\mf{W}_\star$, $\mf{w}$, $\{\mf{p}_i\}_{i=1}^m$ following PAST (\Cref{lem: past}).

\IF{$\exists i<j$ such that $W_i=W_j$}
    \STATE \textbf{if} \ding{185}~$\zero(\mf{Y}_\star, \mf{y}, \mc{P})$ 
    \textbf{then return} $0$.
\ENDIF

\STATE \textbf{if} \ding{186}~$\textsc{merge}(\mf{W}_\star,\mf{w}, \{\mf{p}_i\}_{i=1}^m,\mf{Y}_\star) = 0$ \textbf{then return} $0$.

\vspace{0.7em}

\STATE Denote the returned tuple by
$(\mf{T}_\star,\mf{t},\mf{b})$
and set $\mf{T}=\mf{V}(\mf{T}_\star)$.

\STATE \textbf{if} $\lvert \mf{T}_\star\rvert > \lvert \mf{T} \rvert$ or $\mf{T}$ cuts a bucket (\Cref{prop: necessary conditions after tool processing}) \textbf{then return} $\FAIL$. 


\STATE Compute $Q[\mf{T}] = \Identify(\mf{T},\mf{V},P(\mf{V}))$;

\textbf{return} $\FAIL$ on failure.

\STATE Order the buckets of $\mc{P}$ contained in $\mf{T}$ as $\mf{B}_1 \prec \cdots \prec \mf{B}_k$ according to their partial topological order, and set $\mf{H}^{\leq 0} = \varnothing$.

\FOR{each $i=1, \cdots, k$}
 
 \STATE Form $\mf{H}^{\leq i},\mf{J}_i$ (\Cref{eq: bucket prefix sets}) and     $Q[\mf{H}^{\leq i}]$ (\Cref{eq: prefix factor marginal}).
 
 \STATE Check \Cref{eq: circle input agreement} and find
$\mf{v}^i$ satisfying \Cref{eq: prefix assignment agreement};
\textbf{return} $\FAIL$ if either check fails.

\ENDFOR

\STATE \textbf{return}
$\displaystyle\sum_{\mf{b}}\prod_{i=1}^{k}
\frac{Q[\mf{H}^{\leq i}](\mf{v}^i)}
     {Q[\mf{H}^{\leq i-1}](\mf{v}^i)}$, with $Q[\varnothing]=1$.
\end{algorithmic}
\end{algorithm}

\subsection{Algorithmic Counterfactual Identification}

We now present the sound and complete algorithm {\ctfIDP} (\Cref{alg: ctfIDP}) for unnested joint queries. 


\paragraph{The \ctfIDP{} algorithm.} We carry every queried value through \ding{182}~effectiveness and \ding{183}~minimization, and construct the \ding{184}~PAST representation once. If two counterfactuals in $\mf{W}_\star$ have the same underlying variable, we call \ding{185}~{\zero} (\Cref{alg:zero}) and return zero when it detects a structural zero. If no zero has been returned, we apply \ding{186}~\textsc{merge} (\Cref{alg: merging}). 

If \textsc{merge} does not return zero, we check its retained counterfactuals $\mf{T}_\star$ and their underlying variables $\mf{T} = \mf{V}(\mf{T}_\star)$. By \Cref{prop: necessary conditions after tool processing}, we return {\FAIL} if $\lvert\mf{T}_\star\rvert > \lvert\mf{T}\rvert$ or $\mf{T}$ contains some but not all vertices of a bucket of $\mc{P}$. 

For queries passing these checks, we apply \Cref{thm: identification of a counterfactual factor}, comparing specified values and the remaining indices $\mf{b}$ without assigning values to those indices. A summation index used as an intervention value also denotes the response value of the counterfactual that supplies it. We therefore preserve each shared summation index across all factors, form their product, and apply $\sum_{\mf{b}}$ to that product. 

\begin{theorem}[Soundness and completeness]\label{thm: completeness of ctfIDP}
    For every finite unnested joint query, {\ctfIDP} terminates and returns an identifying expression if and only if the query is identifiable from $P(\mf{V})$ and $\mc{P}$; otherwise, it returns {\FAIL}.
\end{theorem}

\textit{Complexity of {\ctfIDP}.} From line~7, after applying tools \ding{182}--\ding{186}, {\ctfIDP} takes $\mc{O}(n^6)$ time (see \Cref{prop: complexity of ctfIDP} in \Cref{sec: complexity of ctfIDP}).

\paragraph{The \ctfIDPc{} algorithm.} For an observational event $\{\mf{Z} = \mf{z}\}$, positivity $P(\mf{V}) > 0$ gives: 
\begin{align}
    P(\mf{Y}_\star= \mf{y} \mid \mf{Z} = \mf{z}) = \frac{P(\mf{Y}_\star = \mf{y}, \mf{Z} = \mf{z})}{P(\mf{z})}. \label{eq: factual conditioning}
\end{align}
We define {\ctfIDPc} by applying {\ctfIDP} to the joint
numerator $P(\mf{Y}_\star = \mf{y}, \mf{Z} = \mf{z})$ in \Cref{eq: factual conditioning} and dividing
the resulting expression by $P(\mf{z})$. We return {\FAIL}
if {\ctfIDP} returns {\FAIL}. 
\begin{corollary}\label{cor: ctfIDPc}
    {\ctfIDPc} is sound and complete for identifiability of $P(\mf{Y}_\star = \mf{y} \mid \mf{Z} = \mf{z})$ from $P(\mf{V})$ and $\mc{P}$.  
\end{corollary}

We illustrate the application of {\ctfIDP} and {\ctfIDPc} through worked examples in \Cref{app:worked examples}. 


\section{Nested Counterfactual Identification}
\label{sec:nested}
We have considered the counterfactual identifiability of unnested counterfactual queries. We turn our attention to the identifiability of nested queries. We start by unnesting them using the \textit{counterfactual unnesting theorem} (CUT). 
\begin{lemma}[CUT; \citet{correa2025counterfactual}]\label{lem: cut}
    The probability of the nested counterfactual event $\{Y_{\mf{T}_\star, X_{\mf{z}}}=y\}$ satisfies:
    \begin{align*}
        P(Y_{\mf{T}_\star,X_{\mf{z}}}=y)
        = \sum_x P(Y_{\mf{T}_\star,x}=y, X_{\mf{z}}=x).
    \end{align*}
\end{lemma}
We can apply CUT repeatedly until each summand contains only unnested
counterfactuals. 

\begin{figure}[t]
  \centering
  \captionsetup[subfigure]{font=scriptsize,skip=1pt}
  \tikzset{node/.style={draw=none,circle,inner sep=0pt,
    minimum size=3mm,font=\scriptsize,text=black},
    graph/.style={x=0.8cm,y=0.95cm,line width=0.45pt,
      >={Latex[width=1mm,length=1.2mm]},draw=black,
      execute at begin picture={\path (0.9,-0.22) (0.9,1.32);}},
    circle/.tip={Circle[open,length=3pt,width=3pt]}}
  \begin{subfigure}[b]{0.235\linewidth}
    \centering
    \begin{tikzpicture}[graph]
      \fill[black!8,rounded corners=1.5mm]
        (0.56,-0.22) rectangle (1.24,1.32);
      \node[node] (W) at (0,0.55) {$W$};
      \node[node] (Z) at (1.8,0.55) {$Z$};
      \node[node] (X) at (0.9,1.1) {$X$};
      \node[node] (Y) at (0.9,0) {$Y$};
      \draw[{circle}->] (W) -- (X);
      \draw[{circle}->] (Z) -- (X);
      \draw[{circle}->] (W) -- (Y);
      \draw[{circle}->] (Z) -- (Y);
      \draw[{circle}-{circle}] (X) -- (Y);
    \end{tikzpicture}
    \caption{$\mc{P}$}
    \label{fig:nested-pag}
  \end{subfigure}\hfill
  \begin{subfigure}[b]{0.235\linewidth}
    \centering
    \begin{tikzpicture}[graph]
      \node[node] (W) at (0,0.55) {$W$};
      \node[node] (Z) at (1.8,0.55) {$Z$};
      \node[node] (X) at (0.9,1.1) {$X$};
      \node[node] (Y) at (0.9,0) {$Y$};
      \draw[->] (W) -- (X);
      \draw[->] (Z) -- (X);
      \draw[->] (W) -- (Y);
      \draw[->] (Z) -- (Y);
      \draw[->] (X) -- (Y);
    \end{tikzpicture}
    \caption{$\mc{M}_1$}
    \label{fig:nested-mag-one}
  \end{subfigure}\hfill
  \begin{subfigure}[b]{0.235\linewidth}
    \centering
    \begin{tikzpicture}[graph]
      \node[node] (W) at (0,0.55) {$W$};
      \node[node] (Z) at (1.8,0.55) {$Z$};
      \node[node] (X) at (0.9,1.1) {$X$};
      \node[node] (Y) at (0.9,0) {$Y$};
      \draw[->] (W) -- (X);
      \draw[->] (Z) -- (X);
      \draw[->] (W) -- (Y);
      \draw[->] (Z) -- (Y);
      \draw[<-] (X) -- (Y);
    \end{tikzpicture}
    \caption{$\mc{M}_2$}
    \label{fig:nested-mag-two}
  \end{subfigure}\hfill
  \begin{subfigure}[b]{0.235\linewidth}
    \centering
    \begin{tikzpicture}[graph]
      \node[node] (W) at (0,0.55) {$W$};
      \node[node] (Z) at (1.8,0.55) {$Z$};
      \node[node] (X) at (0.9,1.1) {$X$};
      \node[node] (Y) at (0.9,0) {$Y$};
      \draw[->] (W) -- (X);
      \draw[->] (Z) -- (X);
      \draw[->] (W) -- (Y);
      \draw[->] (Z) -- (Y);
      \draw[<->] (X) -- (Y);
    \end{tikzpicture}
    \caption{$\mc{M}_3$}
    \label{fig:nested-mag-three}
  \end{subfigure}
  \caption{\small The PAG $\mc{P}$ and three MAGs in $[\mc{P}]$. The shaded region in (a) marks the bucket $\{X,Y\}$. In (b), $X_{y'} = X$ for every $y'$. In (c), $Y_x = Y$ for every $x$. Both equalities hold in (d).}
  \label{fig:nested-graphs}
\end{figure}
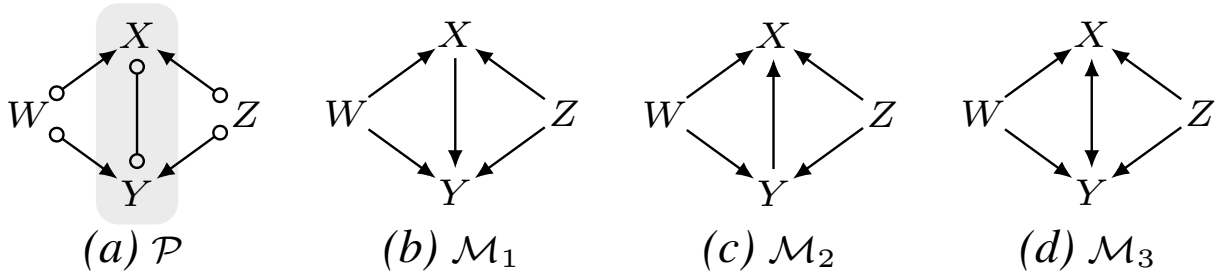

\paragraph{Identifiability after unnesting.} One might surmise that the identifiability of a nested query is equivalent to the identifiability of every summand in its CUT expansion. If every summand is identifiable, so is the original query. The converse, however, can fail. To see this, consider the PAG in \Cref{fig:nested-pag} and the query $P(Y_{X_{Y_{x'}}} = y)$. By CUT, we have:
\begin{align*}
    P(Y_{X_{Y_{x'}}}=y)
    = \sum_{xy'} P(Y_x=y, X_{y'}=x, Y_{x'}=y').
\end{align*}
If $X$ is not an ancestor of $Y$, intervening on $X$ leaves $Y$ unchanged. Otherwise, acyclicity gives $X_{Y_{x'}}=X$, so the outer intervention sets $X$ to its factual value and leaves $Y$ unchanged. In either case, the original query equals $P(Y = y)$ in every compatible SCM.

Now consider the summand with $x \neq x'$. PAST adds $W$ and $Z$. The summand can be positive in a compatible SCM, so {\zero} returns {\False}. Since $x \neq x'$, \textsc{merge} retains both $Y_x$ and $Y_{x'}$ because their intervention assignments differ. Thus, after tool processing, we have: 
\begin{align*}
    \mf{T}_\star=\{Y_{wzx},X_{wzy'},Y_{wzx'},W,Z\},
    \quad
    \mf{T}=\{X,Y,W,Z\}.
\end{align*}
We have $\lvert\mf{T}_\star\rvert>\lvert\mf{T}\rvert$, so {\ctfIDP} returns {\FAIL} by \Cref{prop: necessary conditions after tool processing} (line~8). Thus the CUT expansion contains a non-identifiable summand even though its sum is identifiable. 

\paragraph{Summing out irrelevant indices.}
In a CUT expansion, each summation index is the value of the counterfactual that \textit{supplies} it. Applying tools \ding{182}--\ding{186} to the whole sum does not help either: even with $x$ and $y'$ kept as summation indices, \textsc{merge} still retains both $Y_x$ and $Y_{x'}$, and {\ctfIDP} fails at line~8 with the same $\mf{T}_\star$ as above. We show why $y'$ can nevertheless be summed out. 

Let $P(\mf{W}_\star=\mf{w})$, with $\mf{W}_\star=\{W_{i[\mf{t}_i]}\}_{i=1}^m$, be the summand of the CUT expansion after applying \ding{182}--\ding{185} and the consistency rule of \ding{186}, i.e., $P(\mf{y}_\star)=\sum P(\mf{W}_\star=\mf{w})$, where the sum ranges over the indices in $\mf{w}$. For each $W_{i[\mf{t}_i]} \in \mf{W}_\star$ and $T\in\Poss\Pa(W_i)_{\mc{P}}$, the intervention value $\mf{p}_i\cap\{T\}$ that $T$ receives is either a specified value or the response value $w_j$ of some $W_{j[\mf{t}_j]}\in\mf{W}_\star$ with $W_j=T$; in the latter case, $W_{j[\mf{t}_j]}$ supplies $W_{i[\mf{t}_i]}$, and this use of $w_j$ in $\mf{p}_i$ can affect $W_{i[\mf{p}_i]}$ only if $W_j$ is an actual parent of $W_i$. 

In the example, $\mf{W}_\star=\{Y_x,X_{y'},Y_{x'},W,Z\}$ and $\mf{w}=\langle y,x,y',w,z\rangle$, with indices $x,y',w,z$. The factual $W$ and $Z$ supply $w$ and $z$ to all three counterfactuals of $X$ and $Y$. $Y_{x'}$ supplies $y'$ to $X_{y'}$, and $X_{y'}$ supplies $x$ to the queried $Y_{x}$. For $Y_{x'}$ to affect $Y_x$ through $X_{y'}$, we would need both $Y \to X$ and $X \to Y$, which acyclicity excludes. 

Whether $x$ can affect $Y_x$ depends on the orientation within the bucket $\{X,Y\}$. All three counterfactuals use the same $w,z$ regardless of that orientation. This suggests using one intervention on the outside parents per bucket. We now develop the corresponding algorithm {\cutReduce} (\Cref{alg: unnesting}). 



\paragraph{The {\cutReduce} algorithm.} For $\mc{M}\in[\mc{P}]$, let $\mf{W}_\star^{\mc{M}}\subseteq\mf{W}_\star$ denote the counterfactual ancestors of the queried counterfactuals in $\mc{M}$, obtained by repeatedly adding $W_{j[\mf{t}_j]}$ whenever it supplies an included $W_{i[\mf{t}_i]}$ and $W_j \in \Pa(W_i)_{\mc{M}}$. {\cutReduce} returns {\FAIL} if, for some $\mc{M}\in[\mc{P}]$, some $W_{i[\mf{t}_i]}\in\mf{W}_\star^{\mc{M}}$ satisfies:
\begin{itemize}
    \item[1.] some $T \in \Pa(W_i)_{\mc{M}}$ receives a specified intervention value in $\mf{p}_i$ and $T \to W_i$ is not visible in $\mc{P}$; or
    
    \item[2.] it and another counterfactual in $\mf{W}_\star^{\mc{M}}$ with an underlying variable in $\Bu(W_i)_{\mc{P}}$ assign a parent outside $\Bu(W_i)_{\mc{P}}$ differently: two specified values differ, or one is specified and the other supplied.
\end{itemize}
For example, in \Cref{fig:nested-graphs}, $\mf{W}_\star^{\mc{M}_1} = \{W,Z,X_{y'},Y_x\}$. Starting from $Y_x$, we add $W$, $Z$, and $X_{y'}$ since $\Pa(Y)_{\mc{M}_1} = \{W,Z,X\}$. We do not add $Y_{x'}$ since $Y \notin \Pa(X)_{\mc{M}_1}$. In contrast, since $\Pa(Y)_{\mc{M}_2} = \Pa(Y)_{\mc{M}_3} = \{W,Z\}$, we add only $W$ and $Z$, obtaining $\mf{W}_\star^{\mc{M}_2} = \mf{W}_\star^{\mc{M}_3}
= \{W,Z,Y_x\}$. Here, the only specified intervention $X = x'$ occurs in $Y_{x'}$, which belongs to no $\mf{W}_\star^{\mc{M}}$. Furthermore, the assignments to $W,Z$ agree. Hence neither condition holds. 

If neither condition holds, {\cutReduce} reduces the CUT expansion in three steps. First, since circle edges are not visible, each counterfactual in $\mf{W}_\star^{\mc{M}}$ receives only supplied values from parents in its bucket. Since condition 2 does not hold, the assignments outside the bucket agree. We therefore use one intervention on the outside parents per bucket, in partial topological order. In the example, we replace $X_{y'}$ and $Y_x$ by $X_{wz}$ and $Y_{wz}$, respectively. 

Second, after this replacement, we sum out the indices of counterfactuals that belong to no $\mf{W}_\star^{\mc{M}}$, since their values cannot affect the query. In the example, $y'$ now occurs only in $\{Y_{x'} = y'\}$, so summing over $y'$ removes $Y_{x'}$. 

Finally, we apply PAST and obtain $P(\mf{y}_\star) = \sum_{\mf{b}}Q[\mf{T}_\star](\mf{t})$. In the example, PAST gives $\mf{T}_\star = \{Y_{wzx}, X_{wzy},W,Z\}$, $\mf{t} = \langle y,x,w,z \rangle$ and $\mf{b} = \{x,w,z\}$. Applying {\ctfIDP} to the resulting expression, we identify the original nested query as $P(\mf{y}_\star) = \sum_{\mf{b}}Q[\mf{T}_\star](\mf{t})=P(y)$.
\begin{theorem}\label{thm: completeness of unnesting}
    {\cutReduce} returns either $(\mf{T}_\star,\mf{t},\mf{b})$ satisfying $P(\mf{y}_\star)=\sum_{\mf{b}}Q[\mf{T}_\star](\mf{t})$ in every compatible SCM or {\FAIL}, which implies non-identifiability.
\end{theorem}
\textit{Complexity of \cutReduce.} Given the preprocessed CUT expansion, {\cutReduce} decides the two conditions \textit{bucket by bucket} without enumerating MAGs and runs in polynomial time (see \Cref{prop: complexity of cutReduce} in \Cref{sec: complexity of cutReduce}). 

Therefore, by combining this result with {\ctfIDP}\footnote{We pass the returned tuple $(\mf{T}_\star, \mf{t}, \mf{b})$ to {\ctfIDP} at line~7 since preprocessing is complete. }, we extend soundness and completeness to nested queries. 

\begin{corollary}\label{cor: completeness of unnesting}
    {\ctfIDP} combined with {\cutReduce} is sound and complete for finite nested joint queries. 
\end{corollary}

\section{Conclusion}
\label{sec:conclusion}

We developed five tools---\ding{182}~effectiveness, \ding{183}~minimization, \ding{184}~possible ancestral set transformation (PAST), \ding{185}~structural zero detection (\zero; \Cref{alg:zero}), and \ding{186}~merging (\textsc{merge}; \Cref{alg: merging})---for counterfactual identification over a PAG. We combined these tools in {\ctfIDP} (\Cref{alg: ctfIDP}), a sound and complete algorithm for unnested joint queries. We then showed that {\ctfIDPc}, which extends {\ctfIDP}
to queries conditioned on factual evidence, is also sound and complete. Finally, we extended these guarantees to finite nested joint queries by applying {\cutReduce} (\Cref{alg: unnesting}) to the CUT expansion and passing the reduced expression to {\ctfIDP}.

\newpage
\section*{AI Disclosure Statement}
We used generative AI tools to improve the clarity of the manuscript, identify potential gaps in mathematical proofs, and assist with the formalization of our main soundness and completeness results in \textsc{Lean}~4 \citep{lean4}. We reviewed the suggested revisions and mathematical arguments. We also verified the formal proofs using the \textsc{Lean} kernel and audited their axiom dependencies. We take full responsibility for the correctness and originality of all claims, proofs, and other content in this paper.

\section*{Impact Statement}
This work aims to advance the field of machine learning, particularly causal inference. We establish a sound and complete framework for identifying joint counterfactual queries from a PAG and an observational distribution. Our results have potential societal implications in domains such as healthcare and public policy, where counterfactual reasoning plays an important role in decision-making. We hope that the theoretical results presented in this paper will lay the groundwork for extending identification over PAGs to arbitrary conditional counterfactual queries. 

\bibliographystyle{icml2027}
\bibliography{references}

@inproceedings{lee2019general,
  title={General Identifiability with Arbitrary Surrogate Experiments},
  author={Lee, Sanghack and Correa, Juan D and Bareinboim, Elias},
  booktitle={Proceedings of the 35th Conference on Uncertainty in Artificial Intelligence},
  year={2019},
  organization={AUAI Press}
}

@Article{pearl:95,
  author =   "Judea Pearl",
  title =    "Causal diagrams for empirical research",
  journal =  "Biometrika",
  volume =   82,
  number =   4,
  pages =  "669--688",
  year =   "1995"
}

@Book{pearl:2k,
  author =   "Judea Pearl",
  title =    "Causality: Models, Reasoning, and Inference",
  year =     2000,
  publisher =    "Cambridge University Press",
  address =      "New York"
}

@techreport{tian:02,
  title={On the identification of causal effects},
  author={Tian, Jin and Pearl, Judea},
  institution={Cognitive Systems Laboratory, University of California, Los Angeles},
  number={R-290-L},
  year={2003},
  url={https://ftp.cs.ucla.edu/pub/stat_ser/R290-L.pdf}
}

@inproceedings{tian2002general,
  title={A general identification condition for causal effects},
  author={Tian, Jin and Pearl, Judea},
  booktitle={Proceedings of the 18th National Conference on Artificial Intelligence },
  pages={567--573},
  year={2002}
}

@inproceedings{shpitser2006identification,
  title={Identification of joint interventional distributions in recursive semi-{M}arkovian causal models},
  author={Shpitser, Ilya and Pearl, Judea},
  booktitle={Proceedings of the 21st AAAI Conference on Artificial Intelligence},
  pages={1219--1226},
  year={2006},
  publisher={AAAI Press}
}

@inproceedings{jaber2018causal,
  title={Causal Identification under {M}arkov Equivalence},
  author={Jaber, Amin and Zhang, Jiji and Bareinboim, Elias},
  booktitle={Proceedings of the 34th Conference on Uncertainty in Artificial Intelligence},
  pages={977--986},
  year={2018},
  url={https://causalai.net/r35.pdf},
  note={Full version with supplemental material}
}

@book{pearl2018book,
  title={The Book of Why: The New Science of Cause and Effect},
  author={Pearl, Judea and Mackenzie, Dana},
  year={2018},
  publisher={Basic Books}
}

@article{shpitser2008complete,
  title={Complete identification methods for the causal hierarchy},
  author={Shpitser, Ilya and Pearl, Judea},
  journal={Journal of Machine Learning Research},
  volume={9},
  pages={1941--1979},
  year={2008}
}

@inproceedings{correa2021nested,
  title={Nested counterfactual identification from arbitrary surrogate experiments},
  author={Correa, Juan D and Lee, Sanghack and Bareinboim, Elias},
  booktitle={Advances in Neural Information Processing Systems},
  volume={34},
  pages={6856--6867},
  year={2021},
  url={https://causalai.net/r79.pdf},
  note={Full version with supplemental material}
}

@inproceedings{kivva2022revisiting,
  title={Revisiting the General Identifiability Problem},
  author={Kivva, Yaroslav and Mokhtarian, Ehsan and Etesami, Jalal and Kiyavash, Negar},
  booktitle={The 38th Conference on Uncertainty in Artificial Intelligence},
  pages={1022--1030},
  year={2022}
}

@article{zhang2008a,
  title={Causal reasoning with ancestral graphs},
  author={Zhang, Jiji},
  journal={Journal of Machine Learning Research},
  volume={9},
  pages={1437--1474},
  year={2008},
  publisher={Microtome Publishing}
}

@article{perkovic2018complete,
  author = {Perkovi{\'c}, Emilija and Textor, Johannes and Kalisch, Markus and Maathuis, Marloes H.},
  title = {Complete Graphical Characterization and Construction of Adjustment Sets in {Markov} Equivalence Classes of Ancestral Graphs},
  journal = {Journal of Machine Learning Research},
  volume = {18},
  number = {220},
  pages = {1--62},
  year = {2018}
}

@article{maathuis2015generalized,
  title={A GENERALIZED BACK-DOOR CRITERION},
  author={Maathuis, Marloes H and Colombo, Diego},
  journal={The Annals of Statistics},
  volume={43},
  number={3},
  pages={1060--1088},
  year={2015}
}

@book{spirtes2000causation,
  title={Causation, Prediction, and Search},
  author={Spirtes, Peter and Glymour, Clark N and Scheines, Richard},
  year={2000},
  publisher={MIT Press},
  edition={Second}
}

@article{zhang2008b,
  title    = {On the completeness of orientation rules for causal discovery in the presence of latent confounders and selection bias},
  journal  = {Artificial Intelligence},
  volume   = {172},
  number   = {16--17},
  pages    = {1873-1896},
  year     = {2008},
  issn     = {0004-3702},
  doi      = {10.1016/j.artint.2008.08.001},
  url      = {https://www.sciencedirect.com/science/article/pii/S0004370208001008},
  author   = {Jiji Zhang}
}

@inproceedings{jaber2022causal,
  title={Causal identification under {Markov} equivalence:
         {C}alculus, algorithm, and completeness},
  author={Jaber, Amin and Ribeiro, Adele and Zhang, Jiji and Bareinboim, Elias},
  booktitle={Advances in Neural Information Processing Systems},
  volume={35},
  pages={3679--3690},
  year={2022},
  url={https://causalai.net/r86.pdf},
  note={Full version with supplemental material ({Technical Report R-86})}
}

@article{richardson2002ancestral,
  title={Ancestral graph {M}arkov models},
  author={Richardson, Thomas and Spirtes, Peter},
  journal={The Annals of Statistics},
  volume={30},
  number={4},
  pages={962--1030},
  year={2002},
  publisher={Institute of Mathematical Statistics}
}

@inproceedings{verma1990equivalence,
  title={Equivalence and synthesis of causal models},
  author={Verma, Thomas and Pearl, Judea},
  booktitle={Proceedings of the Sixth Annual Conference on Uncertainty in Artificial Intelligence},
  pages={220--227},
  year={1990}
}

@phdthesis{zhang2006causal,
  author = {Zhang, Jiji},
  title = {Causal Inference and Reasoning in Causally Insufficient Systems},
  school = {Carnegie Mellon University},
  year = {2006}
}

@inproceedings{ali2005towards,
  title={Towards Characterizing {Markov} Equivalence Classes for Directed Acyclic Graphs with Latent Variables},
  author={Ali, R. Ayesha and Richardson, Thomas S. and Spirtes, Peter and Zhang, Jiji},
  booktitle={Proceedings of the Twenty-First Conference on Uncertainty in Artificial Intelligence},
  pages={10--17},
  year={2005}
}

@InProceedings{pmlr-vR1-spirtes97b,
  title = 	 {A Polynomial Time Algorithm for Determining {DAG} Equivalence in the Presence of Latent Variables and Selection Bias},
  author =       {Spirtes, Peter and Richardson, Thomas S.},
  booktitle = 	 {Proceedings of the Sixth International Workshop on Artificial Intelligence and Statistics},
  pages = 	 {489--500},
  year = 	 {1997},
  editor = 	 {Madigan, David and Smyth, Padhraic},
  volume = 	 {R1},
  series = 	 {Proceedings of Machine Learning Research},
  month = 	 {04--07 Jan},
  publisher =    {PMLR},
  url = 	 {https://proceedings.mlr.press/r1/spirtes97b.html},
  note =         {Reissued by PMLR on 30 March 2021.}
}

@article{wang2023sound,
  title={Sound and complete causal identification with latent variables given local background knowledge},
  author={Wang, Tian-Zuo and Qin, Tian and Zhou, Zhi-Hua},
  journal={Artificial Intelligence},
  volume={322},
  pages={103964},
  year={2023},
  publisher={Elsevier}
}

@InProceedings{pmlr-v202-wang23ag,
  title = 	 {Estimating Possible Causal Effects with Latent Variables via Adjustment},
  author =       {Wang, Tian-Zuo and Qin, Tian and Zhou, Zhi-Hua},
  booktitle = 	 {Proceedings of the 40th International Conference on Machine Learning},
  pages = 	 {36308--36335},
  year = 	 {2023},
  editor = 	 {Krause, Andreas and Brunskill, Emma and Cho, Kyunghyun and Engelhardt, Barbara and Sabato, Sivan and Scarlett, Jonathan},
  volume = 	 {202},
  series = 	 {Proceedings of Machine Learning Research},
  month = 	 {23--29 Jul},
  publisher =    {PMLR},
  url = 	 {https://proceedings.mlr.press/v202/wang23ag.html}
}

@inproceedings{zhang2012characterization,
  title={A Characterization of {Markov} Equivalence Classes for Directed Acyclic Graphs with Latent Variables},
  author={Zhang, Jiji},
  booktitle={Proceedings of the Twenty-Third Conference on Uncertainty in Artificial Intelligence},
  pages={450--457},
  year={2007},
  url={https://arxiv.org/abs/1206.5282}
}

@incollection{bareinboim2022pearl,
  title={On {Pearl’s} Hierarchy and the Foundations of Causal Inference},
  author={Bareinboim, Elias and Correa, Juan D and Ibeling, Duligur and Icard, Thomas},
  booktitle={Probabilistic and Causal Inference: The Works of Judea Pearl},
  editor={Geffner, Hector and Dechter, Rina and Halpern, Joseph Y.},
  publisher={Association for Computing Machinery},
  pages={507--556},
  year={2022}
}

@inproceedings{raghavan2025counterfactual,
  title={Counterfactual Realizability},
  author={Raghavan, Arvind and Bareinboim, Elias},
  booktitle={The Thirteenth International Conference on Learning Representations},
  pages={87098--87114},
  year={2025}
}

@article{yang2025hierarchy,
  title={A Hierarchy of Graphical Models for Counterfactual Inferences},
  author={Yang, Hongshuo and Bareinboim, Elias},
  journal={Advances in Neural Information Processing Systems},
  volume={38},
  pages={145149--145196},
  year={2025}
}

@book{fisher1935design,
  title     = {The Design of Experiments},
  author    = {Fisher, Ronald A.},
  year      = {1935},
  publisher = {Oliver \& Boyd},
  address   = {Edinburgh},
}

@inproceedings{ibeling2020probabilistic,
  title={Probabilistic reasoning across the causal hierarchy},
  author={Ibeling, Duligur and Icard, Thomas},
  booktitle={Proceedings of the AAAI Conference on Artificial Intelligence},
  volume={34},
  number={06},
  pages={10170--10177},
  year={2020}
}

@inproceedings{pearl2001direct,
  title={Direct and Indirect Effects},
  author={Pearl, Judea},
  booktitle={Proceedings of the Seventeenth Conference on Uncertainty in Artificial Intelligence},
  pages={411--420},
  year={2001},
  publisher={Morgan Kaufmann}
}

@inproceedings{correa2025counterfactual,
  title={Counterfactual graphical models: Constraints and inference},
  author={Correa, Juan D and Bareinboim, Elias},
  booktitle={Forty-second International Conference on Machine Learning},
  pages={11245--11254},
    year={2025}
}

@article{park2025structural,
  title={Structural Causal Bandits under {M}arkov Equivalence},
  author={Park, Min Woo and Arditi, Andy and Bareinboim, Elias and Lee, Sanghack},
  journal={Advances in Neural Information Processing Systems},
  volume={38},
  pages={109621--109669},
  year={2025}
}

@inproceedings{wangpolynomial,
  author = {Wang, Tian-Zuo and Du, Wen-Bo and Zhou, Zhi-Hua},
  title = {Polynomial-Delay {MAG} Listing with Novel Locally Complete Orientation Rules},
  booktitle = {Proceedings of the 42nd International Conference on Machine Learning},
  series = {Proceedings of Machine Learning Research},
  volume = {267},
  pages = {62804--62824},
  publisher = {PMLR},
  year = {2025},
  url = {https://proceedings.mlr.press/v267/wang25y.html}
}

@inproceedings{jaber2019causal,
  title={Causal identification under {Markov} equivalence: Completeness results},
  author={Jaber, Amin and Zhang, Jiji and Bareinboim, Elias},
  booktitle={International Conference on Machine Learning},
  pages={2981--2989},
  year={2019},
  organization={PMLR},
  url={https://causalai.net/r42.pdf},
  note={Full version with supplemental material}
}

@inproceedings{malinsky2019potential,
  author    = {Malinsky, Daniel and Shpitser, Ilya and Richardson, Thomas},
  title     = {A Potential Outcomes Calculus for Identifying Conditional Path-Specific Effects},
  booktitle = {Proceedings of the Twenty-Second International Conference on Artificial Intelligence and Statistics},
  series    = {Proceedings of Machine Learning Research},
  volume    = {89},
  pages     = {3080--3088},
  year      = {2019},
  publisher = {PMLR},
  url       = {https://proceedings.mlr.press/v89/malinsky19b.html}
}

@InProceedings{raghavan2026counterfactual,
  title = 	 {Causal Identification from Counterfactual Data: Completeness and Bounding Results},
  author =       {Raghavan, Arvind and Bareinboim, Elias},
  booktitle = 	 {Proceedings of the 43rd International Conference on Machine Learning},
  pages = 	 {103002--103032},
  year = 	 {2026},
  editor = 	 {Zhang, Tong and Dudik, Miroslav and Jaggi, Martin and Agarwal, Alekh and Li, Sharon and Schuurmans, Dale and Zhu, Jerry and Berkenkamp, Felix and Dong, Hanze and Bietti, Alberto},
  volume = 	 {306},
  series = 	 {Proceedings of Machine Learning Research},
  month = 	 {06--11 Jul},
  publisher =    {PMLR},
    url={https://causalai.net/r144.pdf},
  note={Full version with supplemental material}
}

@inproceedings{jaber:etal18-id-markov-eq,
  title = {A Graphical Criterion for Effect Identification in Equivalence Classes of Causal Diagrams},
  year = {2018},
  booktitle = {Proceedings of the Twenty-Seventh International Joint Conference on Artificial Intelligence},
  pages = {5024--5030},
  author = {Jaber, Amin and Zhang, Jiji and Bareinboim, Elias},
  url = {https://causalai.net/r32.pdf}
}

@inproceedings{tian:04-joint,
  author = {Tian, Jin},
  title = {Identifying Conditional Causal Effects},
  booktitle = {Proceedings of the Twentieth Conference on Uncertainty in Artificial Intelligence},
  year = {2004},
  pages = {561--568},
  publisher = {AUAI Press},
  url = {https://faculty.sites.iastate.edu/jtian/files/inline-files/uai-04.pdf}
}

@article{opatrny1979Ordering,
  author = {Opatrny, Jaroslav},
  title = {Total Ordering Problem},
  journal = {SIAM Journal on Computing},
  year = {1979},
  volume = {8},
  number = {1},
  pages = {111--114},
  doi = {10.1137/0208008}
}

@inproceedings{hu2020faster,
  author = {Hu, Zhongyi and Evans, Robin},
  title = {Faster Algorithms for {Markov} Equivalence},
  booktitle = {Proceedings of the 36th Conference on Uncertainty in Artificial Intelligence},
  series = {Proceedings of Machine Learning Research},
  volume = {124},
  pages = {739--748},
  year = {2020},
  publisher = {PMLR},
  url = {https://proceedings.mlr.press/v124/hu20a.html}
}

@inproceedings{zhangSpirtes2005Transformational,
  title = {A Transformational Characterization of {Markov} Equivalence for Directed Acyclic Graphs with Latent Variables},
  year = {2005},
  booktitle = {Proceedings of the Twenty-First Conference on Uncertainty in Artificial Intelligence},
  author = {Zhang, Jiji and Spirtes, Peter},
  pages = {667--674},
  publisher = {AUAI Press}
}

@InProceedings{pmlr-v216-kivva23a,
  title = 	 {On Identifiability of Conditional Causal Effects},
  author =       {Kivva, Yaroslav and Etesami, Jalal and Kiyavash, Negar},
  booktitle = 	 {Proceedings of the Thirty-Ninth Conference on Uncertainty in Artificial Intelligence},
  pages = 	 {1078--1086},
  year = 	 {2023},
  editor = 	 {Evans, Robin J. and Shpitser, Ilya},
  volume = 	 {216},
  series = 	 {Proceedings of Machine Learning Research},
  month = 	 {31 Jul--04 Aug},
  publisher =    {PMLR},
  url = 	 {https://proceedings.mlr.press/v216/kivva23a.html}
}

@inproceedings{lean4,
  author={de Moura, Leonardo and Ullrich, Sebastian},
  title={The {Lean} 4 Theorem Prover and Programming Language},
  booktitle={Automated Deduction -- {CADE} 28},
  series={Lecture Notes in Computer Science},
  volume={12699},
  pages={625--635},
  publisher={Springer},
  year={2021},
  doi={10.1007/978-3-030-79876-5_37}
}

\clearpage
\appendix
\onecolumn

\renewcommand{\baselinestretch}{0.5}\normalsize
\noindent\rule{\linewidth}{1pt}
\begingroup
\hypersetup{linktoc=page}
\tableofcontents
\endgroup
\noindent\rule{\linewidth}{1pt}
\renewcommand{\baselinestretch}{1.0}\normalsize

\section{Background}\label[appendix]{app:background}
\paragraph{Graphical notation.}
If there is an edge between two vertices $X$ and $Y$ in $\mc{G}$, we say that the two vertices are \textit{adjacent} in $\mc{G}$, denoted by $Y \in \adj(X)_\mc{G}$ or $X \in \adj(Y)_\mc{G}$. A \textit{path} is a sequence of distinct vertices, with a specified edge connecting each consecutive pair. When two vertices are joined by both a directed and a bidirected edge, the path specifies which edge is traversed. If a path consists of directed edges all pointing from the first vertex toward the last, we say the path is \textit{directed}. A non-endpoint vertex is a \textit{collider} on a path when both adjacent path edges have arrowheads at that vertex, as in $A\to B\gets C$. Otherwise, it is a non-collider on that path.

We use kinship notation for graphical relationships: parents ($\Pa$), children ($\Ch$), ancestors ($\An$), and descendants ($\De$). 
\begin{itemize}
    \item $\Pa(X)_{\mc{G}}$ (parents of $X$ in $\mc{G}$): the set $\{Z_i\}$ such that there exists a directed edge $Z_i \to X$ in $\mc{G}$. 

    \item $\Ch(X)_{\mc{G}}$ (children of $X$ in $\mc{G}$): the set $\{Z_i\}$ such that there exists a directed edge $X \to Z_i$ in $\mc{G}$. 

    \item $\An(X)_{\mc{G}}$ (ancestors of $X$ in $\mc{G}$): the set $\{Z_i\}$ such that there exists a directed path $Z_i \to \cdots  \to X$ in $\mc{G}$. 

    \item $\De(X)_{\mc{G}}$ (descendants of $X$ in $\mc{G}$): the set $\{Z_i\}$ such that there exists a directed path $X \to \cdots  \to Z_i$ in $\mc{G}$. 
\end{itemize}
Ancestors and descendants include the variable itself. For a set of variables, we define the ancestral set as $\An(\mf{X})_{\mc{G}} = \bigcup_{X\in\mf{X}} \An(X)_{\mc{G}}$, and similarly for other relationships. 

\subsection{Ancestral Graph Representations} 

\paragraph{Ancestral graphs.} 
Ancestral graphs are designed to capture graph structures without explicitly modeling unobserved latent variables. While directed edges between vertices in a causal diagram represent a possible direct causal link between them, in ancestral graphs, directed edges instead represent ancestral relationships. Similar to the absence of directed cycles in causal diagrams, ancestral graphs do not permit an \textit{almost directed cycle}, which occurs when $X \leftrightarrow Y$ is present while $X$ is an ancestor of $Y$. 

\paragraph{Maximal ancestral graphs.} We consider the case without selection variables, so undirected edges are excluded. A mixed graph is called a \textit{maximal ancestral graph} (MAG) if the two conditions hold:
\begin{itemize}
    \item[1] \textbf{Ancestral}. It does not contain any directed or almost directed cycles; and 

    \item[2] \textbf{Maximal}. There is no inducing path relative to the empty set\footnote{An \textit{inducing path} relative to $\mf{A}$ is defined as a path where (1) every non-endpoint vertex not in $\mf{A}$ is a collider, and (2) every collider is an ancestor of at least one endpoint. } between any two non-adjacent vertices. 
\end{itemize}

The \textit{skeleton} is obtained by ignoring all endpoint marks. A triple $\langle A,B,C\rangle$ is \textit{unshielded} if $A$ and $B$ are adjacent, $B$ and $C$ are adjacent, and $A$ and $C$ are not adjacent. A path is \textit{uncovered} if every consecutive triple on the path is unshielded. This condition concerns vertices two steps apart; it does not, by itself, prohibit every edge between nonconsecutive vertices. 
\begin{definition}[Discriminating path]
  A path $p = \langle X, \cdots, W,Z,Y \rangle$ is a \textit{discriminating path} for $Z$ if: 
  \begin{itemize}
    \item $p$ includes at least three edges;
    \item $Z$ is a non-endpoint vertex on $p$, and is adjacent to $Y$ on $p$; and
    \item $X$ is not adjacent to $Y$, and every vertex between $X$ and $Z$ is a collider on $p$ and is a parent of $Y$.   
  \end{itemize}
\end{definition}
Using this structure, we have the following graphical characterization for when two MAGs are Markov equivalent.
\begin{lemma}[Graphical characterization of MEC \citep{pmlr-vR1-spirtes97b,zhang2012characterization}]\label{lem: MEC}
    Two MAGs over the same set of vertices are Markov equivalent \textit{if and only if}:
    \begin{itemize}
        \item[1.] they have the same skeleton; 
        \item[2.] they have the same unshielded colliders; and
        \item[3.] for every path that is discriminating for the same vertex in both graphs, that vertex has the same collider status on the path in the two graphs.
    \end{itemize}
\end{lemma}

\paragraph{Partial mixed graphs.} A \textit{partial mixed graph} (PMG) has endpoint marks drawn from  tails ($-$), arrowheads ($\mathord{>}$), and circles ($\circ$). A circle mark denotes an undetermined mark that can be either an arrowhead or a tail. In addition, we use an asterisk ($*$) as a wildcard to denote any possible mark. 

In a PMG, if every endpoint mark along the path is a circle, the path is called a \textit{circle path}, and each edge is called a \textit{circle edge} ($\,\cedge\,$). An edge is a \textit{partially directed edge} ($\,\cdedge$) if it has both a circle and an arrowhead. A \textit{bucket} is a maximal set of vertices connected by circle paths. A vertex incident to no circle edge forms a singleton bucket. For a PMG $\mc{Q}$ obtained by orienting circles in a PAG $\mc{P}$, $[\mc{Q}]$ denotes the MAGs in $[\mc{P}]$ that agree with every non-circle mark in $\mc{Q}$.

A path $\langle X (= V_0), V_1, \cdots, Y (= V_k) \rangle$ is \textit{possibly directed} from $X$ to $Y$ if, for every $i < k$, the edge between $V_i$ and $V_{i+1}$ has no arrowhead at $V_i$ and no tail at $V_{i+1}$. We use kinship notation for graphical relationships in PMGs, with the prefix $\Poss$: \textit{possible ancestors} ($\Poss\An$) and \textit{possible descendants} ($\Poss\De$). 
\begin{itemize}
    \item $\Poss\An(X)_{\mc{Q}}$ (possible ancestors of $X$ in $\mc{Q}$): the set $\{Z_i\}$ such that there exists a possibly directed path from $Z_i$ to $X$ in $\mc{Q}$. 

    \item $\Poss\De(X)_{\mc{Q}}$ (possible descendants of $X$ in $\mc{Q}$): the set $\{Z_i\}$ such that there exists a possibly directed path from $X$ to $Z_i$ in $\mc{Q}$. 
\end{itemize}
Both possible ancestors and possible descendants include the variable itself. For a set of variables $\mf{X}$, define $\Poss\An(\mf{X})_{\mc{Q}} = \bigcup_{X \in \mf{X}} \Poss\An(X)_{\mc{Q}}$, and define $\Poss\De(\mf{X})_{\mc{Q}}$ analogously. 

\paragraph{Partial ancestral graphs.} A \textit{partial ancestral graph} (PAG) \citep{richardson2002ancestral,ali2005towards,zhang2006causal,zhang2008a,zhang2008b}, denoted by $\mc{P}$, is a PMG representing a Markov equivalence class of MAGs. Every MAG $\mc{M}$ represented by a PAG has the same skeleton as $\mc{P}$, and the non-circle marks in $\mc{P}$ are identical to those in $\mc{M}$. Every circle in $\mc{P}$ corresponds to a non-invariant mark among the represented MAGs. 

\paragraph{Visibility.}  In the context of ancestral graphs, it is crucial to be able to identify edges that are not confounded. A directed edge $X \to Y$ is \textit{visible} if no DAG whose corresponding MAG is the given MAG (or belongs to the class represented by the given PAG) contains an inducing path between $X$ and $Y$, relative to its latent vertices, that is into $X$. We refer to any edge that is not visible as \textit{invisible}. For induced subgraphs, we retain the model class specified by the full PMG $\mc{Q}$. Let $\mc{D}$ be a DAG over observed vertices $\mf{V}$ and unobserved vertices $\mf{U}$ whose corresponding MAG belongs to $[\mc{Q}]$. A directed edge $X \to Y$ in $\mc{Q}[\mf{A}]$ is visible relative to this class if no such DAG contains an inducing path into $X$ between $X$ and $Y$ in $\mc{D}[\mf{A} \cup \mf{U}]$, relative to $\mf{U}$. The latent vertices are retained when the observed vertex set is restricted to $\mf{A}$. 

\begin{lemma}[Graphical characterization of visibility \citep{zhang2006causal, maathuis2015generalized}]\label{lem: visible}
A directed edge $X \to Y$ in a MAG or PAG is visible if and only if there exists a vertex $Z$ not adjacent to $Y$ for which at least one of the following conditions holds:
\begin{itemize}[leftmargin=10mm]
    \item[1.] $Z$ and $X$ are joined by an edge with an arrowhead at $X$. 

    \item[2.] A collider path\footnote{A path is called a \textit{collider path} if all non-endpoint vertices along the path are colliders.} from $Z$ to $X$ has an arrowhead at $X$, and all its non-endpoint vertices are parents of $Y$. 
\end{itemize}
\end{lemma} 
The criterion is evaluated in the full MAG or PAG, relative to its represented causal model class. For a PAG, the edge or collider path establishing visibility is preserved in every represented MAG. Conversely, if the criterion fails in the PAG, there is a represented MAG in which the directed edge is invisible \citep{perkovic2018complete}. For an induced subgraph retaining the full graph's model class, the path establishing visibility may contain observed vertices outside that subgraph. We therefore retain the visibility determined in the full graph. 


\subsection{Background Results} 

%
\begin{lemma}[Lemmas~6--7 in \citet{jaber:etal18-id-markov-eq}]
\label{lem:lem 6-7 in jaber2018}
    Let $\mc{G}$ be a compatible causal diagram and $\mc{M}$ the MAG it induces. A bidirected path between $A$ and $B$ in $\mc{G}$ gives a collider path between $A$ and $B$ in $\mc{M}$ with no visible edge whose vertices lie on the bidirected path. A shortest such path is itself a collider path between $A$ and $B$ in $\mc{P}$ with no visible edge. 
\end{lemma}

\begin{lemma}[Lemma~1 in \citet{jaber:etal18-id-markov-eq}]
\label{lem:lem 1 in jaber2018}
The buckets admit a partial topological order consistent with every compatible causal diagram. Every edge between different buckets has an arrowhead at its endpoint in the later bucket. Every prefix of this order is ancestral in each such diagram.
\end{lemma}

\begin{lemma}[Lemma~14 in \citet{jaber:etal18-id-markov-eq}]
\label{lem: lem 14 in jaber2018}
If $A,B$ share a bucket, every edge between them is $A\cedge B$.
For $C\notin\{A,B\}$, $C\adedge A\ \Longleftrightarrow\ C\adedge B$ and $C\bedge A\ \Longleftrightarrow\ C\bedge B$. 
\end{lemma}

\begin{lemma}[Lemma~6 in \citet{jaber2022causal}]
\label{lem: lem 6 in jaber2022}
Replace each {$\cdedge$} by $\to$ and orient each bucket acyclically without unshielded colliders. The result belongs to $[\mc{P}]$; for any specified $X$, one can choose the orientations with no new arrowhead at $X$.
\end{lemma}

\begin{lemma}[Lemma~7 in \citet{jaber2022causal}]
\label{lem: lem 7 in jaber2022} Let $\mc{M}$ be a MAG of the form in \Cref{lem: lem 6 in jaber2022} with no new arrowhead at $X$. Each $X \cedge Y$, $X\cdedge Y$, or invisible $X \to Y$ in $\mc{P}$ becomes an invisible $X\to Y$ in $\mc{M}$. 
\end{lemma}

\begin{lemma}[Lemma~10 in \citet{jaber2022causal}]
\label{lem: lem 10 in jaber2022}
Let $\mc{M}$ be a MAG. If $A \to B$ is invisible in $\mc{M}$, retain the directed edges of $\mc{M}$, replace its bidirected edges by latent common parents, and add a latent common parent of $A,B$. The resulting DAG induces $\mc M$.
\end{lemma}

\subsection{Local Transformation} 

We define a \textit{local transformation} \citep{wang2023sound} at $A \in \mf{V}$ as a set $\mf{C} \subseteq \{V \in \Adj(A)_{\mc{Q}} : A \caedge V\}$.
The vertices in $\mf{C}$ are those whose edges with a circle mark at $A$ will be oriented with arrowheads at $A$. That is, for $V \in \mf{C}$ and $V' \in \{U \in \Adj(A)_{\mc{Q}} : A \caedge U\} \setminus \mf{C}$, the local transformation places an arrowhead at $A$ on the first edge and a tail at $A$ on the second edge, with $\mc{R}_{11}$ completing the latter as a directed edge. 
\begin{itemize}
    \item $\mc{R}_{11}$. If $X \ucedge Y$, then orient $X \ucedge Y$ as $X \to Y$.
\end{itemize}
The rule $\mc{R}_{11}$ naturally follows from the absence of selection bias. The resulting local orientation is $V \acedge A \caedge V' \implies V \adedge A \to V'$. 

We say that a local transformation is \textit{valid} if at least one MAG in $[\mc{Q}]$ is consistent with all of its chosen orientations. \citet{wang2023sound} prove that the rules $\mc{R}_1$--$\mc{R}_3$, $\mc{R}_4'$, $\mc{R}_8$--$\mc{R}_{10}$, and $\mc{R}_{11}$ are sound and complete for incorporating local transformations into a PAG. We omit three rules $\mc{R}_5$--$\mc{R}_7$ due to the absence of selection bias. 
\begin{itemize}
    \item  $\mc{R}_1$. If $X \adedge Z \caedge Y$, and $X$ and $Y$ are not adjacent, then orient $Z \caedge Y$ as $Z \to Y$.
    
    \item $\mc{R}_2$. If $X \to Z \adedge Y$  or $X \adedge Z \to Y$, and $X \acedge Y$, then orient $X \acedge Y$ as $X \adedge Y$.
    
    \item $\mc{R}_3$. If $X \adedge Z \daedge Y$, $X \acedge W \caedge Y$, $X$ and $Y$ are not adjacent, and $W \acedge Z$, then orient $W \acedge Z$ as $W \adedge Z$.
    
    \item $\mc{R}'_4$. If $\langle X, \cdots, W,Z,Y \rangle$ is a discriminating path between $X$ and $Y$ for $Z$, and $Z \cdedge Y$, then orient $Z \cdedge Y$ as $Z \to Y$.
    
    \item $\mc{R}_8$. If $X \to Z \to Y$, and $X \cdedge Y$, then orient $X \cdedge Y$ as $X \to Y$. 

    \item $\mc{R}_9$. If $X \cdedge Y$, and $p = \langle X, Z, W, \cdots, Y \rangle $ is an uncovered possibly directed path from $X$ to $Y$ such that $Z$ and $Y$ are not adjacent, then orient $X \cdedge Y$ as $X \to Y$.
    
    \item $\mc{R}_{10}$. Suppose $X \cdedge Y$, $Z \to Y \gets W$, $p_1$ is an uncovered possibly directed path from $X$ to $Z$, and $p_2$ is an uncovered possibly directed path from $X$ to $W$. Let $U$ be the vertex adjacent to $X$ on $p_1$ ($U$ could be $Z$), and $V$ be the vertex adjacent to $X$ on $p_2$ ($V$ could be $W$). If $U$ and $V$ are distinct, and not adjacent, then orient $X \cdedge Y$ as $X \to Y$.
\end{itemize}
After a valid local transformation, we apply the rules until no further orientation is possible. The resulting PMG records every endpoint mark shared by all remaining compatible MAGs. 
\begin{lemma}[Theorem~3 and Remark~3 in \citet{wang2023sound}]\label{lem: wang2023 thm 3}
    Let $\mc{Q}$ be a PMG obtained from a PAG $\mc{P}$ by applying valid local transformations and the orientation rules to closure after each transformation. A candidate $\mf{C}$ at a vertex $A$ is valid exactly when the following conditions hold: 
    \begin{itemize}
    \item[1.] $\Poss\De(A)_{\mc{Q}\setminus \mf{C}} \cap \Pa(\mf{C})_\mc{Q} = \varnothing$.
    
    \item[2.] $\mc{Q}[\mf{C}]$ is complete, i.e., the vertices of $\mf{C}$ are pairwise adjacent in $\mc{Q}$.
    
    \item[3.] Let $\mf{S} = \Poss\De(A)_{\mc{Q}\setminus \mf{C}}\setminus\{A\}$ and, before making the following temporary orientations, fix $\mf{F}_U := \{V \in \mf{C} \cup \{A\} : V \acedge U \text{~in~} \mc{Q}\}$. In $\mc{Q}[\mf{S}]$, repeatedly require $U \to V$ on an original circle edge $U \cedge V$ if $\mf{F}_U \setminus \mf{F}_V \neq \varnothing$, or if $\mf{F}_U = \mf{F}_V$ and some $T \in \mf{S}$ non-adjacent to $V$ has $T \to U \cedge V$. These requirements must introduce no new unshielded collider and must not require opposite directions on the same original circle edge. 
\end{itemize}
\end{lemma}
The PMG incorporating local transformations satisfies the properties below. 
\begin{lemma}[Theorems~1--2 in \citet{wang2023sound}]\label{lem: wang2023 thm 1 and 2}
    Let $\mc{Q}$ be obtained from a PAG $\mc{P}$ by valid local transformations and orientation closure, as specified above. Then $\mc{Q}$ satisfies the following properties:
    \begin{itemize}
        \item\textbf{Closed.~} $\mc{Q}$ is closed under the orientation rules.
        
        \item\textbf{Invariant.~} The arrowheads ($\mathord{>}$) and tails ($-$) in $\mc{Q}$ are invariant in all the MAGs in $[\mc{P}]$ consistent with the chosen orientations of the applied local transformations. 

        \item\textbf{Chordal.~}\footnote{A graph is \textit{chordal} if any cycle of length four or more has a chord, which refers to an edge joining two vertices that are not adjacent in the cycle.} Buckets in $\mc{Q}$ are chordal.
        
        \item\textbf{Balanced.~} For any three vertices $A, B, C$ in $\mc{Q}$, if $A \adedge B \caedge C$, then there is an edge between $A$ and $C$ with an arrowhead at $C$, namely, $A \adedge C$. Furthermore, if the edge between $A$ and $B$ is $A \to B$, then the edge between $A$ and $C$ is either $A \to C$ or $A \cdedge C$ (i.e., it is not $A \bedge C$).
        
        \item\textbf{Complete.~} For each circle at $A$ on any edge $A \caedge B$ in $\mc{Q}$, there exist MAGs $\mc{M}_1$ and $\mc{M}_2$ consistent with $\mc{Q}$ such that $A \daedge B$ in $\mc{M}_1$ and $A \to B$ in $\mc{M}_2$. 
    \end{itemize}    
\end{lemma}

\begin{lemma}[Lemma 16.1 in \citet{wang2023sound}]\label{lem: wang2023 lem 16.1}
    Let $\mc{Q}$ be obtained from a PAG by valid local transformations and orientation closure, as specified above. Replace every $\cdedge$ edge in $\mc{Q}$ with a directed edge and orient each bucket into a DAG without unshielded colliders. Every graph obtained by these simultaneous choices is a MAG in $[\mc{Q}]$. 
\end{lemma}

\subsection{Counterfactual Factor and Counterfactual Identification}

For $\mf{T} \subseteq \mf{V}$, let $\cc_{\mc{G}[\mf{T}]}$ denote the collection of vertex sets of all c-components of $\mc{G}[\mf{T}]$. 

\begin{lemma}[Lemma~2 in \citet{tian:04-joint}]\label{lem: lemma 2 in tian}
For $\mf{T} \subseteq \mf{V}$, we have:
\begin{align*}
    Q[\mf{T}](\mf{v}) = \prod_{\mf{H} \in \cc_{\mc{G}[\mf{T}]}} Q[\mf{H}](\mf{v}).    
\end{align*}
For a topological order $V_1 \prec \cdots \prec V_m$ of $\mc{G}[\mf{T}]$, let
$\mf{H}^{\leq i}=\{V_1, \cdots, V_i\}$ and $\mf{H}^{\leq 0} = \varnothing$. For each $\mf{H} \in \cc_{\mc{G}[\mf{T}]}$, the factor is:
\begin{align*}
    Q[\mf{H}](\mf{v})
    =\prod_{i:V_i\in\mf{H}}
 \frac{Q[\mf{H}^{\leq i}](\mf{v})}{Q[\mf{H}^{\leq i-1}](\mf{v})},
 \qquad
 Q[\mf{H}^{\leq i}](\mf{v})
 = \sum_{\mf{v} \cap (\mf{T} \setminus \mf{H}^{\leq i})}Q[\mf{T}](\mf{v}).
\end{align*}
\end{lemma}
\begin{lemma}[Lemma~3 in \citet{tian:04-joint}]\label{lem: lemma 3 in tian}
If $\mf{W} \subseteq \mf{C}$ is ancestral in $\mc{G}[\mf{C}]$, then:
\begin{align*}
    \sum_{\mf{v}\cap(\mf{C} \setminus \mf{W})}Q[\mf{C}](\mf{v})
       = Q[\mf{W}](\mf{v}). 
\end{align*}
\end{lemma}

\begin{algorithm}[t]
\caption{{\Identify}$(\mf{C},\mf{T},Q)$ for a fixed PAG $\mc{P}$; adapted from \citet{jaber2022causal}}
\label{alg:identify}
\small
\begin{algorithmic}[1]
\REQUIRE Original PAG $\mc P$; $\mf{C} \subseteq\mf{T} \subseteq \mf{V}$,
  where $\mf{T}$ is a union of buckets of $\mc{P}$; an expression $Q = Q[\mf{T}]$.
\ENSURE An expression for $Q[\mf{C}]$, or {\FAIL}.

\STATE On the outermost call, fix a topological order $\prec$ extending the partial topological order of the buckets of $\mc{P}$ and initialize an empty cache $\mathds{K}$ of factor expressions. Use this order and cache in every recursive call, restrict the order to the retained buckets, and choose the first bucket satisfying the required condition. 

\STATE \textbf{if} $\mf{C} = \varnothing$ \textbf{then return} $1$.


\STATE \textbf{if} a bucket of $\mc P[\mf{T}]$ intersects both
  $\mf{C}$ and $\mf{T}\setminus\mf{C}$ \textbf{then return} {\FAIL}.

\vspace{0.2em}

\STATE \textbf{if} $\mathds{K}[\mf{B}]$ is stored for every original bucket $\mf{B}\subseteq\mf{C}$ \textbf{then return} $\prod_{\mf{B}\subseteq\mf{C}}\mathds{K}[\mf{B}]$.

\IF{$\mf{C}=\mf{T}$}
    \FOR{each bucket $\mf{B} \subseteq \mf{C}$ whose factor has not been stored in $\mathds{K}$}
        
        \STATE Set $\mf{H}_{\mf{B}}=\bigcup\{\mf{B}'\subseteq\mf{C}:\mf{B}'\text{ is a bucket and }\mf{B}'\prec\mf{B}\}$.
        \STATE Store $\mathds{K}[\mf{B}] = \dfrac{\sum_{\mf{t}\setminus(\mf{H}_{\mf{B}}\cup\mf{B})}Q}{\sum_{\mf{t}\setminus\mf{H}_{\mf{B}}}Q}$.
    \ENDFOR
    \STATE \textbf{return} $Q$.
\ENDIF

\vspace{0.2em}

\IF{there is a bucket $\mf{B}$ of $\mc P[\mf{T}]$ with
  $\mf{B}\subseteq\mf{T}\setminus\mf{C}$ and
  $\pc(\mf{B})_{\mc P[\mf{T}]}\cap
    \Poss\De(\mf{B})_{\mc P[\mf{T}]}\subseteq\mf{B}$}

    \STATE Set $\mf{H} = \mf{T} \setminus \Poss\De(\mf{B})_{\mc{P}[\mf{T}]}$. 
  
  
    \STATE \textbf{return}
    ${\Identify}(\mf{C},\mf{T}\setminus\mf{B}, \dfrac{Q \sum_{\mf{t}\setminus \mf{H}} Q}
    {\sum_{\mf{t} \setminus (\mf{B} \cup \mf{H})} Q})$. 
\ELSE
  \IF{there is a bucket $\mf{B}$ of $\mc P[\mf{C}]$ with
    $\mc R^{\mf{C}}_{\mf{B}}\subsetneq\mf{C}$}
    \STATE Set $\mf A=\mc R^{\mf{C}}_{\mf{B}}$,
      $\mf D=\mc R^{\mf{C}}_{\mf{C}\setminus\mf A}$, and
      $\mf I=\mf A\cap\mf D$.
    \STATE \textbf{return} $\dfrac{{\Identify}(\mf A,\mf{T},Q) \cdot {\Identify}(\mf D,\mf{T},Q)}{{\Identify}(\mf I,\mf{T},Q)}$. \hfill$\triangleright$ Call {\Identify} for $\mf{A},\mf{D},\mf{I}$ in this order. Return {\FAIL} on the first failure. 
  \ELSE
    \STATE \textbf{return} {\FAIL}.
  \ENDIF
\ENDIF
\end{algorithmic}
\end{algorithm}

\begin{algorithm}[t]
\caption{IDP$(\mc P,\mf x,\mf y,P(\mf V))$ adapted from \citet{jaber2022causal}}
\label{alg:idp}
\small
\begin{algorithmic}[1]
    
    \REQUIRE A PAG $\mc{P}$, disjoint sets $\mf{X},\mf{Y}\subseteq\mf{V}$
    with assignments $\mf{x},\mf{y}$, and a positive observational distribution $P(\mf{V})$. 
    
    \ENSURE An expression for $P(\mf{y} \mid do(\mf{x}))$, or {\FAIL}.

    \STATE Set $\mf{D} = \Poss\An(\mf{Y})_{\mc{P} \setminus \mf{X}}$.

    \STATE Compute $Q=\Identify(\mf D,\mf V,P(\mf V))$;
    \textbf{if} $Q=\FAIL$, \textbf{then return} $\FAIL$.
    
    \STATE \textbf{return} $\sum_{\mf {d} \setminus \mf{Y}} Q$.
    \end{algorithmic}
\end{algorithm}

\paragraph{The {\Identify} subroutine.} The ordinary {\Identify} procedure of \citet{tian:02} extracts a c-factor from another c-factor in a known causal diagram. Its PAG counterpart in Algorithm~1 of \citet{jaber2022causal} uses bucket removal and region decomposition. We use the implementation in \Cref{alg:identify}, derived from that algorithm and the region decomposition in Proposition~5 of \citet{jaber2022causal}. In particular, $\Identify(\mf{C},\mf{V},P(\mf{V}))$ targets $Q[\mf{C}] = P(\mf{c} \mid do(\mf{v} \setminus \mf{C}))$. The output is an identifying expression or $\FAIL$. 

At each outermost call, we fix an order $\prec$ of the buckets of $\mc{P}$ consistent with their partial topological order and create an empty cache $\mathds{K}$. All recursive calls share this cache and keep the same relative bucket order. For each bucket $\mf{B}$, $\mathds{K}[\mf{B}]$ stores the factor assigned to that bucket by decomposing the target distribution in the fixed bucket order. When $\mf{C} = \mf{T}$, we compute from $Q$ any bucket factors not yet stored, store them, and return $Q$. If the factors for all buckets in $\mf{C}$ are already stored, we return their product without further recursion. 

We keep the original bucket-removal step and region decomposition. Line~3 is not part of Algorithm~1 of \citet{jaber2022causal}, but it changes no outcome. Every recursive target is a union of buckets, so line~3 can apply only to the outermost call. In the original procedure, a bucket meeting both $\mf{C}$ and $\mf{T}\setminus\mf{C}$ cannot be removed at that step, and at a region decomposition at least one of $\mf{A},\mf{D}\subseteq\mf{C}$ again meets that bucket only partially. Thus $\varnothing \neq \mf{C} \subsetneq \mf{T}$ along at least one branch, so that procedure also returns {\FAIL}. For the selected bucket $\mf{B}^\ast$, let $\mf{A} = \mc{R}_{\mf{B}^\ast}^{\mf{C}}$,
$\mf{D} = \mc{R}_{\mf{C} \setminus \mf{A}}^{\mf{C}}$, and $\mf{I} = \mf{A} \cap \mf{D}$. We evaluate the recursive calls for $\mf{A}$, $\mf{D}$, and $\mf{I}$ sequentially using the shared cache. If any call returns {\FAIL}, we return {\FAIL}. Otherwise, we multiply the results for $\mf{A}$ and $\mf{D}$ and divide by the result for $\mf{I}$. Each successful call caches the factor for every bucket in its target, so later calls can reuse those factors. This reuse is justified by the proof of Proposition~5 of \citet{jaber2022causal} under the fixed bucket order. The proof of our \Cref{prop: complexity of ctfIDP} in \Cref{sec: complexity of ctfIDP} establishes correctness and polynomial running time.

\begin{theorem}[Proposition~4 and Theorem~3 in \citet{jaber2022causal}]\label{thm: correctness of IDP}
    For disjoint $\mf{X},\mf{Y}$, {\IDP} (\Cref{alg:idp}) terminates and identifies $P(\mf{y} \mid do(\mf{x}))$ exactly when this effect is identifiable from $P(\mf{V})$ and $\mc{P}$.   
\end{theorem}

A proper path from $\mf X$ to $\mf Y$ has no internal vertex in $\mf{X} \cup \mf{Y}$. A source of an oriented bucket has no parent within that bucket.

\begin{lemma}[Consequence of Lemmas~2--3 and Theorem~4 in
\citet{jaber2019causal}]\label{lem: background-idp-failure-structure}
Suppose {\IDP} returns {\FAIL} and every proper possibly directed path
from $\mf{X}$ to $\mf{Y}$ starts with a visible edge. Then there exist a MAG $\mc{M} \in [\mc{P}]$ of the form in \Cref{lem: lem 6 in jaber2022} and $\varnothing \neq \mf{C} \subsetneq \mf{T} \subseteq \mf{V}$ satisfying the following properties:
\begin{itemize}
    \item[1.] $\mf{C} \subseteq \An(\mf{Y})_{\mc{M}\setminus \mf{X}}$ and $(\mf{T} \setminus \mf{C}) \cap\mf X \neq \varnothing$; 

    \item[2.] $\mc M[\mf{C}]$  is bidirected-connected; and

    \item[3.] for every  $V \in \mf{T} \setminus \mf{C}$, there exists $W \in \Ch(V)_{\mc{M}[\mf{T}]}$ such that $V \bedge \cdots \bedge W$ in $\mc{M}[\mf{T}]$. 
\end{itemize}
The construction chooses one source from each relevant original bucket and then only deletes selected vertices; thus $\mf{T}$ contains at most one such source per bucket. The compatible causal diagram constructed in the proof of Theorem~4 of \citet{jaber2019causal} retains all directed and bidirected edges of $\mc{M}$. 
\end{lemma}
\begin{proof}[Proof of \Cref{lem: background-idp-failure-structure}]
We first relate the failure of the implemented IDP to the procedure used in \citet{jaber2019causal}. By the proof of \Cref{prop: complexity of ctfIDP}, using the cache does not change whether the outermost {\Identify} call succeeds. Proposition~3 of \citet{jaber2022causal} therefore transfers this failure to the earlier IDP procedure.

We now use the assumption that every proper possibly directed path from $\mf{X}$ to $\mf{Y}$ starts with a visible edge. Under this assumption, the construction in Lemma~2 of \citet{jaber2019causal} gives a MAG $\mc{M} \in [\mc{P}]$ and selects one source in each relevant bucket. We consider the subgraph of $\mc{M}$ induced by these selected vertices. Lemma~5 of \citet{jaber2019causal} establishes the graphical conditions needed to apply its Lemma~8 to this induced subgraph. The proof of Lemma 3 in the extended
version of \citet{jaber2019causal} applies Lemmas~5 and~8 to this subgraph and deletes only selected vertices. 

We apply Lemma~3 of \citet{jaber2019causal} to obtain $\mf{C} \subseteq \mf{T}$ with $\mf{C} \subseteq \An(\mf{Y})_{\mc{M}\setminus \mf{X}}$ and $(\mf{T} \setminus \mf{C}) \cap\mf X \neq \varnothing$. The same lemma gives bidirected connectivity of $\mc{M}[\mf{C}]$ and, for every $V \in \mf{T} \setminus \mf{C}$, a child in $\mc{M}[\mf{T}]$ joined to $V$ by a bidirected path in that subgraph. These conclusions give the three asserted properties, and the non-empty intersection with $\mf{X}$ makes the inclusion $\mf{C} \subsetneq \mf{T}$ strict. Finally, we use the compatible causal diagram from the proof of Theorem~4 of \citet{jaber2019causal}; it retains all directed and bidirected edges of the selected MAG $\mc{M}$. 
\end{proof}

\begin{theorem}[Theorem~3 in \citet{jaber2019causal}]\label{thm: thm3 in jaber2019}
    If a proper possibly directed path from $\mf{X}$ to $\mf{Y}$ starts with an invisible edge, $P(\mf{y} \mid do(\mf{x}))$ is non-identifiable from $P(\mf{V})$ and $\mc{P}$. 
\end{theorem}

\begin{definition}[Forest and hedge \citep{shpitser2006identification}]
\label{def:background-forest-hedge}
An $\mf{R}$-rooted c-forest is a bidirected-connected causal diagram with root set $\mf R$ and at most one child per vertex. Let $\mc{H}' \subsetneq \mc{H} \subseteq \mc{G}$ be two such forests with the same root set $\mf{R}$ and vertex sets $\mf{F}',\mf{F}$. They form a hedge for $P(\mf{y} \mid do(\mf{x}))$ when:
\begin{align*}
    \mf{F}\cap\mf X\ne\varnothing,\qquad
    \mf{F}'\cap\mf X=\varnothing,\qquad
    \mf R\subseteq\An(\mf Y)_{\mc{G}_{\overline{\mf X}}}.    
\end{align*}
\end{definition}
The roots are the vertices without children in the selected forest.

\begin{theorem}[Theorems~4 and 6 in \citet{shpitser2006identification}]
\label{thm:background-forest-hedge}
A hedge implies non-identifiability from $P(\mf{V})$. If the ID algorithm returns {\FAIL}, it produces a hedge for a subquery of the effect being identified. 
\end{theorem}

\begin{lemma}[Figure~5 and Theorem~8 in \citet{shpitser2006identification}]
\label{lem:background-c-factor-failure}
Let $\mf{C}\subsetneq\mf{T}$, with $\mc{G}[\mf{C}]$ and
$\mc{G}[\mf{T}]$ each bidirected-connected. If the ordinary $\Identify(\mf{C},\mf{T},Q[\mf{T}])$ procedure for $\mc{G}$ returns {\FAIL}, some $\mf{C} \subsetneq \mf{F} \subseteq \mf{T}$ satisfies:
\begin{align*}
 \mc{G}[\mf{F}]\text{ is bidirected-connected},
 \qquad \An(\mf{C})_{\mc{G}[\mf{F}]} = \mf{F}.   
\end{align*}
\end{lemma}
\begin{proof}[Proof of \Cref{lem:background-c-factor-failure}]
    We follow the ordinary {\Identify} recursion while keeping its target $\mf{C}$ fixed. Each recursive step restricts the second argument to a c-component containing $\mf{C}$. Thus, if we denote the second argument at failure by $\mf{F}$, then $\mf{C} \subseteq \mf{F} \subseteq \mf{T}$ and $\mc{G}[\mf{F}]$ is bidirected-connected. We cannot have $\mf{F} =\mf{C}$, since that case returns the supplied factor. The ordinary procedure returns {\FAIL} when taking ancestors of $\mf{C}$ within this remaining subgraph removes no vertex. Consequently, $\mf{C} \subsetneq \mf{F}$ and $\An(\mf{C})_{\mc{G}[\mf{F}]}=\mf{F}$, as required. 
\end{proof}

\begin{lemma}[Theorem~2 in \citet{correa2021nested}]
\label{lem: thm 2 in correa2021}
Fix a compatible causal diagram $\mc{G}$. For a parent-fixed \ctf-factor $Q[\mf{T}_\star](\mf{t})$, let $\mf{T} = \mf{V}(\mf{T}_\star)$. For each $\mf{C} \in \cc_{\mc{G}[\mf{T}]}$, let $\mf{C}_\star = \{V_\mf{s} \in \mf{T}_\star : V \in \mf{C} \}$ and $\mf{c} = \mf{t} \cap \mf{C}_\star$, retaining all original intervention assignments. Then:
\begin{align*}
    Q[\mf{T}_\star](\mf{t}) = \prod_{\mf{C} \in \cc_{\mc{G}[\mf{T}]}} Q[\mf{C}_{\star}](\mf{c}).     
\end{align*}
\end{lemma}

\begin{lemma}[Lemma~B.7 in \citet{raghavan2026counterfactual}]\label{lem: lem b.7 in raghavan2026}
Fix a compatible causal diagram. If one assignment $\mf{v}$ agrees with all response values and actual parent assignments in the \ctf-factor $Q[\mf{C}_\star](\mf{c})$, then:
\begin{align*}
    Q[\mf C_\star](\mf c)=Q[\mf V(\mf C_\star)](\mf v).   
\end{align*}
\end{lemma}
\begin{proof}[Proof of \Cref{lem: lem b.7 in raghavan2026}]
    We let $\mf{C} = \mf V(\mf{C}_\star)$ and fix the exogenous realization. Under $do(\mf{v} \setminus \mf{C})$, we evaluate the variables in topological order. The event $\{\mf{C} =\mf{v} \cap \mf{C} \}$ is exactly the conjunction of the original parent-fixed counterfactual requirements: every actual parent takes its value from $\mf v$, and repeated requirements impose the same equation. We integrate to obtain the identity, which is also stated in Lemma~B.7 in \citet{raghavan2026counterfactual}. 
\end{proof}

\section{Algorithms and Worked Examples}\label[appendix]{app:algorithm}
\subsection{Merging}
\begin{algorithm}[t]
\caption{\ding{186}~\textsc{merge}$(\mf{W}_\star,\mf{w},\{\mf{p}_i\}_{i=1}^m,\mf{Y}_\star)$}
\label{alg: merging}
\small
\begin{algorithmic}[1]

\REQUIRE PAST equalities $\{W_{i[\mf p_i]}=w_i\}_{i=1}^m$ with queried values fixed and a separate summation index for each other counterfactual. Reuse that index wherever the counterfactual supplies an intervention value.

\ENSURE A tuple $(\mf{T}_\star,\mf{t},\mf{b})$ preserving the ancestral sum, or $0$.

\par\vspace{0.5em}
\STATE Set $k=0$ and initialize $\Pi^0$ by $\Pi_i^0=\Pi_j^0 \Longleftrightarrow W_i=W_j$.
\REPEAT
    \STATE Temporarily treat $w_i$ and $w_j$ as equal whenever $\Pi_i^k=\Pi_j^k$. Include equalities implied by transitivity.
    
    \STATE In the original $\mf{p}_i$, replace values treated as equal by a common representative to obtain $\mf{p}_i^{\Pi^k}$.
    
    \STATE Form $\Pi^{k+1}$ by splitting each block of $\Pi^k$ according to $\mf{p}_i^{\Pi^k}$ (\Cref{eq: merging refinement}).
    
    \STATE Set $k \gets k+1$.

\UNTIL{{$\Pi^k=\Pi^{k-1}$.}}

\STATE Set $\Pi^\ast = \Pi^k$.

\par\vspace{0.5em}
\STATE {\textbf{if} any block of $\Pi^\ast$ contains two distinct queried response values \textbf{then return} $0$.}

\STATE Form $\mc{I}$ by choosing one index $i$ from each block of $\Pi^\ast$, with $W_{i[\mf{t}_i]} \in \mf{Y}_\star$ whenever possible. 

\par\vspace{0.5em}
\STATE For each $i \in \mc{I}$ and $j \in \Pi_i^\ast \setminus \{i\}$, if $w_j$ is a summation index, replace it by $w_i$ in every equality indexed by $\mc{I}$. 

\STATE Form $\mf{T}_\star$ and $\mf{t}$ from the equalities indexed by $\mc{I}$ after substitution.

\STATE Let $\mf{b}$ contain the summation indices among the retained response values.

\STATE \textbf{return} $(\mf{T}_\star,\mf{t},\mf{b})$.

\end{algorithmic}
\end{algorithm}

We apply \textsc{merge} (\Cref{alg: merging}) to the ancestral sum in \Cref{eq: past result2}. We keep the queried values $\mf{w} \cap \mf{Y}_\star$ fixed. Each remaining $w_i$ is a summation index, and we use the same index wherever $W_{i[\mf{t}_i]}$ supplies an intervention value. 

\paragraph{Consistency (lines~1--8).} We first explain why two counterfactuals of the same underlying variable may agree even when $\mf{t}_i \neq \mf{t}_j$. Suppose $T \in \Poss\Pa(W_i)_{\mc{P}} \setminus \mf{T}_i$ and let $W_{r[\mf{t}_r]} = \lVert T_{\mf{t}_i} \rVert_{\mc{P}}$. On the event $\{W_{r[\mf{t}_r]} = w_r \}$, we have $T_{\mf{t}_i} = w_r$. By \Cref{eq: merging consistency}, fixing $T$ at this value under $do(\mf{t}_i)$ leaves $W_{i[\mf{t}_i]}$ unchanged. In particular:
\begin{align*}
    P(W_{i[\mf{t}_i]} = w_i, W_{r[\mf{t}_r]} = w_r) = P(W_{i[\mf{t}_i, T = w_r]} = w_i, W_{r[\mf{t}_r]}= w_r).
\end{align*}
The same equality holds when we include all other ancestral equalities on both sides. This explains why \Cref{eq: past parent assignment} uses $\mf{p}_i \cap \{T\} = w_r$ even though $\mf{t}_i$ does not specify a value for $T$. Applying PAST (\Cref{lem: past}) gives: 
\begin{align*}
    P(\mf{W}_\star=\mf{w})
    &= P\big(\bigwedge_{i=1}^m W_{i[\mf{t}_i]}=w_i\big)\\
    &= P\big(\bigwedge_{i=1}^m W_{i[\mf{p}_i]}=w_i\big).
\end{align*}
We now compare $\mf{p}_i$ and $\mf{p}_j$ for $W_i = W_j$. A value supplied by one counterfactual may coincide with a specified intervention value or with the value supplied by another counterfactual. In the latter case, we must also compare the intervention assignments of the two counterfactuals supplying these values. 

We group the indices $1, \cdots, m$ by underlying variable (line~1). For a partition $\Pi$, we write $\Pi_i$ for the block containing $i$, and we write $\Pi^k$ for the partition at round $k$. In lines~3--4, we temporarily treat $w_r$ and $w_s$ as equal whenever $\Pi_r^k = \Pi_s^k$. For each variable, we replace values linked by these equalities, including by transitivity, with a common representative in the original $\mf{p}_i$. We denote the resulting assignment by $\mf{p}_i^{\Pi^k}$. In particular, if two counterfactuals of $T$ supply $w_r$ and $w_s$, then:
\begin{align*}
    \Pi_r^k=\Pi_s^k,\quad \mf{p}_i\cap\{T\}=w_r,\quad \mf{p}_j\cap\{T\}=w_s
    \quad\Longrightarrow\quad
    \mf{p}_i^{\Pi^k}\cap\{T\}=\mf{p}_j^{\Pi^k}\cap\{T\}.
\end{align*}
In line~5, we keep two indices in the same block only if the resulting assignments agree at every possible parent. 
\begin{align}
    \Pi_i^0 = \Pi_j^0
    &\quad\Longleftrightarrow\quad W_i = W_j,\nonumber\\
    \Pi_i^{k+1} = \Pi_j^{k+1}
    &\quad\Longleftrightarrow\quad
    \Pi_i^k = \Pi_j^k
    \quad\text{and}\quad
    \mf{p}_i^{\Pi^k} = \mf{p}_j^{\Pi^k}.
    \label{eq: merging refinement}
\end{align}
We recompute the temporary substitutions from the original assignments after every split. A split in the block containing $r$ and $s$ can thus separate $i$ and $j$ in the next round. By \Cref{eq: merging refinement}, each round refines the previous partition, so the loop stops after at most $m$ rounds. 

When $\Pi^k=\Pi^{k-1}$, we set $\Pi^\ast=\Pi^k$ (lines~6--8). We can now replace every $\mf{p}_i$ by $\mf{p}_i^{\Pi^\ast}$ while keeping all $m$ response values $w_i$ unchanged. For every assignment $\mf{w}$, we have:
\begin{align*}
    P(\mf{W}_\star=\mf{w})
    =P\big(\bigwedge_{i=1}^m W_{i[\mf{p}_i]}=w_i\big)
    =P\big(\bigwedge_{i=1}^m W_{i[\mf{p}_i^{\Pi^\ast}]}=w_i\big).
\end{align*}
On the original event, the response values in each final block agree, by induction along a topological order of the causal diagram of the SCM. Indeed, the intervention values at each actual parent in that diagram are identical or agree by the same argument for that parent. Conversely, after substitution, the equalities within each block refer to the same counterfactual, so their response values must agree. The substitutions therefore preserve the event in both directions. 

\paragraph{Duplicate and conflicting assignments (lines~9--10).} 
If two queried values in the same final block differ, no choice of the summation indices can satisfy both equalities. We then return zero (line~9). Otherwise, we choose one index per block, preferring a queried counterfactual whenever possible (line~10). We denote the set of chosen indices by $\mc{I}$. For each $i \in \mc{I}$, we use $w_i$ as the representative of $\Pi^\ast_i$. By \Cref{eq: merging duplicate}, we can retain just the equality indexed by $i$ provided that every other $w_j$ in the block equals $w_i$. Applying this identity to all blocks gives:
\begin{align*}
    P(\mf{W}_\star=\mf{w})
    = \big(\prod_{i \in \mc{I}} \prod_{j\in\Pi_i^\ast\setminus\{i\}}
       \indicate\{w_j=w_i\}\big)
      P\big(\bigwedge_{i \in \mc{I}} W_{i[\mf{p}_i]}=w_i\big).
\end{align*}
Here we have written the original $\mf{p}_i$ in the equalities indexed by $\mc{I}$. When all indicators equal one, $\mf{p}_i$ and $\mf{p}_i^{\Pi^\ast}$ assign the same values for every $i$. Otherwise, the product is zero. 

\paragraph{Forced summation values (lines~11--14).}
Let $i \in \mc{I}$ and let $w_j$ be a summation index with $j \in \Pi_i^\ast\setminus\{i\}$. The indicator $\indicate\{w_j=w_i\}$ leaves only the term $w_j = w_i$ in the sum over $w_j$. By \Cref{eq: merging forced summation}, we have:
\begin{equation*}
    \sum_{w_j}\indicate\{w_j=w_i\}
    P\big(\bigwedge_{\ell \in \mc{I}} W_{\ell[\mf{p}_\ell]}=w_\ell\big)
    =P\big(\bigwedge_{\ell \in \mc{I}} W_{\ell[\mf{p}_\ell]}=w_\ell\big)\big\vert_{w_j=w_i}.
\end{equation*}
We must therefore replace $w_j$ wherever it supplies an intervention value, including in equalities outside its own block. In line~11, we apply the following substitution throughout the equalities indexed by $\mc{I}$.
\begin{equation}
    w_j \gets w_i
    \qquad\text{for~} i \in \mc{I}, 
    \quad
    j \in \Pi^\ast_i \setminus \{i\},
    \text{~and~} W_{j[\mf{t}_j]}\notin\mf{Y}_\star.
    \label{eq: merging representatives}
\end{equation}
For each $i \in \mc{I}$, if $\Pi^\ast_i$ contains a queried counterfactual, then $w_i$ is its queried value by line~10 and no summation index remains in the block. Otherwise, $w_i$ is the only summation index retained in $\Pi^\ast_i$. In lines~12--14, we collect the counterfactuals indexed by $\mc{I}$, their response values, and the remaining indices to obtain:
\begin{equation}
\begin{aligned}
    \mf{T}_\star &:= \{W_{i[\mf{p}_i^{\Pi^\ast}]} : i \in \mc{I}\}, \\
    \mf{t} &:= \langle w_i\rangle_{i \in \mc{I}},\\
    \mf{b} &:= \{w_i : i \in \mc{I}, W_{i[\mf{t}_i]}\notin\mf{Y}_\star\}.
\end{aligned}
\label{eq: merging retained equalities}
\end{equation}
Here $\mf{p}_i^{\Pi^\ast}$ uses the representatives chosen in line~10, so it equals $\mf{p}_i$ after the substitution in \Cref{eq: merging representatives}. Each assignment to $\mf{b}$ extends uniquely to an assignment to the original summation indices that satisfies all the indicators. Summing over $\mf{b}$ therefore counts each such assignment once. By \Cref{eq: past result2}, we obtain:
\begin{align*}
    P(\mf{y}_\star)
    &=\sum_{\mf{w}\setminus\mf{Y}_\star} P(\mf{W}_\star=\mf{w})\\
    &=\sum_{\mf{b}}P\big(\bigwedge_{i \in \mc{I}} W_{i[\mf{p}_i^{\Pi^\ast}]}=w_i\big)\\
    &=\sum_{\mf{b}}P(\mf{T}_\star=\mf{t}). 
\end{align*}

\subsection{Unnesting and Counterfactual Identification}\label[appendix]{sec: unnesting and counterfactual identification}
\subsubsection{Unnesting}

We first apply CUT (\Cref{lem: cut}) from the outermost counterfactuals inward. Whenever a counterfactual supplies an intervention value, we introduce a new summation index for that value. For example, applying CUT to the nested counterfactual in \Cref{ex: nde} gives $P(Y_{x,Z_{x'}}=y) = \sum_z P(Y_{xz}=y,Z_{x'}=z)$. Here, $Z_{x'}$ supplies the intervention value $z$ to $Y_{xz}$, and the equality $\{Z_{x'} = z\}$ ensures that the same value is used in both counterfactuals. The original queried equalities keep their queried values. At each exogenous realization, the added equalities determine the indices from the innermost counterfactuals outward, so summing over the indices recovers the nested query. 

We then apply \ding{182} effectiveness and \ding{183} minimization from the innermost counterfactuals outward. In the example, we process $Z_{x'}$ before $Y_{xz}$ since $Z_{x'}$ supplies the intervention value $z$ to $Y_{xz}$. We treat normalized counterfactuals as identical only when their underlying variables and intervention assignments agree, including which counterfactual supplies each intervention value. We use the same summation index for identical normalized counterfactuals. If such a counterfactual is queried, we fix the index at its queried value. Conflicting queried values for the same normalized counterfactual give zero. We discard an added equality once its index is no longer needed by any queried counterfactual, directly or through other counterfactuals. For line~5 of {\cutReduce}, we record every position where a counterfactual supplies an intervention value in the normalized query. If no counterfactual still supplies an intervention value after normalization, we apply {\ctfIDP} directly.

Next, \ding{184} PAST constructs $\mf{W}_\star = \{W_{i[\mf{t}_i]}\}_{i=1}^m$ from the queried counterfactuals and those supplying intervention values. We form the intervention assignments $\mf{p}_i$ by \Cref{eq: past parent assignment}. For each supplied value, we record which counterfactual supplies it, even if that counterfactual is queried. If two queried counterfactuals of the same underlying variable are assigned different values, we apply \ding{185} {\zero} on these PAST equalities with only the queried values fixed. In this case, we return $0$ if {\zero} returns {\True} and {\FAIL} otherwise; this {\FAIL} also implies non-identifiability (proof of \Cref{thm: completeness of unnesting}). 

Finally, we apply the consistency rule of \ding{186}~\textsc{merge}. For each underlying variable $X$ with queried value $x$, we use one of its queried counterfactuals to supply the intervention value $x$ wherever $X = x$ is specified. For example, given $X_{\mf{s}} = x$ and $Y_x=y$, we regard $X_{\mf{s}}$ as supplying the intervention value $x$ to $Y_x$. 

\begin{algorithm}[t]
\caption{{\cutReduce}$(\mf{W}_\star,\mf{w},\{\mf{p}_i\}_{i=1}^m)$}
\label{alg: unnesting}
\small
\begin{algorithmic}[1]
\REQUIRE PAST equalities $\{W_{i[\mf{p}_i]}=w_i\}_{i=1}^m$ obtained from the CUT expansion as described in \Cref{sec: unnesting and counterfactual identification}.

\ENSURE A tuple $(\mf{T}_\star,\mf{t},\mf{b})$ with $P(\mf{y}_\star)=\sum_{\mf{b}}Q[\mf{T}_\star](\mf{t})$ in every compatible SCM, or {\FAIL}.

\STATE Visit the queried counterfactuals in a fixed order. When a bucket $\mf{B}$ is first visited through $W_{s[\mf{t}_s]}$, {select $W_{s[\mf{t}_s]}$ for $\mf{B}$, set $\mf{p}_{\mf{B}}=\mf{p}_s\setminus\mf{B}$, and visit the counterfactuals that supply values in $\mf{p}_{\mf{B}}$.}

\par\vspace{0.3em}
\STATE Set ${\textsf{Pa}}=\varnothing$.

\FOR{each bucket $\mf{B}$ of $\mc{P}$ in reverse partial topological order}
    \FOR{each $W_{i[\mf{t}_i]} \in \mf{W}_\star$ with $W_i\in\mf{B}$ and each $\mf{P} \in \{\varnothing\} \cup \{\{X\}: X \in \mf{B} \cap \Poss\Pa(W_i)_{\mc{P}}, \mf{p}_i \text{~specifies a value for~}X\}$}
        \STATE \textbf{if} $W_{i[\mf{t}_i]}$ is queried, {supplies a counterfactual $W_{j[\mf{t}_j]}$ in a later bucket with $[W_{j[\mf{t}_j]},\varnothing]\in\textsf{Pa}$, or some sequence $O_{1[\mf{c}_1]},\cdots,O_{k[\mf{c}_k]}$ passes the test in \hyperref[sec: checking a sequence]{\textbf{Checking a sequence}} for $[W_{i[\mf{t}_i]},\mf{P}]$, \textbf{then} add $[W_{i[\mf{t}_i]},\mf{P}]$ to $\textsf{Pa}$.}
    \ENDFOR
\ENDFOR

\par\vspace{0.3em}
\STATE \textbf{if} ${[W_{i[\mf{t}_i]},\{X\}]\in\textsf{Pa}}$ for some $i,X$ \textbf{then return} {\FAIL}.
\FOR{each ${[W_{i[\mf{t}_i]},\varnothing]\in\textsf{Pa}}$}
    \STATE Set $\mf{B}=\Bu(W_i)_{\mc{P}}$.
    \STATE \textbf{if} $\mf{p}_i$ specifies a value for some $X\in\Poss\Pa(W_i)_{\mc P}\setminus\mf B$ and $X\to W_i$ is not visible in $\mc P$ \textbf{then return} {\FAIL}.
    \STATE \textbf{if} $\mf{B}$ was selected and $\mf{p}_i$ disagrees with ${\mf{p}_{\mf{B}}}$ at a possible parent outside $\mf B$ \textbf{then return} {\FAIL}.
\ENDFOR

\par\vspace{0.3em}
\FOR{each selected bucket $\mf{B}$ in partial topological order}
    \STATE Construct ${V_{\mf{p}_{\mf{B}}}}$ for every $V\in\mf{B}$, taking each supplied value in ${\mf{p}_{\mf{B}}}$ from the counterfactual constructed for that parent.
\ENDFOR
\STATE Apply \ding{184}~PAST to the constructed counterfactuals, fix the queried values in $\mf{t}$, and let $\mf{b}$ contain the remaining indices.
\STATE \textbf{return} $(\mf{T}_\star,\mf{t},\mf{b})$.
\end{algorithmic}
\end{algorithm}

\subsubsection{The {\cutReduce} Algorithm}

We describe how {\cutReduce} constructs the tuple $(\mf{T}_\star,\mf{t},\mf{b})$ of \Cref{thm: completeness of unnesting}. {\cutReduce} returns {\FAIL} exactly when, for some MAG $\mc{M}\in[\mc{P}]$ of the form in \Cref{lem: lem 6 in jaber2022}, which directs every {$\cdedge$} edge and orients each bucket acyclically without unshielded colliders, some $W_{i[\mf{t}_i]}\in\mf{W}_\star^{\mc{M}}$ satisfies one of the following conditions. Lines~2--10 decide this bucket by bucket, without enumerating MAGs. 
\begin{itemize}
    \item[1.] Some $T \in \Pa(W_i)_{\mc{M}}$ receives a specified value in $\mf{p}_i$ and $T \to W_i$ is not visible in $\mc{P}$; or
    
    \item[2.] $W_{i[\mf{t}_i]}$ and another counterfactual in $\mf{W}_\star^{\mc{M}}$ with an underlying variable in $\Bu(W_i)_{\mc{P}}$ assign a parent outside $\Bu(W_i)_{\mc{P}}$ differently. Either two specified values differ, or one value is specified and the other supplied. 
\end{itemize}
Such an $\mc{M}$ stands for the compatible causal diagrams whose directed edges it contains. 

A counterfactual lies in the bucket of its variable. We order the buckets of $\mc{P}$ by the partial topological order, so
every edge between different buckets has an arrowhead at its endpoint in the later bucket (\Cref{lem:lem 1 in jaber2018}). If such an edge has no arrowhead at its other endpoint, every such MAG directs it toward the later bucket. The vertices of a bucket $\mf{B}$ have the same possible
parents outside $\mf{B}$ (\Cref{lem: lem 14 in jaber2018}), and $\mc{P}[\mf{B}]$ is chordal (\Cref{lem: wang2023 thm 1 and 2}, applied without local transformations). 

For $\mc{M} \in [\mc{P}]$, the counterfactual ancestors $\mf{W}_\star^\mc{M} \subseteq \mf{W}_\star$ form the smallest collection that contains the queried counterfactuals and satisfies the following rule:
\begin{align*}
    \textit{If~} W_{i[\mf{t}_i]} \in \mf{W}_\star^\mc{M}, W_j \in \Pa(W_i)_{\mc{M}},\textit{~and~} W_{j[\mf{t}_j]}\textit{~supplies~}W_{i[\mf{t}_i]},
     \qquad \textit{then~}
     W_{j[\mf{t}_j]} \in \mf{W}_\star^{\mc{M}}.
\end{align*}
In an SCM whose causal diagram has its directed edges in $\mc{M}$, the other counterfactuals cannot affect the query, and summing over their values removes them. Every compatible causal diagram, and hence every $\mc{M} \in [\mc{P}]$ read as one, has its directed edges in some such MAG. Adding directed edges can only enlarge $\mf{W}_\star^{\mc{M}}$ and preserves either condition whenever it holds, so it suffices to check the conditions over such MAGs. 
\paragraph{Selecting one counterfactual per visited bucket~(line~1).} 
On first visiting $\mf{B}$ through $W_{s[\mf{t}_s]}$, we retain the assignment $\mf{p}_{\mf{B}} = \mf{p}_s \setminus \mf{B}$ to possible parents outside $\mf{B}$. Each selected counterfactual is queried or supplies a selected counterfactual in a later bucket through an edge directed in every such MAG. Hence it belongs to every such $\mf{W}_\star^{\mc{M}}$. 

\paragraph{Finding counterfactual ancestors (lines~2--5).} 
We record in the set $\textsf{Pa}$ the pairs $[W_{i[\mf{t}_i]}, \mf{P}]$ for which some such $\mc{M}$ satisfies $W_{i[\mf{t}_i]} \in \mf{W}_\star^\mc{M}$ and $\mf{P} \subseteq \Pa(W_i)_{\mc{M}}$. Here $\mf{P}$ is either $\varnothing$ or $\{X\}$ for some $X \in \Bu(W_i)_{\mc{P}} \cap \Poss\Pa(W_i)_{\mc{P}}$ that receives a specified value in $\mf{p}_i$. A circle edge is never visible, so a pair with $\mf{P} = \{X\}$ witnesses condition 1 at a parent within the bucket. We process the buckets in reverse partial topological order, so the pairs of later buckets are already in $\textsf{Pa}$ when we process a bucket $\mf{B}$. 

\phantomsection\label{sec: checking a sequence}
\paragraph{Checking a sequence (line~5).} 
Let $W_i \in \mf{B}$. If neither of the first two tests in line 5 succeeds, we check whether $W_{i[\mf{t}_i]}$ can supply a value along a directed path within $\mf{B}$ to a queried counterfactual or to one that supplies a counterfactual in a later bucket. We consider sequences $O_{1[\mf{c}_1]}, \cdots, O_{k[\mf{c}_k]} \in \mf{W}_\star$ satisfying the following conditions:
    \begin{itemize}
        \item[1.] The underlying variables $O_{1}, \cdots, O_k$ are distinct vertices of $\mf{B} \setminus (\{W_i\} \cup \mf{P})$. 

        \item[2.] $O_{k[\mf{c}_k]}$ is the first counterfactual in the sequence that is queried or supplies a counterfactual $W_{j[\mf{t}_j]}$ in a later bucket with $[W_{j[\mf{t}_j]},\varnothing] \in \textsf{Pa}$. 

        \item[3.] For $2 \leq j \leq k$, $\mf{c}_j$ sets $O_{j-1}$ to the value of $O_{j-1[\mf{c}_{j-1}]}$.

        \item[4.] If $\mf{c}_1$ intervenes on $W_i$, it sets $W_i$ to the value of $W_{i[\mf{t}_i]}$. Otherwise, $W_{i[\mf{t}_i]} = \lVert W_{i[\mf{c}_1]} \rVert_{\mc{P}}$. 
    \end{itemize}
    For $k > 1$, we try each position where $O_{1[\mf{c}_1]}$ supplies an intervention value in the normalized query. From that position, we follow the nesting outward up to $O_{k-1[\mf{c}_{k-1}]}$. We then try each $O_{k[\mf{c}_k]}$ satisfying the second requirement above. For $k = 1$, we try each such counterfactual directly. 

    We order the vertices of $\mf{B}$ from last to first and let $\mf{A}$ record those already placed. For each candidate sequence, we set $O_0 = W_i$ and initialize $\mf{A}=\varnothing$ once. For $j=k,\cdots,1$, we update $\mf{A}$ in two steps.
    \begin{itemize}
        \item[1.] We repeatedly add to $\mf{A}$ any vertex of $\mf{B}\setminus(\mf{A}\cup\mf{P}\cup\{O_0,\cdots,O_{j-1}\})$ whose neighbors in $\mf{B}\setminus\mf{A}$ are pairwise adjacent.
        
        \item[2.] We check for a path in $\mc{P}[\mf{B}]$ from $O_{j-1}$ to $O_j$ on which every vertex except $O_{j-1}$ belongs to $\mf{A}$ and is not intervened on by $\mf{c}_j$. We also check that the neighbors of $O_{j-1}$ in $\mf{B} \setminus \mf{A}$ are pairwise adjacent. If either check fails, we discard the sequence. Otherwise, we add $O_{j-1}$ to $\mf{A}$.
    \end{itemize}
    We add $[W_{i[\mf{t}_i]},\mf{P}]$ to $\textsf{Pa}$ if a sequence passes all the checks. \Cref{lem: nested contribution by buckets} proves that line~5 finds exactly the required pairs.

\paragraph{Checking the two failure conditions (lines~6--10).}
Line~6 detects condition~1 within a bucket when $[W_{i[\mf{t}_i]},\{X\}]\in\textsf{Pa}$ for some $i,X$. For each $[W_{i[\mf{t}_i]},\varnothing]\in\textsf{Pa}$, line~9 checks condition~1 for possible parents outside $\Bu(W_i)_{\mc{P}}$, since each such vertex is a parent of $W_i$ in every such MAG.

For condition~2, line~10 compares $\mf{p}_i$ with $\mf{p}_{\mf{B}}$ if $\mf{B}=\Bu(W_i)_{\mc{P}}$ was selected. For this check, the assignments agree at an outside parent if they specify the same intervention value or if both values are supplied, even by different counterfactuals. Agreement is transitive and the selected counterfactual belongs to every such $\mf{W}_\star^{\mc{M}}$, so comparison with $\mf{p}_{\mf{B}}$ suffices. If either condition holds, we return {\FAIL}. 

\paragraph{Constructing the reduced query (lines~11--14).}
In lines~11--12, we construct $V_{\mf{p}_{\mf{B}}}$ for every $V\in\mf{B}$ in each selected bucket $\mf{B}$, taking supplied values from earlier buckets. For the union $\mf{T}$ of these buckets, PAST in line~13 gives $\mf{T}_\star=\{T_{i[\mf{p}_i]}\}_{i=1}^{\lvert\mf{T}\rvert}$. Each $\mf{p}_i$ uses $\mf{p}_{\Bu(T_i)_{\mc{P}}}$ outside the bucket and the constructed counterfactuals within it. Line~14 returns $(\mf{T}_\star,\mf{t},\mf{b})$ with the queried values fixed in $\mf{t}$ and all remaining indices in $\mf{b}$.

\subsection{Worked Examples}\label[appendix]{app:worked examples}

\subsubsection{Applying All Five Tools}

We apply {\ctfIDP} (\Cref{alg: ctfIDP}) to $P(X_x = x, Z = z, Y_{xz} = y)$ given the PAG $\mc{P}$: $X \cedge Z \cedge Y$. 

\begin{itemize}
    \item[1] \ding{182}~\textit{Effectiveness (lines~1--2).} We remove $X_x = x$ because it holds at every exogenous realization. This leaves the factual value of $X$ unrestricted:
    \begin{align*}
        P(X_x = x, Z = z, Y_{xz} = y) = P(Z = z, Y_{xz} = y).
    \end{align*}

    \item[2] \ding{183}~\textit{Minimization (lines~1--2).} Every possibly directed path from $X$ to $Y$ passes through $Z$, which is fixed at $z$. We therefore have $\lVert Y_{xz} \rVert_{\mc{P}} = Y_z$ and $\mf{Y}_\star = \{Z,Y_z\}$. 

    \item[3] \ding{184}~\textit{PAST (line~3).} The possible ancestors of $Z$ are $\{X,Z,Y\}$. In $\mc{P} \setminus \{Z\}$, $Y$ is isolated. Thus $\mf{W}_\star = \{X,Z,Y,Y_z\}$ and $\mf{w} = \langle x',z,y',y \rangle$, where $x',y'$ are the summation indices for the factual $X,Y$. By \Cref{eq: past parent assignment,eq: past result}, we obtain:
    \begin{align*}
        P\big(\bigwedge_{i=1}^4 W_{i[\mf{t}_i]} = w_i \big)
        &= P(X=x', Z=z, Y=y', Y_z=y)\\
        &= P(X_z=x', Z_{x'y'}=z, Y_z=y', Y_z=y)\\
        &= P\big(\bigwedge_{i=1}^4 W_{i[\mf{p}_i]} = w_i \big).
    \end{align*}
    We sum over the factual values $x'$ and $y'$ of the added counterfactuals $X$ and $Y$, using the same indices in $Z_{x'y'}$ (\Cref{eq: past result2}). Hence, we have:
    \begin{align*}
        P(Z=z, Y_z = y) = \sum_{x'y'} P(X_z = x', Z_{x'y'} = z, Y_z = y', Y_z = y).
    \end{align*}

    \item[4] \ding{185}~\textit{Structural zero detection (lines~4--5).} Only $Y$ occurs twice, so $\mf{R} = \{Y\}$. Since $\mf{p}_3 = \mf{p}_4 = \{Z=z\}$, their restrictions to $\Poss\Pa(Y)_{\mc{Q}}$ agree at every terminal PMG $\mc{Q}$. Thus, \Cref{eq:zero-forced-equality} forces $y'=y$. Since $y'$ is a summation index rather than a specified value, no conflict arises. Hence {\zero} returns {\False}, and we keep the sum unchanged.

    \item[5] \ding{186}~\textit{Merging (lines 6--7).} We initialize $\Pi^0 = \{\{1\},\{2\},\{3,4\}\}$. Since $\mf{p}_3 = \mf{p}_4 = \{Z=z\}$, no block splits, and thus $\Pi^\ast = \Pi^0$. We retain the queried equality $Y_z=y$, giving $\mc{I} = \{1,2,4\}$. The duplicate forces $y'=y$ (\Cref{eq: merging duplicate}), which we substitute in $Z_{x'y'}$ as well (\Cref{eq: merging forced summation}). Thus, we have: 
    \begin{align*}
        P(Z =z , Y_z = y) &= \sum_{x'y'} \indicate\{y' = y\} P(X_z = x', Z_{x'y'} = z, Y_z = y) &\text{\Cref{eq: merging duplicate}}\\
        &= \sum_{x'} P(X_z = x', Z_{x'y} = z, Y_z = y). &\text{\Cref{eq: merging forced summation}}
    \end{align*}
    Hence $\mf{T}_\star = \{X_z, Z_{x'y}, Y_z\}$, $\mf{t} = \langle x',z,y \rangle$, and $\mf{b} = \{x'\}$.

    \item[6] \textit{Identification~(lines~8--14).} We have $\mf{T}=\mf{V}=\mf{B}_1=\mf{J}_1$, so {\Identify} returns $P(\mf{V})$. Both circle edges satisfy \Cref{eq: circle input agreement}, and $\mf{v}^1=\langle x',z,y\rangle$, listing the values of $X,Z,Y$, satisfies \Cref{eq: prefix assignment agreement}. By \Cref{eq: counterfactual factor identification}:
    \begin{align*}
        P(X_x=x,Z=z,Y_{xz}=y) &= \sum_{x'} P(X=x', Z=z, Y=y) \\
        &= P(Z=z,Y=y).    
    \end{align*}
    \end{itemize}
    If we also query $Y = y'$ with $y' \neq y$, then $y'$ is now a fixed queried value. After PAST, the two equalities $Y_z=y'$ and $Y_z=y$ conflict in every terminal PMG. Thus, {\zero} returns {\True}, and {\ctfIDP} returns $0$ before calling \textsc{merge}. 

\subsubsection{The Natural Direct Effect}
\begin{figure}[t]
    \centering
    \hfill
    \begin{subfigure}[b]{0.32\linewidth}
    \centering
    \begin{tikzpicture}[
      x=0.8cm,y=0.8cm,
      >={Latex[width=1.4mm,length=1.7mm]},
      line width=0.25mm,
      R/.style={draw=none,circle,inner sep=0mm,minimum size=4mm},
      D/.style={draw=none,font=\sffamily\scriptsize,inner sep=0pt,align=center}]
      \node[R] (B) at (0,2.2) {$B$};
      \node[R] (A) at (2,2.2) {$A$};
      \node[R] (X) at (0,0.95) {$X$};
      \node[R] (Z) at (2,0.95) {$Z$};
      \node[R] (Y) at (1,0) {$Y$};
      \draw[{oo}->] (B) -- (X);
      \draw[{oo}->] (A) -- (X);
      \draw[->] (A) -- (Z);
      \draw[->] (X) -- (Z);
      \draw[->] (X) -- (Y);
      \draw[->] (Z) -- (Y);
    \end{tikzpicture}
    \caption{$Q[\mf{V}] = P(\mf{V})$}
    \label{fig:nde_decompose_a}
  \end{subfigure}
  \hfill
  \begin{subfigure}[b]{0.32\linewidth}
    \centering
    \begin{tikzpicture}[
      x=0.8cm,y=0.8cm,
      >={Latex[width=1.4mm,length=1.7mm]},
      line width=0.25mm,
      R/.style={draw=none,circle,inner sep=0mm,minimum size=4mm},
      D/.style={draw=none,font=\sffamily\scriptsize,inner sep=0pt,align=center}]
      \node[R] (B) at (0,2.2) {$B$};
      \node[R] (A) at (2,2.2) {$A$};
      \node[R,gray!20] (X) at (0,0.95) {$X$};
      \node[R] (Z) at (2,0.95) {$Z$};
      \node[R] (Y) at (1,0) {$Y$};
      \draw[{oo}->,gray!20] (B) -- (X);
      \draw[{oo}->,gray!20] (A) -- (X);
      \draw[->] (A) -- (Z);
      \draw[->,gray!20] (X) -- (Z);
      \draw[->,gray!20] (X) -- (Y);
      \draw[->] (Z) -- (Y);
    \end{tikzpicture}
    \caption{$Q[\mf{V} \setminus \{X\}]$}
     \label{fig:nde_decompose_b}
  \end{subfigure}
  \hfill
  \begin{subfigure}[b]{0.32\linewidth}
    \centering
    \begin{tikzpicture}[
      x=0.8cm,y=0.8cm,
      >={Latex[width=1.4mm,length=1.7mm]},
      line width=0.25mm,
      R/.style={draw=none,circle,inner sep=0mm,minimum size=4mm},
      D/.style={draw=none,font=\sffamily\scriptsize,inner sep=0pt,align=center}]
      \node[R,gray!20] (B) at (0,2.2) {$B$};
      \node[R] (A) at (2,2.2) {$A$};
      \node[R,gray!20] (X) at (0,0.95) {$X$};
      \node[R] (Z) at (2,0.95) {$Z$};
      \node[R] (Y) at (1,0) {$Y$};
      \draw[{oo}->,gray!20] (B) -- (X);
      \draw[{oo}->,gray!20] (A) -- (X);
      \draw[->] (A) -- (Z);
      \draw[->,gray!20] (X) -- (Z);
      \draw[->,gray!20] (X) -- (Y);
      \draw[->] (Z) -- (Y);
    \end{tikzpicture}
    \caption{$Q[\{A,Z,Y\}]$}
    \label{fig:nde_decompose_c}
  \end{subfigure}
  \hfill \null
  \caption{\small The three calls to $\Identify$ for the natural direct effect. Each panel shows the induced subgraph for the current c-factor.}
  \label{fig:nde_decompose}
\end{figure}

We return to \Cref{ex: nde} and the PAG in \Cref{fig:intro-causal-pag_b}. 

\begin{itemize}
    \item[1] \textit{Expand the nested query.}
    By CUT (\Cref{lem: cut}) and PAST (\Cref{lem: past}), we have:
    \begin{align*}
        P(Y_{x,Z_{x'}} = 1)
        &= \sum_z P(Y_{xz} = 1, Z_{x'} = z)
        &&\text{CUT}\\
        &= \sum_{az} P(Y_{xz} = 1, Z_{x'a} = z, A = a).
        &&\text{PAST}
    \end{align*}
    Here $Z_{x'}$ supplies $z$ to $Y_{xz}$, and the factual
    $A$ supplies $a$ to $Z_{x'}$.

    \item[2] \textit{Apply {\cutReduce}.}
    Line~1 selects $Y_{xz}$ for $\{Y\}$, then $Z_{x'}$ for $\{Z\}$, and then $A$ for $\{A\}$. Each lies in a different singleton bucket.
    Both $X \to Y$ and $X \to Z$ are visible because
    $B \cdedge X$ and $B$ is adjacent to neither $Y$ nor $Z$
    (\Cref{lem: visible}). Thus, neither condition holds in
    lines~6--10. Lines~11--14 give
    $\mf{T}_\star = \{A,Z_{x'a},Y_{xz}\}$,
    $\mf{t} = \langle a,z,1\rangle$, and
    $\mf{b} = \{a,z\}$.

    \item[3] \textit{Identify $Q[\mf{T}]$
    (lines~7--9 of {\ctfIDP}).}
    Since $\lvert\mf{T}_\star\rvert = \lvert\mf{T}\rvert = 3$
    and $\mf{T} = \{A,Z,Y\}$ is a union of buckets,
    we call $\Identify(\mf{T},\mf{V},P(\mf{V}))$. \Cref{fig:nde_decompose} illustrates the recursive
    calls of {\Identify}. 

    \begin{itemize}
        \item \textit{Remove $X$ (lines~10--12 of {\Identify}).}
        In the first call, the target set is $\mf{C} = \{A,Z,Y\}$, the current vertex set is $\mf{V}$, and $Q = P(\mf{V})$. 
        In line~10, we choose $\mf{B} = \{X\}$ since $\pc(X)_{\mc{P}} = \{A,B,X\}$ and $\Poss\De(X)_{\mc{P}} = \{X,Z,Y\}$ intersect only at $X$. The earlier bucket $\{B\}$ does not qualify, since $X \in \pc(B)_{\mc{P}}\cap\Poss\De(B)_{\mc{P}}$. 
        In line~11, we set $\mf{H} = \mf{V}\setminus\Poss\De(X)_{\mc{P}} = \{A,B\}$. 
        In line~12, we obtain:
        \begin{align*}
            Q[\mf{V}\setminus\{X\}](\mf{v})
            &= \frac{P(a,b,x,z,y)P(a,b)}{P(a,b,x)}\\
            &= P(a,b)P(z,y\mid a,b,x).
        \end{align*}

        \item \textit{Remove $B$ (lines~10--12 of {\Identify}).}
        In the recursive call, $\mf{C} = \{A,Z,Y\}$, $\mf{T} = \mf{V}\setminus\{X\}$, and $Q = Q[\mf{V} \setminus \{X\}]$. Since $B$ is isolated in $\mc{P}[\mf{T}]$  (\Cref{fig:nde_decompose_b}), we have $\pc(B)_{\mc{P}[\mf{T}]} = \Poss\De(B)_{\mc{P}[\mf{T}]} = \{B\}$. We therefore choose the bucket $\{B\}$ in line~10 and set $\mf{H} = \{A,Z,Y\}$ in line~11. Thus, line~12 amounts to summing over $b$, giving:
        \begin{align*}
            Q[\{A,Z,Y\}](\mf{v})
            &= \sum_b P(a,b)P(z,y\mid a,b,x)\\
            &= P(a)P(z\mid x,a)P(y\mid x,z).
        \end{align*}
        The last equality follows because $Z$ is m-separated
        from $B$ given $\{A,X\}$, and $Y$ from $\{A,B\}$
        given $\{X,Z\}$ in $\mc{P}$. 

        \item \textit{Return $Q[\{A,Z,Y\}]$ (lines~5--9 of {\Identify}).}
        In the next recursive call, $\mf{C} = \mf{T} = \{A,Z,Y\}$ (\Cref{fig:nde_decompose_c}). We store the bucket factors and return $Q[\{A,Z,Y\}]$.
    \end{itemize}

    \item[4] \textit{Compute the pc-components and marginal
    c-factors (lines~10--12 of {\ctfIDP}).} We order the buckets as
    $\mf{B}_1 = \{A\} \prec \mf{B}_2 = \{Z\} \prec \mf{B}_3 = \{Y\}$.
    By \Cref{eq: bucket prefix sets}, we obtain:
    \begin{align*}
        \mf{H}^{\leq 1} &= \{A\},
        &\mf{J}_1 &= \{A\},\\
        \mf{H}^{\leq 2} &= \{A,Z\},
        &\mf{J}_2 &= \{A,Z\},\\
        \mf{H}^{\leq 3} &= \{A,Z,Y\},
        &\mf{J}_3 &= \{Y\}.
    \end{align*}
    In $\mc{P} \setminus \{X,B\}$, $A$ and $Z$ are
    pc-related since $A \to Z$ is invisible. However, $Z \to Y$ is visible in the original PAG
    since $A \to Z$ and $A$ is not adjacent to $Y$.
    Thus, $\mf{J}_3 = \{Y\}$.

    By \Cref{eq: prefix factor marginal}, we obtain:
    \begin{align*}
        Q[\mf{H}^{\leq 1}](\mf{v})
        &= \sum_{zy} Q[\mf{T}](\mf{v})
        = P(a),\\
        Q[\mf{H}^{\leq 2}](\mf{v})
        &= \sum_y Q[\mf{T}](\mf{v})
        = P(a)P(z\mid x,a),\\
        Q[\mf{H}^{\leq 3}](\mf{v})
        &= Q[\mf{T}](\mf{v})
        = P(a)P(z\mid x,a)P(y\mid x,z).
    \end{align*}

    \item[5] \textit{Check the assignments
    (line~13 of {\ctfIDP}).}
    Since every bucket is a singleton,
    \Cref{eq: circle input agreement} holds trivially.
    For \Cref{eq: prefix assignment agreement},
    we consider each $\mf{J}_i$ as follows.
    \begin{itemize}
        \item For $\mf{J}_1 = \{A\}$, $\mf{v}^1$ must assign $A=a$.

        \item For $\mf{J}_2 = \{A,Z\}$,
        $\mf{v}^2$ must assign $A=a$ and $Z=z$
        and agree with the intervention value $x'$ of $X$ in $Z_{x'a}$.

        \item For $\mf{J}_3 = \{Y\}$,
        $\mf{v}^3$ must assign $Y=1$ and agree
        with the intervention values $x$ and $z$
        in $Y_{xz}$.
    \end{itemize}
    Since $Z \notin \mf{J}_3$, the intervention value $x'$ in $Z_{x'a}$ imposes no constraint on $\mf{v}^3$. We therefore choose $\mf{v}^1 = \mf{v}^2$ with $X=x'$ and let $\mf{v}^3$ differ only in the value of $X$.

    \item[6] \textit{Compute the effect
    (line~14 of {\ctfIDP}).}
    By \Cref{eq: counterfactual factor identification},
    we obtain:
    \begin{align*}
        P(Y_{x,Z_{x'}}=1)
        &= \sum_{az}
        Q[\{A\}](\mf{v}^1) \cdot
        \frac{Q[\{A,Z\}](\mf{v}^2)}
             {Q[\{A\}](\mf{v}^2)}
             \cdot
        \frac{Q[\{A,Z,Y\}](\mf{v}^3)}
             {Q[\{A,Z\}](\mf{v}^3)} &\text{\Cref{eq: counterfactual factor identification}}\\
        &= \sum_{az}
        P(a)
        \cdot
        \frac{P(a)P(z\mid x',a)}{P(a)}
        \cdot
        \frac{P(a)P(z\mid x,a)P(Y=1\mid x,z)}
             {P(a)P(z\mid x,a)}\\
        &= \sum_{az} P(a)P(z\mid x',a)P(Y=1\mid x,z).
    \end{align*}
    For $P(Y_{x'}=1)$, both $Z$ and $Y$ use $x'$. Subtracting gives the NDE.
\end{itemize}

\subsubsection{A Nested Query with Factual Evidence}

\begin{figure}[t]
  \centering
  \captionsetup[subfigure]{font=small,skip=2pt}
  \begin{subfigure}[b]{.295\linewidth}
    \centering
  \begin{tikzpicture}[
    x=0.85cm,y=0.85cm,
    >={Latex[width=1.4mm,length=1.7mm]},
    line width=0.25mm,
    R/.style={draw=none,circle,inner sep=0mm,minimum size=4mm},
    bucket/.style={draw=none,rounded corners=2.5mm,fill=black!7}]
    \node[R] (B) at (0,3.3) {$B$};
    \node[R] (C) at (2.4,4.45) {$C$};
    \node[R] (A) at (2.4,3.3) {$A$};
    \node[R] (D) at (-0.2,1.45) {$D$};
    \node[R] (X) at (1.0,1.45) {$X$};
    \node[R] (S) at (2.4,2.1) {$S$};
    \node[R] (Z) at (2.4,0.95) {$Z$};
    \node[R] (Y) at (2.4,-0.2) {$Y$};
    \begin{scope}[on background layer]
      \node[bucket,fit=(C)(A),inner sep=0.6mm] {};
      \node[bucket,fit=(B),inner sep=0.6mm] {};
      \node[bucket,fit=(D)(X),inner sep=0.6mm] {};
      \node[bucket,fit=(S)(Z)(Y),inner sep=0.6mm] {};
    \end{scope}
    \node[font=\scriptsize,anchor=east] at (1.95,3.875) {$\mf{B}_1$};
    \node[font=\scriptsize,anchor=south] at (0,3.62) {$\mf{B}_2$};
    \node[font=\scriptsize,anchor=east] at (-0.65,1.45) {$\mf{B}_3$};
    \node[font=\scriptsize,anchor=east] at (1.95,-0.2) {$\mf{B}_4$};
    \draw[{oo}-{oo}] (C) -- (A);
    \draw[{oo}->] (B.south west) -- (D);
    \draw[{oo}->] (B.south east) -- (X);
    \draw[{oo}->] (A.south west) -- (X);
    \draw[{oo}->] (A.west) -- (D);
    \draw[{oo}-{oo}] (D) -- (X);
    \draw[->] (X) -- (S);
    \draw[->] (X) -- (Z);
    \draw[->] (X) -- (Y);
    \draw[->] (A.south) -- (S);
    \draw[->] (A.east) to[out=-35,in=35] (Z.east);
    \draw[->] (A.east) to[out=-10,in=15,looseness=1.2] (Y.east);
    \draw[{oo}-{oo}] (S) -- (Z);
    \draw[{oo}-{oo}] (Z) -- (Y);
  \end{tikzpicture}
    \caption{The four buckets of $\mc{P}$}\label{fig: worked pag}
  \end{subfigure}\hfill
  \begin{subfigure}[b]{.69\linewidth}
    \centering
    \begin{tikzpicture}[
       block/.style={align=center,font=\small,inner xsep=4pt,inner ysep=4pt,
          rounded corners=2pt,draw=.,line width=.8pt},
       choice/.style={font=\footnotesize,align=center,fill=white,inner sep=1.1pt},
       route/.style={->,line width=.9pt,>={Latex[length=1.7mm,width=1.8mm]}}]
      \node[block,fill=black!5] (sum) at (0,0)
        {$\displaystyle\sum_{zy'}P(Y_{x'z}=y,Z_{x'y'}=z,Y_x=y',X=x)$};
      \node[block,minimum width=39mm] (term) at (-2.65,-1.97)
        {{\ctfIDP} (lines~1--8)\\[1pt]
         $\lvert\mf T_\star\rvert=11>8=\lvert\mf T\rvert$};
      \node[block,minimum width=45mm] (whole) at (2.65,-1.97)
        {{\cutReduce}\\[1pt]
         $\lvert\mf T_\star\rvert=\lvert\mf T\rvert=8$};
      \draw[route] (sum.south) -- ++(0,-.18) -| (term.north);
      \draw[route] (sum.south) -- ++(0,-.18) -| (whole.north);
      \node[choice] at (-2.65,-1.05) {Fix $z,y'$};
      \node[choice] at (2.65,-1.05) {Keep $z,y'$ as indices};
      \node[block,minimum width=39mm,minimum height=9.5mm] (fail) at (-2.65,-3.77)
        {{\FAIL} for the summand};
      \node[block,minimum width=45mm,fill=black!5] (answer) at (2.65,-3.77)
        {$\displaystyle\sum_a P(a,x)\,P(y\mid x',a)$};
      \draw[route] (term) -- (fail);
      \draw[route] (whole) -- node[choice] {{\ctfIDP} (lines~7--14)} (answer);
    \end{tikzpicture}
    \caption{A single summand and the full CUT expansion}\label{fig: worked cut comparison}
  \end{subfigure}
  \caption{\small Identification of $P(Y_{x',Z_{x',Y_x}} = y \mid X=x)$. In (a), $\mf{B}_1=\{A,C\}$, $\mf{B}_2=\{B\}$, $\mf{B}_3=\{X,D\}$, and $\mf{B}_4=\{S,Z,Y\}$. In (b), a single summand is non-identifiable, but reducing the full sum identifies the joint numerator.}
  \label{fig: worked example}
\end{figure}
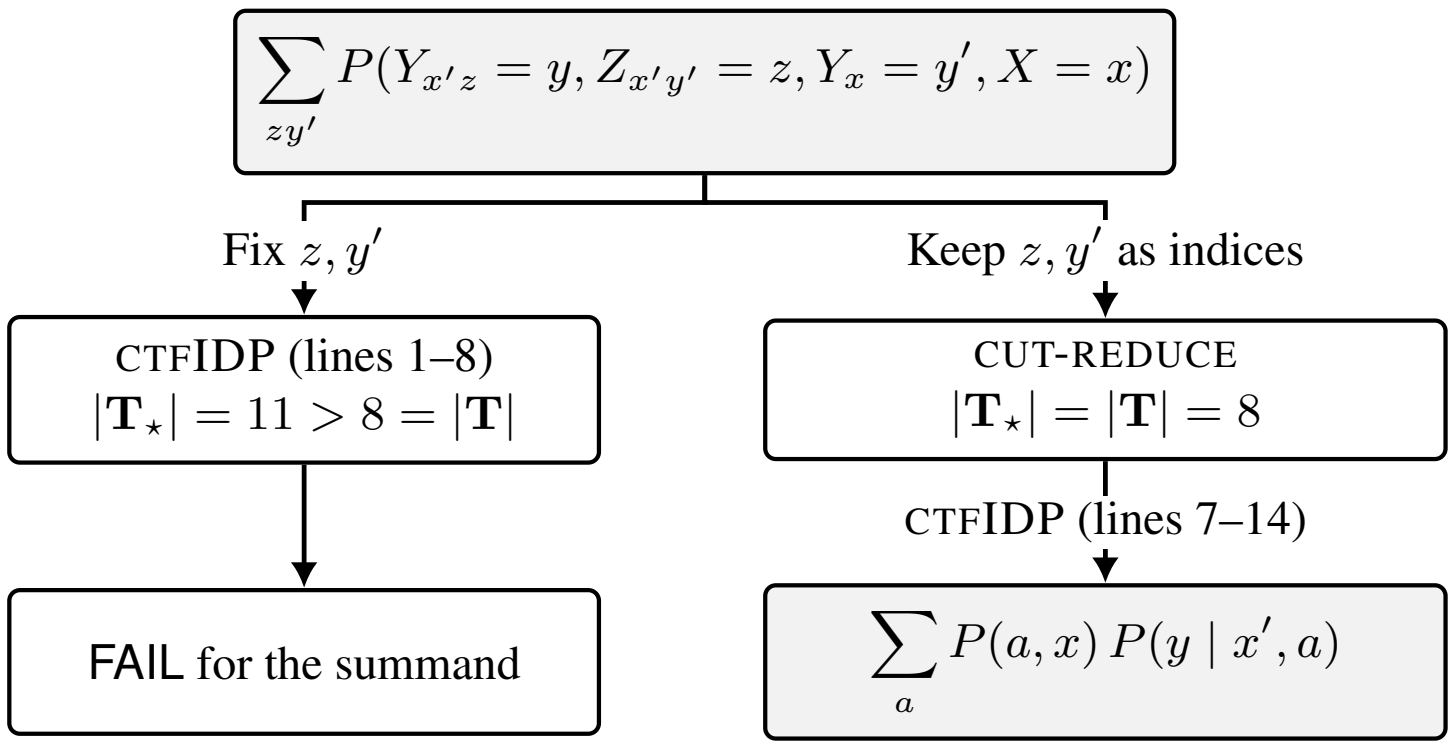
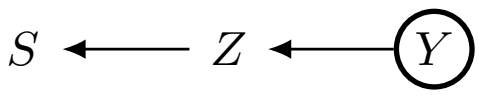
\begin{figure}[t]
  \centering
  \captionsetup[subfigure]{font=small,skip=2pt}
  \tikzset{
    bfour/.style={x=1.36cm,y=1cm, line width=.52pt,
       >={Latex[width=1.3mm,length=1.55mm]}},
    bvertex/.style={circle,inner sep=0pt,minimum size=5mm,font=\small},
    ancestor/.style={draw=black,line width=1pt,fill=none}}
  \begin{subfigure}[b]{.32\linewidth}
    \centering
    \begin{tikzpicture}[bfour]
      \node[bvertex,ancestor] (S) at (0,0) {$S$};
      \node[bvertex,ancestor] (Z) at (1,0) {$Z$};
      \node[bvertex,ancestor] (Y) at (2,0) {$Y$};
      \draw[->] (S) -- (Z);
      \draw[->] (Z) -- (Y);
    \end{tikzpicture}
    \caption{$\{S_{x'y'},Z_{x'y'},Y_{x'z}\}$}\label{fig: worked S to Y}
  \end{subfigure}\hfill
  \begin{subfigure}[b]{.32\linewidth}
    \centering
    \begin{tikzpicture}[bfour]
      \node[bvertex] (S) at (0,0) {$S$};
      \node[bvertex,ancestor] (Z) at (1,0) {$Z$};
      \node[bvertex,ancestor] (Y) at (2,0) {$Y$};
      \draw[<-] (S) -- (Z);
      \draw[->] (Z) -- (Y);
    \end{tikzpicture}
    \caption{$\{Z_{x'y'},Y_{x'z}\}$}\label{fig: worked Z to Y}
  \end{subfigure}\hfill
  \begin{subfigure}[b]{.32\linewidth}
    \centering
    \begin{tikzpicture}[bfour]
      \node[bvertex] (S) at (0,0) {$S$};
      \node[bvertex] (Z) at (1,0) {$Z$};
      \node[bvertex,ancestor] (Y) at (2,0) {$Y$};
      \draw[<-] (S) -- (Z);
      \draw[<-] (Z) -- (Y);
    \end{tikzpicture}
    \caption{$\{Y_{x'z}\}$}\label{fig: worked Y to Z}
  \end{subfigure}
  \caption{\small Thick black circles mark the variables of the counterfactual ancestors in $\mf B_4$ for each orientation allowed by \Cref{lem: lem 6 in jaber2022}.}
  \label{fig: worked orientations}
\end{figure}

For $x\neq x'$, consider $P(Y_{x',Z_{x',Y_x}}=y \mid X=x)$ given the PAG in \Cref{fig: worked pag}. We first identify the joint numerator in \Cref{eq: factual conditioning} and then divide by $P(x)$. 

\begin{itemize}
    \item[1] \textit{Expand the nested query.} By CUT (\Cref{lem: cut}), we have:
    \begin{align*}
        \underbrace{P(Y_{x',Z_{x',Y_x}}=y,X=x)}_{\text{numerator}}
        &=\sum_z P(Y_{x'z}=y,Z_{x',Y_x}=z,X=x) &&\text{CUT}\\
        &=\sum_{zy'} P(Y_{x'z}=y,Z_{x'y'}=z,Y_x=y',X=x). &&\text{CUT}
    \end{align*}
    Here $Y_x$ supplies $y'$ to $Z_{x'y'}$, which supplies $z$ to $Y_{x'z}$. \Cref{fig: worked cut comparison} shows why we keep $z,y'$ as summation indices. 
    In contrast, suppose we treat $z,y'$ as specified values and apply {\ctfIDP} to the summand. 
    \begin{itemize}
        \item \textit{Lines~1--3 of {\ctfIDP}.}
        We first consider a single summand. Effectiveness and minimization leave all four counterfactuals unchanged. For $Y_{x'z}$, PAST adds the factual $A,C$. For $Z_{x'y'}$, it also adds $S_{x'y'}$, which retains $y'$ since $Y\cedge Z\cedge S$ is possibly directed. Similarly, $Y_x$ adds $Z_x,S_x$, and $X$ adds $B,D$. We obtain:
        \begin{align*}
            \mf{W}_\star &= \{Y_{x'z},Z_{x'y'},S_{x'y'},Y_x,Z_x,S_x,X,D,A,B,C\},\\
            \mf{w} &= \langle y,z,s,y',z',s',x,d,a,b,c\rangle.
        \end{align*}
        By PAST (\Cref{lem: past}), the summand equals: 
        \begin{align*}
            \sum_{sz's'dabc} P\big(&Y_{x'az}=y,\ Z_{x'ay's}=z,\ S_{x'az}=s,\\
                &Y_{xaz'}=y',\ Z_{xay's'}=z',\ S_{xaz'}=s',\\
                &X_{abd}=x,\ D_{abx}=d,\ A_c=a,\ B=b,\ C_a=c\big).
        \end{align*}

        \item \textit{Lines~4--8 of {\ctfIDP}.}
        Each of $Y,Z,S$ occurs twice. The edges from $X$ to all three vertices remain directed in every branch of {\zero}. Since $x\neq x'$, \Cref{eq:zero-forced-equality} forces no equality in any of the three pairs. Thus {\zero} returns {\False}, and \textsc{merge} retains all eleven counterfactuals. Since $\lvert\mf{T}_\star\rvert=11 > 8 = \lvert\mf{T}\rvert$, line~8 returns {\FAIL} for this summand.

        \end{itemize}

        \item[2] \textit{Apply {\cutReduce}.}
        We now return to the full sum, where only $Y_{x'z}=y$ and $X=x$ are queried. We skip {\zero} since neither variable has two different queried values. By the consistency rule of \ding{186}, the factual $X$ supplies $x$ to $Y_x, Z_x, S_x$. Only $x'$ remains a specified intervention value.

        \begin{itemize}
            \item \textit{Select the buckets (line~1).}
            Line~1 selects $Y_{x'z}$ for $\mf{B}_4$ and $A$ for $\mf{B}_1$. It also selects the queried $X$ for $\mf{B}_3$, which receives $a,b$ from $A,B$, and then $B$ for $\mf{B}_2$. We obtain:
            \begin{align*}
                \mf{p}_{\mf{B}_1}=\mf{p}_{\mf{B}_2}=\varnothing,\qquad
                \mf{p}_{\mf{B}_3}=\langle a,b\rangle,\qquad
                \mf{p}_{\mf{B}_4}=\langle x',a\rangle.
            \end{align*}

            \item \textit{Find the counterfactual ancestors (lines~2--5).}
            We visit $\mf{B}_4,\mf{B}_3,\mf{B}_2,\mf{B}_1$ in this order. Starting from $Y_{x'z}$, we find the counterfactual ancestors in the three orientations of $\mf{B}_4$ in \Cref{fig: worked orientations}.
            \begin{itemize}
                \item[$\circ$] In \Cref{fig: worked S to Y}, $Z \to Y$ adds $Z_{x'y'}$, and $S \to Z$ then adds $S_{x'y'}$.
                
                \item[$\circ$] In \Cref{fig: worked Z to Y}, we add $Z_{x'y'}$ and stop since $S$ is not a parent of $Z$.
                
                \item[$\circ$] In \Cref{fig: worked Y to Z}, $Z$ is not a parent of $Y$, so only $Y_{x'z}$ remains in this bucket.
            \end{itemize}
            Thus line~5 adds $[Y_{x'z},\varnothing]$, $[Z_{x'y'},\varnothing]$, and $[S_{x'y'},\varnothing]$ to $\textsf{Pa}$. For $Y_x$ to affect $Y_{x'z}$ through $Z_{x'y'}$, we would need both $Y\to Z$ and $Z\to Y$. Hence $Y_x,Z_x,S_x$ are absent in every panel. In the earlier buckets, line~5 also adds $X$, $A$, $B$, $D$, and $C$; $D$ and $C$ are counterfactual ancestors only when $D \to X$ and $C \to A$, respectively. 

            \item \textit{Check the two conditions (lines~6--10).} 
            No parent within a bucket receives a specified value. The edges $X\to S$, $X\to Z$, and $X\to Y$ carrying $x'$ are visible because $B\cdedge X$ and $B$ is adjacent to none of $S,Z,Y$ (\Cref{lem: visible}). Thus condition~1 does not hold. The three counterfactuals in \Cref{fig: worked S to Y} agree on $\langle x',a\rangle$, and $X,D$ both receive $\langle a,b\rangle$ from $A,B$. Hence condition~2 does not hold either.

            \item \textit{Construct the reduced query (lines~11--14).} 
            We construct $A,C,B$, then $X_{ab},D_{ab}$, and finally $S_{x'a},Z_{x'a},Y_{x'a}$. Summing over $y',z',s'$ removes $Y_x,Z_x,S_x$. Applying PAST in line~13 gives:
            \begin{align*}
                \mf{T}_\star &= \{A_c,C_a,B,X_{abd},D_{abx},S_{x'az},Z_{x'ays},Y_{x'az}\},\\
                \mf{t} &= \langle a,c,b,x,d,s,z,y\rangle,\\
                \mf{b} &= \{a,b,c,d,s,z\}.
            \end{align*}
        \end{itemize}
        
        \item[3] \textit{Identify $Q[\mf{T}]$ (lines~7--9 of {\ctfIDP}).}
        We have $\lvert\mf{T}_\star\rvert=\lvert\mf{T}\rvert=8$ and $\mf{T}=\mf{V}$. Thus $\Identify(\mf{V},\mf{V},P(\mf{V}))$ stores the bucket factors and returns $P(\mf{V})$.

        \item[4] \textit{Compute the pc-components and marginal c-factors (lines~10--12 of {\ctfIDP}).}
        We order the buckets as $\mf{B}_1\prec\mf{B}_2\prec\mf{B}_3\prec\mf{B}_4$. By \Cref{eq: bucket prefix sets,eq: prefix factor marginal}, we obtain:
        \begin{align*}
            \mf{H}^{\leq 1}&=\{A,C\},     & \mf{J}_1&=\{A,C\},     & Q[\mf{H}^{\leq 1}](\mf{v})&=P(a,c),\\
            \mf{H}^{\leq 2}&=\{A,B,C\},   & \mf{J}_2&=\{B\},       & Q[\mf{H}^{\leq 2}](\mf{v})&=P(a,b,c),\\
            \mf{H}^{\leq 3}&=\{A,B,C,X,D\}, & \mf{J}_3&=\{A,B,X,D\}, & Q[\mf{H}^{\leq 3}](\mf{v})&=P(a,b,c,x,d),\\
            \mf{H}^{\leq 4}&=\mf{V},        & \mf{J}_4&=\{A,S,Z,Y\}, & Q[\mf{H}^{\leq 4}](\mf{v})&=P(\mf{v}).
        \end{align*}
        In $\mc{P}[\mf{H}^{\leq 3}]$, both $A$ and $B$ are pc-related to $X$ and $D$. In $\mc{P}$, the edges from $A$ to $\mf{B}_4$ are invisible, whereas those from $X$ are visible. Thus $A\in\mf{J}_4$ and $X\notin\mf{J}_4$.

        \item[5] \textit{Check the assignments (line~13 of {\ctfIDP}).}
        On each circle edge the two counterfactuals supply their response values to each other, as required by \Cref{eq: circle input agreement}. For example, $Z_{x'ays}$ receives $y$ from $Y_{x'az}$ and $s$ from $S_{x'az}$. We use the values in $\mf{t}$ for $\mf{v}^1=\mf{v}^2=\mf{v}^3$. For $\mf{v}^4$, we change only $X$ to $x'$. This satisfies \Cref{eq: prefix assignment agreement} because $X\notin\mf{J}_4$ and $S,Z,Y$ all receive $x'$.

    \item[6] \textit{Compute the conditional probability (line~14 of {\ctfIDP}, followed by division by $P(x)$).}
    The first three ratios in \Cref{eq: counterfactual factor identification} telescope. We evaluate the last ratio at $X=x'$, giving: 
    \begin{align*}
        Q[\mf{T}_\star](\mf{t}) 
        &= P(a,b,c,x,d) \cdot 
        \frac{P(a,b,c,x',d,s,z,y)}{P(a,b,c,x',d)} &\text{\Cref{eq: counterfactual factor identification}}\\
        &=P(a,b,c,x,d)P(s,z,y\mid a,b,c,x',d).
    \end{align*}
    We sum over $s,z$ and use the m-separation of $Y$ from $\{B,C,D\}$ given $\{A,X\}$. 
    \begin{align*}
        P(Y_{x',Z_{x',Y_x}}=y,X=x)
        & =\sum_{abcd}P(a,b,c,x,d)P(y\mid a,b,c,x',d)\\
        & =\sum_a P(a,x)P(y\mid x',a).
    \end{align*}
    Dividing by $P(x) > 0$ then gives:
    \begin{align*}
        P(Y_{x',Z_{x',Y_x}}=y\mid X=x)&=\sum_a P(a\mid x)P(y\mid x',a).
    \end{align*}
\end{itemize}

\section{Algorithmic Complexity}\label[appendix]{app:complexity}
\subsection{Complexity of \zero}\label[appendix]{sec: complexity of zero}

Let $n = \lvert \mf{V} \rvert$, and let $\mc{T}_{\mathtt{Rule}}$ denote the worst-case cost of orientation closure for one accepted candidate. We show that this cost is polynomial in $n$.

We first bound the work needed to find one applicable rule in the fixed set $\mc{R}_1$--$\mc{R}_3$, $\mc{R}'_4$, $\mc{R}_8$--$\mc{R}_{10}$, and $\mc{R}_{11}$. For each rule, we choose the vertices named in its statement, such as $\langle X,Z,Y \rangle$ in $\mc{R}_1$. Their number is fixed by the rule and does not grow with $n$. We therefore have only polynomially many choices to check for the required edge marks and adjacencies. When a rule also requires a path, we test whether such a path exists using a polynomial-time reachability search \citep{zhang2008b}. In particular, $\mc{R}'_4$ uses the discriminating path search for $\mc{R}_4$, whereas $\mc{R}_{11}$ needs only an edge mark check. Thus one scan of all possible rule applications takes polynomial time.

We next bound the number of scans. Every successful application replaces at least one circle by a tail or an arrowhead, and subsequent rules never restore that circle. The skeleton is unchanged, so the candidate graph has at most $2\lvert \mf{E} \rvert = \mc O(n^2)$ endpoints to resolve, where $\mf{E}$ is its edge set. After at most this many successful scans, one final scan finds no applicable rule. Combining this bound with the polynomial cost of each scan proves that orientation closure takes polynomial time. 

\paragraph{Remaining terms.} Each examined candidate requires one validity check, which takes $\mc{O}(n^3)$ time \citep{wang2023sound}, and each accepted candidate requires one orientation closure, which costs $\mc{T}_{\mathtt{Rule}}$. At a terminal PMG, one scan of \Cref{eq:zero-forced-equality} compares at most $m^2$ pairs with $W_i=W_j$, each in $\mc{O}(n)$ time, and substituting a new representative takes $\mc{O}(mn)$ time. Each forced equality merges two classes of the $m$ response values, so at most $m$ scans force an equality before a final scan finds none or a conflict. Hence forced equality closure takes $\mc{O}(m^3n)$ time at each terminal PMG, and the search takes $\mc{O}(\kappa(n^3+\mc{T}_{\mathtt{Rule}}+m^3n))$ time given the PAST representation. 

\subsection{Computational Hardness of Structural Zero Detection}\label[appendix]{sec:computational hardness of structural zero}

Given a PAG $\mc{P}$ and an explicitly listed unnested query $P(\mf{y}_\star)$, deciding whether $P(\mf{y}_\star) = 0$ in every compatible SCM is coNP-hard. This holds even when $\mc{P}$ has a complete skeleton with circles at every endpoint, the query uses only the values $0$ and $1$, and no queried counterfactual intervenes on its own underlying variable. The hardness also holds when every observed domain is prescribed to be $\{0,1\}$. Consequently, unless $\text{P} = \text{NP}$, no deterministic algorithm solves every such instance in time polynomial in the combined PAG and query encoding length. 

\begin{proposition}\label{prop: hardness of structural zero detection}
    Given a PAG $\mc{P}$ and an explicitly listed unnested query $P(\mf{y}_\star)$, deciding whether $P(\mf{y}_\star) = 0$ in every compatible SCM is coNP-complete in the combined PAG and query encoding length.
\end{proposition}
\begin{proof}[Proof of \Cref{prop: hardness of structural zero detection}]
    We reduce the complement of the NP-complete ordering problem \textsc{betweenness} \citep{opatrny1979Ordering} to structural zero detection. An instance $\mathds{J}$ consists of a finite set and triples $\langle x_i,y_i,z_i \rangle$ of distinct elements. It is satisfiable if a total order places $y_i$ between $x_i$ and $z_i$ for every triple. We may assume at least one triple: adding a disjoint triple on three new elements preserves satisfiability. 

    \textbf{Counterfactual requirements enforce an ordering constraint.~} 
    For distinct observed variables $X,Y,Z,W$ and a disjoint set $\mf{S}$ with assignment $\mf{s}$, we define the event:
    
    \begin{equation}
    \begin{aligned}
          \varepsilon_{\mf{s}}(X,Y,Z,W)=\{&
     Y_{\mf{s},X=0,Z=0}=0,\quad Y_{\mf{s},X=1,Z=1}=1,\\
     &X_{\mf{s},Y=0}=0,\quad Z_{\mf{s},Y=0}=0,\\
     &W_{\mf{s},Y=1}=0,\quad W_{\mf{s},Y=1,X=0,Z=0}=1\}.
     \label{eq:zero-hardness-six-requirements}
    \end{aligned}
    \end{equation}
    We fix an exogenous realization satisfying $\varepsilon_{\mf{s}}(X,Y,Z,W)$ and work in the model after $do(\mf{S} = \mf{s})$. If neither $X$ nor $Z$ were a directed ancestor of $Y$ in this model, changing their intervention values could not change $Y$. The first two requirements prescribe different values of $Y$ under those changes, so at least one of $X,Z$ must be a directed ancestor of $Y$. 

    We now suppose that $Y$ is a directed ancestor of neither endpoint. Changing its intervention from $Y = 0$ to $Y = 1$ then leaves both endpoints unchanged, so the third and fourth requirements give $X_{\mf{s},Y=1} = Z_{\mf{s},Y=1} = 0$. Under $do(\mf{S} =\mf{s},Y=1)$, an additional intervention setting $X = Z = 0$ fixes both variables at values they already attain. It therefore leaves the solution, including $W$, unchanged. This contradicts the last two requirements, which assign $W$ the values $0$ and $1$. We conclude that $Y$ is an ancestor of at least one endpoint. This cannot be an endpoint that is also an ancestor of $Y$, because the model is acyclic. Thus one endpoint precedes $Y$ and the other follows it in every topological order. The corresponding directed paths also exist in the original graph, since intervention only removes arrows. None of these steps excludes latent variables or requires the observed domains to be binary. 

    Conversely, we write $L,H$ for the earlier and later endpoints in either order $X,Y,Z$ or $Z,Y,X$, and place $W$ after them. The binary equations:
    \begin{equation}
      l\gets0,\qquad y\gets l,\qquad h \gets y,
     \qquad w \gets 1-h
     \label{eq:zero-hardness-binary-equations}
    \end{equation}
    satisfy all six requirements: fixing both endpoints to zero or one gives the corresponding value of $Y$; fixing $Y=0$ makes both endpoints zero; and fixing $Y=1$ gives $W=0$, whereas additionally fixing both endpoints to zero gives $W=1$. 

    \textbf{A polynomial construction combines the constraints.~} 
    Suppose $\mathds{J}$ has $q$ elements and $k \geq 1$ triples. We introduce an observed variable for each element, a distinct auxiliary variable $W_i$ for each triple, and $r = \lceil \log_2(k+1) \rceil$ observed selector variables $\mf{S}$. For the $i$th triple, we write $X_i,Y_i,Z_i$ for the variables of $x_i,y_i,z_i$. We choose distinct nonzero binary assignments $\mf{s}_1, \cdots, \mf{s}_k$ to $\mf{S}$, and let:
    \begin{equation}
        \varepsilon_{\mathds{J}} = \bigcap_{i=1}^{k} \varepsilon_{\mf{s}_i}(X_i, Y_i, Z_i, W_i),
     \label{eq:zero-hardness-query}
    \end{equation}
    and set $n = q + k + r$. We supply the complete all-circle PAG $\mc{P}_n$ on these $n$ variables. To check that this PAG is valid, we note that every complete skeleton MAG encodes no m-separations, so all such MAGs belong to one Markov equivalence class. For any pair of vertices, complete DAGs with the two possible orders give a tail or an arrowhead at either endpoint. Thus no endpoint mark is invariant, and every mark in the representing PAG is a circle. The query has $6k$ requirements, each intervening on at most $r + 3$ variables. Its encoding uses $\mc{O}(k(r+1) \log(n + 1))$ bits, and the PAG uses $\mc O(n^2)$ bits. Hence the reduction outputs a polynomial-size instance. 

    We first suppose that $\varepsilon_{\mathds{J}}$ holds at some exogenous realization of a recursive SCM. For each triple, the six requirements force its middle variable to lie between its endpoints in every topological order of the original graph. We take one such order and restrict it to the element variables; this single order satisfies all triples of $\mathds{J}$. Consequently, if $\mathds{J}$ is unsatisfiable, no exogenous realization in any recursive SCM can satisfy the event. In particular, the event is zero in every compatible SCM, including those whose domains contain further values. 

    We next suppose that $\mathds{J}$ has a satisfying order. We place the selectors first, the element variables in this order next, and all $W_i$ last. At selector assignment $\mf{s}_i$, we use \Cref{eq:zero-hardness-binary-equations} for $X_i,Y_i,Z_i,W_i$ and set the remaining non-selector variables to zero. Although an element may occur in several triples, its structural function receives a different selector assignment for each triple. We can therefore prescribe these response values within one function without conflicting values at the same assignment. All its observed arguments precede its outcome in the chosen order, so the resulting equations $\{\zeta_V\}$ are recursive and satisfy every event in the intersection. We set each selector factually to zero and each non-selector function to zero on unused selector assignments. Since $\mf{0}$ is unused, these equations have factual solution $\mf{0}$.

    \textbf{The satisfying equations admit a positive compatible SCM.} 
    We take one vector-valued exogenous root $U = (U_V)_{V\in\mf V}$, uniform on $\{0,1\}^{n}$. For each observed variable $V$, we denote its arguments in the preceding deterministic equations by $\mf{A}_V$ and, for $\mf{a}_V \in \Omega_{\mf{A}_V}$, define:
    \begin{equation}
     v \gets
     \begin{cases}
     \zeta_V(\mf{a}_V) & \text{if~} U = \mf{0},\\
     U_V & \text{o.w}.
     \end{cases}
     \label{eq:zero-hardness-positive-model}
    \end{equation}
    We retain the same order of the observed variables, so this SCM is recursive. A single exogenous root also satisfies our independence assumption. We check its factual solution separately in the two cases in \Cref{eq:zero-hardness-positive-model}: when $U = \mf{0}$, the equations $\{\zeta_V\}$ have solution $\mf{0}$; otherwise, each variable equals its corresponding value $U_V$. Hence the factual observed vector always equals $U$, giving $P(\mf{v}) = \frac{1}{2^n} > 0$ at every binary assignment. At $U = \mf{0}$, every non-intervened variable follows its equation in $\{\zeta_V\}$. Thus each intervention produces the same response values as under those deterministic equations, and every triple's six requirements hold. This event has probability $2^{-n}$, and therefore $P(\varepsilon_{\mathds{J}}) \geq \frac{1}{2^n} > 0$.

    We also verify graphical compatibility. The root $U$ is a listed argument of every observed equation, so every pair of observed vertices has a latent common parent. Their induced MAG therefore has a complete skeleton and lies in $[\mc{P}_n]$. Together with the positive observational distribution just established, this gives a compatible SCM in which the query is positive. Although $U$ has exponentially many possible values, we use this SCM only to prove existence. The reduction outputs the pair $\langle\mc P_n, \varepsilon_{\mathds{J}}\rangle$, whose polynomial size was established above.

    We have proved $ \mathds{J} \notin\textsc{betweenness}$ if and only if $P^{\mc{S}}(\varepsilon_{\mathds{J}})=0$ for every SCM $\mc{S}$ compatible with $\mc{P}_n$. Both directions hold when domains are prescribed to be binary and when they may be any finite sets containing the specified values. This polynomial reduction proves coNP-hardness. A polynomial-time structural zero test, followed by complementation of its answer, would decide \textsc{betweenness} in polynomial time, proving the consequence.

    \textbf{Membership in coNP.~}
    We now show that the complementary problem, whether the query has positive probability in some compatible SCM, belongs to NP.
    
    We apply effectiveness and minimization, resolving any immediate contradiction or empty query. We construct the normalized possible ancestor collection $\mf{W}_\star = \{W_{i[\mf{t}_i]}\}_{i=1}^m$ and its PAST intervention assignments $\mf{p}_i$. We set $n = \lvert \mf{V} \rvert$. This construction introduces at most $n$ counterfactuals per original query requirement, and each counterfactual's intervention assignment specifies values for at most $n-1$ possible parents. 

    We use a certificate consisting of a causal diagram $\mc{G}$ on $\mf{V}$ and an assignment $\mf{w}^\ast = \langle w_1^\ast, \cdots, w_m^\ast \rangle$ to $\mf{W}_\star$. We write $\mf{p}_i^\ast$ for $\mf{p}_i$ after replacing each free summation index by the value recorded in the certificate, and put $\mf{A}_W := \Pa(W)_{\mc G}$. When the first condition below holds, every parent of $W$ in $\mc{G}$ is a possible parent of $W$ in $\mc{P}$, so $\mf{p}_i^\ast$ assigns every vertex of $\mf{A}_{W_i}$. We verify the following three conditions:
    \begin{enumerate}
    \item \textit{Graph compatibility.~}
    The directed part of $\mc{G}$ is acyclic, and its induced MAG belongs to $[\mc{P}]$. 

    \item \textit{Agreement with the query.~}
    The assignment preserves the queried values $\mf{w}^\ast \cap \mf{Y}_\star=\mf{y}$.

    \item \textit{Consistency of function evaluations.~} 
    For every pair $i,j$ with $W_i = W_j = W$, $\mf{p}_i^\ast \cap \mf{A}_W = \mf{p}_j^\ast \cap \mf{A}_W \Longrightarrow w_i^\ast = w_j^\ast$.
    \end{enumerate}
    For the third condition, we compare only requirements for the same underlying variable $W$. If their assignments to $\Pa(W)_{\mc{G}}$ agree, one deterministic structural function at a fixed exogenous realization must return the same value for both. This is the only compatibility condition needed to complete the certified function evaluations. 

    We check graph compatibility by converting the certified causal diagram $\mc{G}$ to its induced MAG and comparing it with one representative of $[\mc{P}]$. We obtain that representative by replacing each ${\cdedge}$ edge with a directed edge and orienting each chordal bucket according to the reverse of a perfect elimination ordering; \Cref{lem: lem 6 in jaber2022} ensures that the result belongs to $[\mc{P}]$. This construction, the conversion to a MAG, and the Markov equivalence test are polynomial time \citep{hu2020faster}. We then compare the certified values with the query and check at most $m^2$ pairs of counterfactuals for agreement at identical actual parent assignments. Thus all three checks take polynomial time. 

    If the query has positive probability in a compatible SCM, we choose an exogenous realization satisfying it and record the values of all counterfactuals in $\mf{W}_\star$. Its causal diagram and these values give an accepted certificate, since equal actual parent assignments at the same exogenous realization produce equal response values.

    Conversely, we suppose $\langle \mc{G},\mf{w}^\ast \rangle$ is accepted. We let $\Omega_W$ be a finite non-empty set containing the values of $W$ specified in the query and the response values of $W$ recorded in the certificate, or $\Omega_W=\{0,1\}$ when domains are prescribed to be binary. For each $W \in \mf{V}$, we define a deterministic function $\zeta_W : \Omega_{\mf{A}_W} \to \Omega_W$ at every certified actual parent assignment by $\zeta_{W_i}(\mf{p}_i^\ast \cap \mf{A}_{W_i}) := w_i^\ast$ for $i= 1,\cdots, m$. 

    We use the third condition to ensure that each prescribed actual parent assignment receives only one value. We can therefore extend each $\zeta_W$ arbitrarily to all other assignments, choosing any function for a variable with no requirement. To check the resulting counterfactual values, we proceed in a topological order of $\mc{G}$. An intervened parent has its specified intervention value; the counterfactual of every non-intervened actual parent belongs to the ancestral collection and has already attained its certified value. Thus each structural function is evaluated at the certified parent assignment and returns the certified response value. This proves $\mf{W}_\star = \mf{w}^\ast$, which includes the original query. A variable with no actual parents gives the induction base. 

    To obtain a strictly positive observational distribution, we give each observed variable $W$ a private random function $\eta_W:\Omega_{\mf{A}_W}\to\Omega_W$. Its values at distinct actual parent assignments are independent and uniform on $\Omega_W$, and the functions are independent across variables. We define the structural equation by $w \gets \eta_W(\mf{a})$ where $\mf a \in \Omega_{\mf{A}_W}$. We retain every observed parent as a listed argument. For each bidirected edge of $\mc{G}$, we include an additional independent shared root as an unused listed argument of both endpoint functions. Under our listed-argument convention, the resulting SCM $\mc{S}$ has causal diagram $\mc{G}$ and is compatible with $\mc{P}$. 

    We evaluate the factual variables in a topological order. Before evaluating $W$, the earlier variables have used only their own private functions and hence are independent of $\eta_W$. Conditional on their values, the actual parent assignment of $W$ is fixed, and the value of $\eta_W$ at that assignment is uniform on $\Omega_W$. Multiplying these conditional probabilities gives:
    \begin{align*}
        P^{\mc{S}}(\mf{v})
        =
        \prod_{W \in \mf{V}}\frac{1}{\lvert \Omega_W \rvert} >0,    
    \end{align*}
    where $\mf{v} \in \Omega_{\mf{V}}$. Moreover, every $\zeta_W$ has positive probability under the random-function construction:
    \begin{align*}
    P^{\mc{S}}(\eta_W = \zeta_W)
    =
    \frac{1}{\lvert \Omega_W \rvert^{\lvert \Omega_{\mf{A}_W} \rvert}}
    >0.        
    \end{align*}
    
    On the event $\bigcap_{W \in \mf{V}}\{\eta_W=\zeta_W\}$, every counterfactual under its certified intervention assignment $\mf{p}_i^\ast$ equals the value recorded in the certificate. Therefore, by PAST:
    \begin{equation}
        \begin{aligned}
        P^{\mc{S}}(\mf{y}_\star)
        &\geq P^{\mc{S}}(\mf{W}_\star = \mf{w}^\ast)
        =P^{\mc S}\left(\bigwedge_{i=1}^m
        W_{i[\mf p_i^\ast]}=w_i^\ast \right)\\
        &\geq P^{\mc{S}}\left(
        \bigcap_{W \in \mf{V}}\{\eta_W = \zeta_W\}
      \right)
        = \prod_{W \in \mf{V}}
      \frac{1}{\lvert \Omega_W \rvert^{\lvert \Omega_{\mf{A}_W} \rvert}}
        >0. 
    \end{aligned}
    \end{equation}
    Finally, we encode the graph using $\mc{O}(n^2)$ bits and include one response value for each of the $m$ counterfactuals in the certificate. For each underlying variable, we label equal values identically and distinct values differently. Values specified in the query retain their labels; the other response values require at most $m$ additional labels of polynomial encoding length. For prescribed binary domains, we additionally verify that every certified value lies in $\{0,1\}$. The full functions $\zeta_W$ establish existence only and are not part of the certificate. Thus the complementary problem belongs to NP, and structural zero detection belongs to coNP. Together with the reduction above, this establishes coNP-completeness. 
\end{proof}

\subsection{Complexity of \textsc{merge}}\label[appendix]{sec: complexity of merge}

We measure the cost given the indexed PAST representation. Let $n = \lvert \mf{V} \rvert$, $m = \lvert \mf{W}_\star \rvert$, and $\rho = \sum_{i=1}^m \lvert \Poss\Pa(W_i)_{\mc{P}} \rvert$. We store specified values and summation indices as symbols and list the possible parents of each underlying variable in a fixed order. The representation stores $\mc{O}(m + \rho)$ response values and intervention values. We count each comparison of two stored symbols as one operation. 

In each round, we compute $\mf{p}_i^{\Pi^k}$ from the original intervention assignments. For each variable, we use the same symbol wherever a specified value appears and a separate symbol for each summation index. We link the first response value in each block of $\Pi^k$ to every other response value in the block. There are at most $m$ links. We find their connected components and substitute one representative per component throughout the intervention assignments. This takes $\mc{O}(m+\rho)$ time and includes equalities implied by transitivity.

We sort the equalities within each block by $\mf{p}_i^{\Pi^k}$. Since the underlying variable is the same throughout a block, comparing two assignments takes time linear in one plus the number of its possible parents. Summing the sorting costs over all blocks gives $\mc{O}((m+\rho)\log(m+1))$ time per round.

We next count the rounds. Every round before convergence splits at least one block of a partition of $m$ equalities, so at most $m$ rounds are needed. We check the queried values for conflicts, form $\mc{I}$, and record the substitutions in \Cref{eq: merging representatives}. Applying them to the equalities indexed by $\mc{I}$ takes one further pass, so these steps take $\mc{O}(m+\rho)$ time. We therefore obtain $\mc{O}(m (m + \rho) \log(m+1))$ time. We reuse the working storage at successive rounds, giving $\mc{O}(m + \rho)$ space. Finally, each of the $m$ intervention assignments specifies values for at most $n - 1$ possible parents, so $\rho \leq m(n-1)$. Substitution yields the stated bounds $\mc{O}(m^2 n \log(m+1))$ time and $\mc{O}(mn)$ space.

\subsection{Complexity of \ctfIDP}\label[appendix]{sec: complexity of ctfIDP}

We measure the cost from line~7 of {\ctfIDP} (\Cref{alg: ctfIDP}), given the expression $P(\mf{y}_\star) = \sum_\mf{b} Q[\mf{T}_\star](\mf{t})$ produced by tools \ding{182}--\ding{186}. Let $n = \lvert \mf{V} \rvert$. We retain the symbols used for specified values and summation indices during tool processing. We construct new expressions by referring to expressions already stored. We count one operation for comparing two stored symbols or for reading or updating one vertex label, edge mark, variable name, or reference to a stored expression. In {\Identify} (\Cref{alg:identify}), we share the fixed bucket order and cache throughout the recursion. We evaluate the three calls in a region decomposition in the order $\mf{A}$, $\mf{D}$, and $\mf{I}$, returning {\FAIL} immediately if a call returns {\FAIL}. 

\begin{proposition}\label{prop: complexity of ctfIDP}
    From line~7 of \ctfIDP, after tool processing, it takes $\mc{O}(n^6)$ time to construct an identifying expression or return {\FAIL}. In particular, the work outside {\Identify} takes $\mc{O}(n^5)$ time. 
\end{proposition}
\begin{proof}[Proof of \Cref{prop: complexity of ctfIDP}]
    \textbf{The cache preserves the required factors.} We first justify the cache in {\Identify}. We fix the bucket order $\mf{B}_1 \prec \cdots \prec \mf{B}_k$ of $\mc{P}$, write $\mf{H}^{\leq i } = \bigcup_{j \leq i} \mf{B}_j$, and set $\mf{H}^{\leq 0} = \varnothing$. For every union $\mf{S}$ of buckets, we use the restricted order and obtain:
    \begin{align*}
        Q[\mf{S}](\mf{v}) = \prod_{i: \mf{B}_i \subseteq \mf{S}} 
        \frac{
        \sum_{\mf{v} \cap (\mf{S} \setminus \mf{H}^{\leq i})}
        Q[\mf{S}](\mf{v})
        }{
        \sum_{\mf{v} \cap (\mf{S} \setminus \mf{H}^{\leq i-1})}
        Q[\mf{S}](\mf{v})
        }
    \end{align*}
    by the chain rule in the bucket order. To justify the divisions, we consider an exogenous realization with factual assignment $\mf{v}$. Intervening on $\mf{V} \setminus \mf{S}$ at the values in $\mf{v}$ leaves that solution unchanged, so this realization also contributes to $Q[\mf{S}](\mf{v})$. Consequently, $Q[\mf{S}](\mf{v}) \geq P(\mf{v}) > 0$, and each denominator, which is a marginal of $Q[\mf{S}]$, is positive as well. 

    We use the equality for each bucket established in the proof of Proposition~5 in \citet{jaber2022causal}. For a region decomposition of the current target $\mf{C}$ at a selected bucket $\mf{B}^\ast$, we set $\mf{A} = \mc{R}_{\mf{B}^\ast}^{\mf{C}}$, $\mf{D} = \mc{R}_{\mf{C} \setminus \mf{A}}^{\mf{C}}$, and $\mf{I} = \mf{A} \cap \mf{D}$. We have $\mf{A} \cup \mf{D} = \mf{C}$. For each $\mf{S} \in \{\mf{A}, \mf{D}, \mf{I} \}$ and each $\mf{B}_i \subseteq \mf{S}$, the inherited order gives:
    \begin{align*}
        \frac{
        \sum_{\mf{v} \cap (\mf{C} \setminus \mf{H}^{\leq i})}
        Q[\mf{C}](\mf{v})
        }{
        \sum_{\mf{v} \cap (\mf{C} \setminus \mf{H}^{\leq i-1})}
        Q[\mf{C}](\mf{v})
        }
        =
        \frac{
        \sum_{\mf{v} \cap (\mf{S} \setminus \mf{H}^{\leq i})}
        Q[\mf{S}](\mf{v})
        }{
        \sum_{\mf{v} \cap (\mf{S} \setminus \mf{H}^{\leq i-1})}
        Q[\mf{S}](\mf{v})
        }.
    \end{align*}
    We use this identity separately for each retained bucket. The cited do-calculus argument applies both to the two regions $\mf{A},\mf{D}$ and to their intersection $\mf{I}$. Thus changing the target from $\mf{C}$ to one of these sets preserves each bucket's ratio, not only the product of all ratios.
    
    We return immediately for empty target sets or target sets containing only part of a bucket. For the remaining calls, we denote the initial arguments by $\mf{C}_0$, $\mf{T}_0$, $Q_0 = Q[\mf{T}_0]$ and initialize the cache only on that outermost call. We maintain the invariant:
    \begin{align*}
        \mathds{K}[\mf{B}_i](\mf{v}) = 
        \frac{
        \sum_{\mf{v} \cap (\mf{C}_0 \setminus \mf{H}^{\leq i})}
        Q[\mf{C}_0](\mf{v})
        }{
        \sum_{\mf{v} \cap (\mf{C}_0 \setminus \mf{H}^{\leq i-1})}
        Q[\mf{C}_0](\mf{v})
        },
    \end{align*}
    where each stored expression is obtained from $Q_0$. Every recursive target contains whole buckets from $\mf{C}_0$. At a region decomposition, the preceding equality identifies the ratio for a bucket in the child target with its ratio in the parent target. Following these equalities back to $\mf{C}_0$ gives the displayed ratio, regardless of which recursive call first computes it. At a removal step, only the second argument and its supplied expression change; the target $\mf{C}$ and the ratios in $Q[\mf{C}]$ remain the same. This is why an entry indexed only by $\mf{B}_i$ can be reused throughout this outermost call. 

    We now check the return cases. If every bucket of the current target $\mf C$ has a cached factor, the chain-rule product gives $\prod_{\mf{B} \subseteq \mf{C}} \mathds{K}[\mf{B}] = Q[\mf{C}]$. If $\mf{C} = \mf{T}$, the supplied expression is already $Q[\mf{C}]$, so we extract its missing ratios, store them, and return $Q$. In the remaining cases, the original bucket-removal formula or the region formula $\frac{Q[\mf A]Q[\mf D]}{Q[\mf I]}$ gives the required target factor. The ratio equalities above preserve the cache invariant in these recursive calls. Hence every returned expression is a valid expression for its target factor obtained from $Q_0$. 

    We also need to know what the cache contains after a successful return. We prove by induction on the recursion that it contains the factor for every bucket in that call's target. A cache return already has these factors, and the case $\mf{C} = \mf{T}$ stores any missing ones. A successful removal call inherits the property from its child because the target is unchanged. At a region decomposition, the successful calls for $\mf{A}$ and $\mf{D}$ store the factors for their union $\mf{A} \cup \mf{D} =\mf{C}$. In particular, all factors for $\mf{I}$ are then cached, so the intersection call returns their product.

    We establish completeness for $\Identify(\mf{C}_0,\mf{V},P(\mf{V}))$ by comparing with the original complete procedure under the same bucket choices. Whenever the cache cannot answer a call, we follow the original recursive step. Whenever it can answer, the preceding invariant supplies a valid expression for that call's target. Replacing that branch by its cached expression cannot turn a successful original computation into a failure. Thus every identifiable target still succeeds, while the validity of every return excludes success for a non-identifiable target. 

    \textbf{Complexity of \Identify.} We bound the number of calls by following the computation of each target bucket's factor until it is cached. At a region decomposition, we complete the call for $\mf{A}$ before starting the call for $\mf{D}$. If the first call succeeds, all factors for buckets in $\mf{A}$ are cached. The second call therefore needs new factors only for $\mf{D} \setminus \mf{A} = \mf{C} \setminus \mf{A}$. If both calls succeed, the intersection call $\Identify(\mf{I}, \mf{T}, Q)$ returns the cached product without further recursion; if either call fails, we stop immediately. Thus, each factor missing at a decomposition call requires computation in at most one recursive child.

    We next bound how long a recursive path can continue before a return. A removal step keeps $\mf{C}$ fixed and deletes a bucket from $\mf{T}$, so it strictly decreases $\lvert \mf{T} \rvert$. At a decomposition, the selected bucket $\mf{B}^\ast$ gives the proper region $\mf{A} \subsetneq \mf{C}$. No vertex of $\mf{C} \setminus \mf{A}$ is pc-related to a vertex of $\mf{B}^\ast$; otherwise, the definition of $\mf{A}$ would have included its bucket\footnote{We say that two vertices $X$ and $Y$ are \textit{pc-related} if $X = Y$ or they are connected by a collider path containing no visible edge.}. By symmetry of the pc relation, the region $\mf{D}$ generated by $\mf{C} \setminus \mf{A}$ therefore excludes $\mf{B}^\ast$. Thus both $\mf{D}$ and $\mf{I} = \mf{A} \cap \mf{D}$ are proper subsets of $\mf{C}$. The second argument $\mf T$ is unchanged in all decomposition calls, so each recursive step strictly decreases $\lvert \mf{C} \rvert + \lvert \mf{T} \rvert$. Its initial value is at most $2n$, giving at most $2n+1$ calls on any recursive path. 

    Combining these observations, the calls requiring any fixed uncached bucket factor lie on a single recursive path and number at most $2n + 1$. There are at most $n$ target buckets, so we obtain $\mc{O}(n^2)$ calls requiring uncached factors. Each such call makes at most three recursive calls. Consequently, the additional calls that return immediately from the cache or the empty target check also number $\mc{O}(n^2)$, giving $\mc{O}(n^2)$ calls in total.

    We first preprocess visibility in the original PAG $\mc{P}$. For each directed edge, we check the visibility criterion by a collider-path search. There are at most $n^2$ edges, and each search takes $\mc{O}(n^2)$ time, giving $\mc{O}(n^4)$ time for this preprocessing. We store the results and reuse them throughout the recursion, including when paths are restricted to induced graphs.

    At each recursive call, we compute the pc relation between every pair of retained vertices in the required induced graphs. This requires $\mc{O}(n^2)$ collider-path searches, each taking $\mc{O}(n^2)$ time, and therefore costs $\mc{O}(n^4)$. We also compute buckets from circle paths and possible descendants from possibly directed paths. Once the pc relation and buckets are available, we form each required region by collecting the buckets that intersect the corresponding pc set. These computations, together with checking the candidate buckets in the fixed order, fit within the same $\mc{O}(n^4)$ bound per call.

    We next account for constructing the returned expressions. For each new sum, product, or ratio, we record the operation and references to the expressions it uses. For a sum, we additionally record the variables being summed out. Thus, using an existing expression does not require copying it. A removal step introduces a constant number of expressions and at most $\mc{O}(n)$ variable names in its summations. A decomposition step combines the expressions returned by its children, and a cache return combines at most $n$ stored factors. These operations cost at most $\mc{O}(n)$ per call, apart from extracting new bucket factors when $\mf{C} = \mf{T}$.

    We store each bucket factor only once. Since there are at most $n$ original buckets and each stored ratio requires at most $\mc{O}(n)$ variable names in its two summations, all such extractions together cost $\mc{O}(n^2)$. The remaining expression construction costs $\mc{O}(n^3)$ across the $\mc{O}(n^2)$ calls. Combining preprocessing, graphical computations, and expression construction, we obtain $\mc{O}(n^4) + \mc{O}(n^2)\mc{O}(n^4) + \mc{O}(n^3) = \mc{O}(n^6)$ time for {\Identify}.

    \textbf{Complexity of the remaining steps.}
    We finally bound the work from line~7 of {\ctfIDP} outside {\Identify}. We access the indexed counterfactuals returned by \textsc{merge} without copying the collection. While forming $\mf{T} = \mf{V}(\mf{T}_\star)$, we record each counterfactual's underlying variable and return $\FAIL$ as soon as a variable appears for the second time. This checks the condition $\lvert \mf{T}_\star \rvert > \lvert\mf{T}\rvert$ by detecting the first repeated underlying variable. Reading further counterfactuals cannot remove a repetition already found. Since there are only $n$ underlying variables, we inspect at most $n + 1$ counterfactuals before detecting a repetition. We need only their underlying variable names at this stage and do not yet read their intervention assignments.
    
    If the check succeeds, the retained counterfactuals have distinct underlying variables, so $s = \lvert \mf{T}_\star \rvert \leq n$. Each intervention assignment specifies values for at most $n - 1$ possible parents, giving $\rho := \sum_{j=1}^{s} \lvert \Poss\Pa(T_j)_{\mc{P}} \rvert \leq s(n-1) \leq n(n-1).$ We can therefore read all retained response values and intervention assignments in $\mc{O}(n^2)$ time. We also compute the buckets and check that $\mf{T}$ contains either all or none of the vertices of each bucket within this bound.
    
    After a successful call to {\Identify}, we order the buckets contained in $\mf{T}$ and form their prefixes $\mf{H}^{\leq i}$. There are at most $n$ prefixes. For each prefix, we compute the pairwise pc relation in
    $\mc{P}[\mf{H}^{\leq i}]$ and obtain $\mf{J}_i=\pc(\mf{B}_i)_{\mc{P}[\mf{H}^{\leq i}]}$. Using the same search bound as above, this takes
    $\mc{O}(n^4)$ time per prefix and hence $\mc{O}(n^5)$ time in total.
    
    We then perform the two assignment checks in \Cref{eq: circle input agreement,eq: prefix assignment agreement}. For each $\mf{H}^{\leq i}$, we compare at most $n$ response values and $\rho$ values assigned to possible parents. Since there are at most $n$ such sets, these checks require $\mc{O}(n(n+\rho))=\mc{O}(n^3)$ comparisons in total. Each comparison uses the symbols already representing specified values and shared summation indices. We therefore do not enumerate possible assignments to $\mf b$.
    
    Finally, we construct the expression returned by {\ctfIDP}. We first form each prefix marginal from $Q[\mf{T}]$ and then apply $\mf{v}^i$ to its remaining free variables. The variables summed out remain under their summation signs. We store references to these marginals when forming the
    bucket ratios, their product, and the outer sum over $\mf{b}$, preserving each shared summation index throughout. For at most $n$ buckets, this adds $\mc{O}(n)$ expression operations and $\mc{O}(n^2)$ stored variable names and assigned values.
    
    Among the remaining steps, computing the sets $\mf{J}_i$ in the induced graphs $\mc{P}[\mf{H}^{\leq i}]$ has the largest bound, $\mc{O}(n^5)$. Adding this work to the $\mc{O}(n^6)$ cost of {\Identify} gives $\mc{O}(n^6)$ time for the identification stage starting at line~7. 
\end{proof}

\subsection{Complexity of \cutReduce}\label[appendix]{sec: complexity of cutReduce}

\begin{proposition}\label{prop: complexity of cutReduce}
    Given the preprocessed CUT expansion, {\cutReduce} takes $\mc{O}(n^7\ell^4)$ time, where $n=\lvert\mf{V}\rvert$ and $\ell$ is the number of counterfactuals, including nested ones, in the original query. 
\end{proposition}
\begin{proof}[Proof of \Cref{prop: complexity of cutReduce}]
    We count the operations in lines~1--14 of {\cutReduce} (\Cref{alg: unnesting}). Each of the at most $\ell$ counterfactuals in the original query contributes at most $n$ normalized counterfactuals through PAST. Thus $m = \lvert\mf{W}_\star\rvert \leq n \ell$. 

    \textbf{Selecting the buckets (line~1).}
    We represent each supplied value by the position of its counterfactual in $\mf{W}_\star$. Scanning the assignments $\mf{p}_i$ takes $\mc{O}(mn)$ time and tells us which counterfactuals use each value. We visit each selected bucket once and use these lists again when checking whether a counterfactual supplies a later bucket. Computing the buckets and their partial topological order takes at most $\mc{O}(n^3)$ time.

    \textbf{Finding counterfactual ancestors (lines~2--5).}
    For each of the $m$ counterfactuals, we consider at most $n+1$ choices of $\mf{P}$. For each pair $[W_{i[\mf{t}_i]},\mf{P}]$, we bound the number of sequences $O_{1[\mf{c}_1]},\ldots,O_{k[\mf{c}_k]}$ tested in line~5. For $j<k$, the counterfactual $O_{j[\mf{c}_j]}$ is unqueried and supplies the intervention value of $O_j$ in $\mf{c}_{j+1}$. Since only a queried counterfactual can supply a value through the consistency rule, $O_{j[\mf{c}_j]}$ must already supply this value in the normalized query.

    For $k>1$, we try each position where $O_{1[\mf{c}_1]}$ supplies an intervention value in the normalized query. Starting there, we follow the nesting outward. Each step uniquely determines the next counterfactual, so the starting position and the length $k-1$ determine the first $k-1$ counterfactuals. There are at most $\ell$ choices for each, giving at most $\ell^2$ such sequences. Allowing $k=1$ and testing at most $m$ choices of $O_{k[\mf{c}_k]}$ gives at most $(\ell^2+1)m$ sequences per pair.

    We need only consider $k\leq n$ since the variables $O_1,\ldots,O_k$ are distinct. We check the intervention assignments using the stored indices. Computing $\lVert W_{i[\mf{c}_1]}\rVert_{\mc{P}}$ when needed takes at most $n$ reachability searches, or $\mc{O}(n^3)$ time.

    To add vertices to $\mf{A}$, we scan at most $n$ vertices and check pairwise adjacency of at most $n$ neighbors per vertex. Each scan takes $\mc{O}(n^3)$ time. At most $n$ scans add a vertex, and at most one further scan per $j$ finds no eligible vertex. The path and adjacency checks for $O_{j-1}$ take $\mc{O}(n^2)$ time per $j$. Thus each sequence takes $\mc{O}(n^4)$ time, and the total time for lines~2--5 is bounded by $\mc{O}\bigl(m(n+1)(\ell^2+1)m n^4\bigr)=\mc{O}(n^7\ell^4)$. 

    \textbf{Checking the conditions and returning the tuple (lines~6--14).}
    We compute visibility in $\mc{P}$ once in $\mc{O}(n^4)$ time as in \Cref{sec: complexity of ctfIDP}. Checking for a pair $[W_{i[\mf{t}_i]},\{X\}]\in\textsf{Pa}$ and comparing the assignments to outside parents take $\mc{O}(mn)$ time. We then construct at most $n$ counterfactuals. PAST assigns intervention values to at most $n-1$ possible parents of each underlying variable. This takes $\mc{O}(n^2)$ time and completes the bound.
\end{proof}

\section{Limitations}\label[appendix]{app:limitation}
\paragraph{Conditioning on counterfactual evidence.}
{\ctfIDPc} assumes factual evidence, so each conditioning variable is evaluated under the empty intervention. \citet{jaber2022causal} developed \textsc{CIDP}, a complete algorithm for identifying conditional causal effects $P_{\mf{x}}(\mf{y} \mid \mf{z})$ from a PAG and $P(\mf{V})$. \citet{pmlr-v216-kivva23a} study the same queries given a causal diagram and an arbitrary collection of $\mc{L}_2$ distributions. They use Rule~2 of do-calculus \citep{pearl:2k} to find the maximal subset of $\mf{Z}$ for which setting the variables to their specified values has the same effect as conditioning on them. They show that the original query is identifiable if and only if the joint distribution of $\mf{Y}$ and the remaining conditioning variables is identifiable under the extended intervention. \citet{correa2021nested} consider counterfactual queries in which the outcome and the evidence may involve different interventions. Given a causal diagram, they retain only the ancestral components that contain a queried outcome. We believe that a key step toward extending {\ctfIDPc} is to define \textit{possible} ancestral components in a PAG and relate them to the maximal subset in the reduction of \citet{pmlr-v216-kivva23a}. Replacing ancestors with possible ancestors may retain factors that cancel in individual causal diagrams. To establish completeness, one would have to show that identifying the resulting joint query is necessary for identifying the conditional query. We leave this extension to future work.

\paragraph{Worst-case complexity of {\zero}.}
Given the PAST representation, the search in {\zero} (\Cref{alg:zero}) takes $\mc{O}(\kappa(n^3+\mc{T}_{\mathtt{Rule}}+m^3n))$ time, where $\kappa$ can grow exponentially in $n$. Since structural zero detection is coNP-complete (\Cref{prop: hardness of structural zero detection}), no algorithm solves all instances in polynomial time unless $\text{P}=\text{NP}$.

\paragraph{Further directions.}
We restrict our attention to observed variables with finite domains. Extending our results to continuous variables would require revisiting both the positivity assumption and structural zero detection. In particular, a counterfactual event may have probability zero even when its specified values are attainable. Our algorithms also take the PAG and observational distribution as given. Future work could address the statistical challenges of estimating the identified quantities from finite samples while accounting for uncertainty in the PAG learned from data. 

\section{Formal Verification}\label[appendix]{app:formal_verification}
We formalized and verified our main theoretical results in \textsc{Lean}~4 \citep{lean4}. These include the identification criterion for \ctf-factors
(\Cref{thm: identification of a counterfactual factor}), the soundness and completeness of {\ctfIDP} (\Cref{thm: completeness of ctfIDP}), and its extensions to factual evidence (\Cref{cor: ctfIDPc}) and finite nested joint queries (\Cref{cor: completeness of unnesting}).

All 319 proof modules passed kernel verification in \textsc{Lean}~4.36.0. We further audited the axiom dependencies of all declarations and confirmed that
the formal proofs rely only on the three standard axioms of \textsc{Lean} (\texttt{propext}, \texttt{Classical.choice}, and \texttt{Quot.sound}), with no dependence on unproved placeholders or additional axioms. 

\section{Omitted Proofs}\label[appendix]{app:proofs}
\subsection{Proof of Lemma~\ref{lem: minimization over pag}}
\begin{proof}[Proof of \Cref{lem: minimization over pag}]
    We fix a compatible causal diagram $\mc{G}$. Each edge $A\to B$ of $\mc{G}$ is $A\to B$ in the induced MAG, so in $\mc{P}$ it has no arrowhead at $A$ and no tail at $B$. Hence every directed path in $\mc{G}$ is possibly directed in $\mc{P}$. We consider a directed path from a vertex in $\mf{X} \setminus \mf{Z}$ to $Y$ and take its last vertex in $\mf{X}$. The part of the path from this vertex to $Y$ has no internal vertex in $\mf{X}$, so the definition of $\mf{Z}$ places this vertex in $\mf{Z}$. Thus, every directed path from a removed intervention to $Y$ passes through a retained intervention. Under $do(\mf{Z} = \mf{x} \cap \mf{Z})$, the retained values are fixed and cannot transmit a change from a removed intervention. Removing the interventions on $\mf{X}\setminus\mf{Z}$ therefore leaves the counterfactual of $Y$ unchanged. 
\end{proof}

\subsection{Proof of Lemma~\ref{lem: past}}
\begin{proof}[Proof of \Cref{lem: past}]
    We fix a compatible SCM with causal diagram $\mc{G}$ and an exogenous realization $\mf{u}$. With $\mf{u}$ fixed, each observed variable is a deterministic function of its observed parents in $\mc{G}$. We first suppose that the original ancestral conjunction holds, namely, $W_{i[\mf{t}_i]}(\mf{u}) = w_i$ for every $i$. We show that the same realization satisfies the parent-fixed conjunction.
    
    We first take $T \in \Poss\Pa(W_i)_{\mc{P}} \setminus \mf{T}_i$, so $T$ is not intervened on in the counterfactual $W_{i[\mf{t}_i]}$. We show that $\mf{w}$ specifies the value of $\lVert T_{\mf{t}_i} \rVert_{\mc{P}}$. We choose a queried $Y_{\mf{x}}$ that contributed $W_{i[\mf{t}_i]} = \lVert W_{i[\mf{x}]} \rVert_{\mc{P}}$ in \Cref{eq: possan counterfactual affecting target}. If $T$ belonged to $\mf{X}$, the edge from $T$ to $W_i$ would retain its intervention under minimization. Hence $T \notin \mf{X}$. We prepend this edge to a possibly directed path from $W_i$ to $Y$ in $\mc{P} \setminus \mf{X}$, or take the suffix starting at $T$ if $T$ already lies on the path. Thus $\lVert T_{\mf{x}} \rVert_{\mc{P}} \in \mf{W}_\star$. 
    
    We now show that $\lVert T_{\mf{x}} \rVert_{\mc{P}} = \lVert T_{\mf{t}_i} \rVert_{\mc{P}}$. Every intervention retained for $T_{\mf{x}}$ belongs to $\mf{T}_i$, since we can extend its possibly directed path to $T$ by the edge to $W_i$, or stop at $W_i$ if it occurs earlier. Conversely, a path to $T$ with no internal vertex in $\mf{T}_i$ cannot pass through an internal vertex of $\mf{X} \setminus \mf{T}_i$. The last such vertex would itself be retained for $T_{\mf{x}}$ and hence belong to $\mf{T}_i$. Thus both minimizations retain the same interventions. Minimization preserves that counterfactual, and \Cref{eq: past parent assignment} uses its value in $\mf{p}_i$. Hence:
    \begin{align*}
        T_{\mf{t}_i}(\mf{u}) 
        &= (\lVert T_{\mf{t}_i} \rVert_{\mc{P}})(\mf{u}) \\
        &= \mf{w} \cap \{\lVert T_{\mf{t}_i} \rVert_{\mc{P}}\} 
        = \mf{p}_i \cap \{T\}.
    \end{align*}
    We next take $T \in \Poss\Pa(W_i)_{\mc{P}} \cap \mf{T}_i$. This parent is intervened on, so effectiveness gives its value directly:
    \begin{align*}
        T_{\mf{t}_i}(\mf{u}) = \mf{t}_i \cap \{T\} = \mf{p}_i \cap \{T\}.
    \end{align*}

    Every parent in $\Pa(W_i)_{\mc{G}}$ is a possible parent in $\mc{P}$, so these two cases cover all arguments of $W_i$'s structural function other than the fixed exogenous values. Under the original intervention, these arguments take the values prescribed by $\mf{p}_i$. Intervening to fix them at those values therefore preserves the value of $W_i$ under the original intervention. The additional interventions in $\mf{p}_i$ are on variables other than $W_i$ and its parents and do not change this structural evaluation. Hence, $W_{i[\mf{t}_i]}(\mf{u}) = W_{i[\mf{p}_i]}(\mf{u}) = w_i$.
     
    Conversely, we suppose that $W_{i[\mf{p}_i]}(\mf{u}) = w_i$ for every $i$. We proceed in a topological order of $\mc{G}$, proving the equality for the original counterfactual for every occurrence of the current underlying variable in $\mf{W}_\star$. If the variable has no observed parents, both interventions evaluate the same structural function at $\mf{u}$, which gives the induction base. For a variable with parents, each intervened parent takes its specified value by effectiveness. For each non-intervened parent $T \in \Pa(W_i)_{\mc{G}}$, the normalized counterfactual $\lVert T_{\mf{t}_i} \rVert_{\mc{P}}$ belongs to $\mf{W}_\star$ and concerns an earlier variable. The induction hypothesis gives its response value, and minimization identifies that value with $T_{\mf{t}_i}(\mf{u})$. By \Cref{eq: past parent assignment}, it is the value prescribed by $\mf{p}_i$. Thus all parents in $\mc{G}$ take the same values under the two evaluations, giving $W_{i[\mf{t}_i]}(\mf{u}) = W_{i[\mf{p}_i]}(\mf{u}) = w_i$.
    
    We have proved both implications at each exogenous realization $\mf{u}$. The two conjunctions therefore describe the same event, and integrating its indicator with respect to $P(\mf{u})$ proves \Cref{eq: past result}.
\end{proof}

\subsection{Proof of Lemma~\ref{lem:zero-parent-assignment}}
\begin{proof}[Proof of \Cref{lem:zero-parent-assignment}]
    We construct one MAG in $[\mc{Q}]$ that works simultaneously for every repeated underlying variable $W \in \mf{R}$. By \Cref{lem: wang2023 thm 1 and 2}, the terminal PMG $\mc{Q}$ has chordal buckets. We replace every partially directed edge by a directed edge and orient each remaining bucket into a DAG without unshielded colliders. By \Cref{lem: wang2023 lem 16.1}, the resulting graph is a MAG $\mc{M}^\ast \in [\mc{Q}]$.

    We fix $W \in \mf{R}$. By the terminal condition of {\zero}, no circle mark remains at $W$. An edge making $X$ a possible parent of $W$ must consequently have an arrowhead at $W$ and either a tail or a circle at $X$: it is $X \to W$ or $X \cdedge W$. Both become $X \to W$ in the chosen MAG. Conversely, if $X$ is not a possible parent of $W$ in $\mc{Q}$, either the two vertices are non-adjacent or an already fixed endpoint mark prevents $X \to W$. The MAG preserves these adjacencies and fixed marks. Hence, simultaneously for all $W \in \mf{R}$, $\Pa(W)_{\mc{M}^\ast} = \Poss\Pa(W)_{\mc{Q}}$.
    
    We now take $i \neq j$ with $W_i = W_j$. This common underlying variable belongs to $\mf{R}$, so its parent set in $\mc{M}^\ast$ equals the possible parent set used in the hypothesis. Restricting $\mf{p}_i$ and $\mf{p}_j$ to either set therefore makes the same comparison. The MAG $\mc{M}^\ast$ preserves all such distinctions simultaneously. In particular, $\Pa(W)_{\mc{M}^\ast}=\Poss\Pa(W)_{\mc{Q}}$ for every $W\in\mf{R}$.
\end{proof}

\subsection{Proof of Proposition~\ref{prop: zero}}
\begin{proof}[Proof of \Cref{prop: zero}]
    We work with the non-empty normalized input required by {\zero} (\Cref{alg:zero}). Effectiveness, minimization, and the resolution of immediate contradictory or empty queries take place before this call. We use the normalized possible ancestor collection $\mf{W}_\star$ and the PAST intervention assignments $\mf{p}_i$; the queried response values are fixed and all other response values are represented by summation indices. 

    \textbf{Forced equalities and deterministic functions.~}
    We first analyze the equality closure for arbitrary sets $\mf{A}_W \subseteq \Poss\Pa(W)_{\mc{P}}$. For each underlying variable, we represent every distinct specified value, including those used as intervention values, by one fixed symbol, and every free summation index by a separate symbol. We initially group only occurrences of the same symbol. We merge the groups containing two response values when their underlying variables agree and their intervention assignments, restricted to $\mf{A}_W$, agree after the current substitutions. We then substitute the common representative wherever either value occurs, including in other intervention assignments. If a group contains distinct specified values, we reject the closure. We otherwise retain all counterfactual requirements, because equal response values can still occur under different restricted intervention assignments.

    We show that this closure terminates without a conflict exactly when deterministic functions can satisfy all the restricted requirements on some allowed finite domains. We write $\mf{w}^\ast$ for an assignment extending the queried values and $\mf{p}_i^\ast$ for $\mf{p}_i$ after replacing every summation index by its value in $\mf{w}^\ast$. We first suppose that functions $\zeta_W: \Omega_{\mf{A}_W} \to \Omega_W$ satisfy:
    \begin{align*}
        \zeta_{W_i}(\mf{p}_i^\ast \cap \mf{A}_{W_i}) = w_i^\ast,
        \qquad i=1,\cdots,m.
    \end{align*}
    We prove by induction over the closure updates that every forced equality holds under this assignment. Initially, each group contains only occurrences of one symbol, so its values agree. If this property holds before an update, agreement of the restricted intervention assignments after substitution implies agreement of their numerical values. The same deterministic function must then return the same response value:
    \begin{align*}
        w_i^\ast
        = \zeta_W(\mf{p}_i^\ast \cap \mf{A}_W)
        = \zeta_W(\mf{p}_j^\ast \cap \mf{A}_W)
        = w_j^\ast
    \end{align*}
    whenever $W_i = W_j = W$ triggers a merge. The enlarged group therefore still contains only equal numerical values. In particular, it cannot contain distinct specified values, so a satisfying assignment prevents rejection at every update.

    Conversely, we suppose that the closure terminates without a conflict and construct values and functions satisfying its requirements. We assign each group containing a specified value that value. For every other group, we choose a distinct fresh value of its underlying variable, different from all specified values of that variable. Since there are finitely many groups, these choices define $\mf{w}^\ast$ and $\mf{p}_i^\ast$ on finite domains containing all specified values. Two symbols of the same variable now have equal numerical values exactly when they belong to the same final group. Thus, if two restricted intervention assignments have equal numerical values, they agree after the final substitutions. The closure would merge the groups containing their response values if those groups differed, so their response values must also agree. We can therefore define:
    \begin{align*}
        \zeta_W(\mf{p}_i^\ast \cap \mf{A}_W) := w_i^\ast
        \qquad\text{for~every~}i\text{~with~} W_i = W
    \end{align*}
    without prescribing different response values at the same argument of $\zeta_W$. We complete each function arbitrarily on the remaining assignments to $\mf{A}_W$. This construction uses the model class allowing finite observed domains containing the specified values: we may enlarge a domain to include the finitely many fresh values. We do not require these values to fit within a previously prescribed domain.

    \textbf{Termination.~}
    We first observe that each update that changes the equality groups merges two distinct groups of a finite collection of symbols. Thus the equality closure terminates. We also observe that each accepted local transformation resolves all remaining circle marks at its chosen vertex in $\mf{R}$, and orientation closure never restores a circle. The search therefore never branches at that vertex again. Each branch has at most $\lvert \mf{R} \rvert$ local transformations, with finitely many candidates at each step, so the entire search terminates. It returns {\False} when it reaches a terminal PMG without a conflict and returns {\True} only after exhausting all branches.

    \textbf{A positive query produces a branch without a conflict.~}
    We choose a positive summand in \Cref{eq: past result2} and fix an exogenous realization satisfying its PAST equalities. We follow the local transformations of the MAG $\mc{M}$ induced by the causal diagram $\mc{G}$ of this SCM. At each step $\mc{M}$ witnesses validity, and the orientation rules keep $\mc{M}$ in $[\mc{Q}]$ by the invariant property in \Cref{lem: wang2023 thm 1 and 2}. We thus obtain a terminal $\mc{Q}$ with $\mc{M}\in[\mc{Q}]$. Every directed edge in $\mc{G}$ remains directed in $\mc{M}$ by adjacency and ancestry, so $\Pa(W)_{\mc{G}}\subseteq\Pa(W)_{\mc{M}}\subseteq\Poss\Pa(W)_{\mc{Q}}$. We extend the deterministic functions at this realization to $\mf{A}_W = \Poss\Pa(W)_{\mc{Q}}$ by ignoring the additional arguments. They still satisfy all the equalities, so the closure cannot produce a conflict. Thus {\zero} returns {\False}.

    \textbf{A branch without a conflict gives a positive compatible SCM.~}
    We now take a terminal $\mc{Q}$ without a conflict. The closure argument gives an assignment $\mf{w}^\ast$ extending $\mf{y}$ and functions $\zeta_W$ on $\mf{A}_W= \Poss\Pa(W)_{\mc{Q}}$. We take the directed and bidirected edges of the MAG $\mc{M}^\ast$ in the proof of \Cref{lem:zero-parent-assignment} as our causal diagram $\mc{G}^\ast$. We use an independent latent common parent for each bidirected edge, so the induced MAG is $\mc{M}^\ast\in[\mc{P}]$.

    For $W\in\mf{R}$, we have $\Pa(W)_{\mc{G}^\ast}=\mf{A}_W$, so we keep $\zeta_W$. For a variable occurring only once, we use the constant function with its assigned value, and for every variable outside $\mf{V}(\mf{W}_\star)$ we choose an arbitrary function. We thus have, for every $i=1,\cdots, m$:
    \begin{align*}
        \zeta_{W_i}(\mf{p}_i^\ast \cap \Pa(W_i)_{\mc{G}^\ast}) = w_i^\ast.
    \end{align*}
    To construct $\mc{S}^\ast$, we independently sample a function $\eta_W$ for each $W$, choosing its value at each parent assignment independently and uniformly from $\Omega_W$. We retain all arguments of $\mc{G}^\ast$ and allow the functions to ignore the latent common parents, which are independent of the private functions. In topological order, the preceding variables determine the parent assignment of $W$ independently of $\eta_W$. Hence:
    \begin{align*}
        P^{\mc{S}^\ast}(\mf{v})=\prod_{W\in\mf{V}}\frac{1}{\lvert\Omega_W\rvert}>0.
    \end{align*}
    Since the domains are finite, we select all the constructed functions simultaneously with positive probability. On that event the PAST equalities hold, so we have:
    \begin{align*}
        P^{\mc{S}^\ast}(\mf{y}_\star)
        \geq P^{\mc{S}^\ast}(\mf{W}_\star=\mf{w}^\ast)
        \geq P\big(\bigcap_{W\in\mf{V}}\{\eta_W=\zeta_W\}\big)>0.
    \end{align*}
    Together with the preceding direction and termination, we conclude that {\zero} returns {\True} exactly when every compatible SCM assigns probability zero to the query.
\end{proof}

\subsection{Proof of Proposition~\ref{prop: merging}}
\begin{proof}[Proof of \Cref{prop: merging}]

\textbf{Refinement reaches the coarsest stable partition.}
We first establish termination and the meaning of the final partition. Every non-terminal refinement splits at least one block of the $m$ indexed equalities, so \Cref{eq: merging refinement} stabilizes after at most $m$ rounds. We call a partition $\Pi$ stable if $\Pi_i=\Pi_j$ implies both $W_i=W_j$ and $\mf{p}_i^\Pi=\mf{p}_j^\Pi$.

If $\Pi'$ refines $\Pi$, every pair of response values identified within a block of $\Pi'$ is also identified within a block of $\Pi$. The same holds for equalities obtained by transitivity. Hence, for $W_i=W_j$,
\begin{align*}
    \mf{p}_i^{\Pi'}=\mf{p}_j^{\Pi'}
    \quad\Longrightarrow\quad
    \mf{p}_i^\Pi=\mf{p}_j^\Pi.
\end{align*}
We now take any stable partition $\Pi'$. It refines $\Pi^0$ because all equalities in a block have the same underlying variable. If $\Pi'$ refines $\Pi^k$ and $\Pi'_i=\Pi'_j$, stability gives $\mf{p}_i^{\Pi'}=\mf{p}_j^{\Pi'}$, so $\mf{p}_i^{\Pi^k}=\mf{p}_j^{\Pi^k}$. By \Cref{eq: merging refinement}, $\Pi_i^{k+1}=\Pi_j^{k+1}$. Thus $\Pi'$ refines every $\Pi^k$, including $\Pi^\ast$. Since $\Pi^\ast$ is itself stable, it is the unique coarsest stable partition.

\textbf{The response values in each final block must agree.}
We now fix a compatible SCM with causal diagram $\mc{G}$, an exogenous realization $\mf{u}$, and an assignment satisfying all original PAST equalities. At fixed $\mf{u}$, we write $\zeta_W$ for the deterministic structural function of $W$ on $\Pa(W)_{\mc{G}}$, and proceed in a topological order of $\mc{G}$.

We take $i,j$ with $\Pi_i^\ast=\Pi_j^\ast$. By stability, $\mf{p}_i^{\Pi^\ast}=\mf{p}_j^{\Pi^\ast}$. For each actual parent $X\in\Pa(W_i)_{\mc{G}}$, the original intervention values at $X$ are either identical or linked by equalities between response values within final blocks for $X$. Since $X$ precedes $W_i$, the induction hypothesis gives equality at every step of this chain. Thus the original assignments agree on all actual parents, and we obtain:
\begin{align*}
    w_i
    = \zeta_{W_i}(\mf{p}_i\cap\Pa(W_i)_{\mc{G}})
    = \zeta_{W_i}(\mf{p}_j\cap\Pa(W_i)_{\mc{G}})
    = w_j.
\end{align*}
If $W_i$ has no parents in $\mc{G}$, the two evaluations use the same empty parent assignment, which gives the induction base. We have therefore proved equality of the response values within every final block. If a final block contains distinct queried response values, no assignment can satisfy the original conjunction. Returning zero in line~9 is therefore valid in every compatible SCM. 

\textbf{Eliminating forced indices preserves the ancestral sum.}
We now suppose that no final block contains distinct queried response values. For each $i \in \mc{I}$ chosen in line~10 and each $j \in \Pi^\ast_i$, the preceding argument forces $w_j=w_i$. If the block contains a queried value, $w_i$ is that value. Otherwise, $w_i$ is the single summation index we retain for the block.

We fix an assignment to $\mf{b}$ and extend it by \Cref{eq: merging representatives}. Each original summation index is the response value of exactly one indexed counterfactual, so this extension is unique. Distinct blocks can be linked only by a shared queried value, which we retain in both. Thus these substitutions realize all the equalities used to form $\mf{p}_i^{\Pi^\ast}$.

Whenever $\Pi_i^\ast=\Pi_j^\ast$, the substituted intervention assignments agree by stability and the response values agree by construction. We can therefore drop the duplicate equalities and keep just the equality indexed by $i \in \mc{I}$. Any other extension violates a forced equality and contributes zero. With the tuple in \Cref{eq: merging retained equalities}, we obtain, at each $\mf{u}$:
\begin{align*}
    \sum_{\mf{w} \setminus \mf{Y}_\star}
    \indicate\left\{
        \bigwedge_{i=1}^m
        W_{i[\mf{p}_i]}(\mf{u})=w_i
    \right\}
    =
    \sum_{\mf{b}}
    \indicate\{\mf{T}_\star(\mf{u})=\mf{t}\}.
\end{align*}
We integrate both sides with respect to the exogenous distribution. By PAST, the sum on the left recovers the original query, so:
\begin{align*}
    P(\mf{y}_\star)
    = \sum_{\mf{b}}P(\mf{T}_\star=\mf{t}).
\end{align*}
The unique extension introduces no factor for the domain sizes. Before we assign values to $\mf{b}$, distinct blocks for the same variable have different intervention assignments after substitution, even if they share a queried response value. Indeed, they differed at the round that separated the blocks, and the implication above shows that further refinement preserves this difference. Hence the counterfactuals retained in $\mf{T}_\star$ are pairwise distinct. 
\end{proof}

\subsection{Proof of Proposition~\ref{prop: necessary conditions after tool processing}}
\begin{proof}[Proof of \Cref{prop: necessary conditions after tool processing}]
    We consider the expression $P(\mf{y}_\star) = \sum_{\mf{b}} Q[\mf{T}_\star](\mf{t})$ produced by tools \ding{182}--\ding{186} when the query reaches the identification stage, and let $\mf{T} = \mf{V}(\mf{T}_\star)$. We index the retained counterfactuals as $\mf{T}_\star = \{T_{i[\mf{p}_i]}\}_{i=1}^{\lvert\mf{T}_\star\rvert}$. At this point, distinct counterfactuals may have the same underlying variable $T_i = T_j$ and different intervention assignments $\mf{p}_i,\mf{p}_j$. We retain the summation indices $\mf{b}$ in $\mf{t}$ and in these intervention assignments.

    We first show that the query has positive probability in some compatible SCM. If two counterfactuals in $\mf{W}_\star$ have the same underlying variable, {\zero} returned {\False}, and we apply \Cref{prop: zero}. Otherwise no underlying variable repeats. We take the causal diagram obtained from a MAG of the form in \Cref{lem: lem 6 in jaber2022} by replacing each bidirected edge with an independent latent common parent, and sample the functions as in the proof of \Cref{prop: zero}; with positive probability each queried variable's function is constant at its queried value, and the observational distribution is strictly positive. 

    \textbf{First condition.} If $\lvert\mf{T}_\star\rvert > \lvert\mf{T}\rvert$, \Cref{lem: failures after tool processing}~(1) gives non-identifiability of $P(\mf{y}_\star)$.

    \textbf{Second condition.} We assume $\lvert\mf{T}_\star\rvert=\lvert\mf{T}\rvert$. If $\mf{T}$ cuts a bucket, $\Identify(\mf{T},\mf{V},P(\mf{V}))$ returns {\FAIL} at the bucket check in \Cref{alg:identify}. We apply \Cref{lem: failures after tool processing}~(2) to obtain non-identifiability. 
\end{proof}

\subsection{Proof of Theorem~\ref{thm: identification of a counterfactual factor}}
\begin{proof}[Proof of \Cref{thm: identification of a counterfactual factor}]
    We retain one original parent-fixed counterfactual per vertex of $\mf{T}$ throughout this proof, with $\mf{T}_\star = \{T_{i[\mf{p}_i]}\}_{i = 1}^{\lvert \mf{T} \rvert}$ and all intervention assignments and response values fixed. When $V = T_i$, we also write $V_{\mf{p}_V}$ for this counterfactual, with $\mf{p}_V = \mf{p}_i$. For any $\mf{A} \subseteq \mf{T}$, we retain $\mf{A}_\star = \{T_{i[\mf{p}_i]} \in \mf{T}_\star : T_i \in \mf{A} \}$ and its assignment $\mf{t} \cap \mf{A}_\star$. Restricting the counterfactuals never changes the intervention assignments of a retained counterfactual. We first establish the graphical properties needed for the assignment checks. 
    \begin{lemma}\label{lem: bucket visibility and pc paths}
        Let $\mc{P}$ be a PAG. Visibility is evaluated in the full PAG, including when paths are restricted to induced subgraphs. The following hold: 
        \begin{itemize}
            \item[1.] If $X,V$ belong to one bucket, $Z$ belongs to another bucket, and $X,V \in \Poss\Pa(Z)_\mc{P}$, then visibility of $X \to Z$ implies visibility of $V \to Z$.

            \item[2.] If $X \notin \mf{B}$ is a possible parent of some vertex of a bucket $\mf{B}$, then, for every $B,B' \in \mf{B}$, $X \to B$ is visible if and only if $X \to B'$ is visible. 

            \item[3.] Let $\mf{T}$ be any union of buckets, ordered as $\mf{B}_1 \prec \cdots \prec \mf{B}_k$ so that every edge between different buckets has an arrowhead at its endpoint in the later bucket, fix $i\in\{1,\cdots,k\}$, and let $\mf{H}^{\leq i} = \bigcup_{j \leq i} \mf{B}_j$. Suppose $X \cedge V$ lies in a bucket $\mf{B}_j$ with $j<i$. If a compatible causal diagram $\mc{G}$ contains $X \to V$ and some $\mf{C} \in \cc_{\mc{G}[\mf{H}^{\leq i}]}$ with $V \in \mf{C}$ and $\mf{C} \cap \mf{B}_i \neq \varnothing$, then $X \in \pc(\mf{B}_i)_{\mc{P}[\mf{H}^{\leq i}]}$. 

            \item[4.] Let $\mf{H}^{\leq i}$ be the prefix defined in condition~3, and let $\mf{J}_i = \pc(\mf{B}_i)_{\mc{P}[\mf{H}^{\leq i}]}$. Any $A,B \in \mf{J}_i$ belonging to different buckets are pc-related in $\mc{P}[\mf{H}^{\leq i}]$. 

            \item[5.] If $A,B$ in different buckets are pc-related inside a union of whole buckets, they are joined there by a collider path in $\mc{P}$ with no visible edge that meets each original bucket at most once. 

            \item[6.] Consider a MAG $\mc{M} \in [\mc{P}]$ as in \Cref{lem: lem 6 in jaber2022}, with $V$ a source of its bucket. Then $\Poss\De(V)_{\mc{P} \setminus \mf{X}} \subseteq \De(V)_{\mc{M} \setminus \mf{X}}$ for every $\mf{X} \subseteq  \mf{V} \setminus \{V\}$. 
        \end{itemize}
    \end{lemma}
    \begin{proof}[Proof of \Cref{lem: bucket visibility and pc paths}]
    \textbf{First condition.}
    We let $X,V$ belong to the same bucket and let $Z$ belong to a different bucket. We suppose that $X,V \in \Poss\Pa(Z)_{\mc P}$ and that $X \to Z$ is visible in $\mc P$. By \Cref{lem: visible}, we choose a collider path into $X$ whose first vertex is non-adjacent to $Z$ and whose non-endpoint vertices are parents of $Z$. 

    We first suppose that $V$ occurs internally on this path. The visibility criterion then requires $V \to Z$ in $\mc{P}$, and the segment ending at $V$ satisfies the same criterion for $V \to Z$. The first vertex cannot be $V$, because $V$ is adjacent to $Z$. It remains to consider the case in which $V$ is not on this path.

    We replace the final vertex $X$ by $V$. The vertex immediately before $X$ lies outside their bucket: an edge within that bucket would have circles at both ends by \Cref{lem: lem 14 in jaber2018}, whereas the chosen path has an arrowhead at $X$. The same lemma supplies an arrowhead at $V$ on the replacement edge. If the chosen path has more than one edge, its last internal vertex is a collider, so the last edge is bidirected; \Cref{lem: lem 14 in jaber2018} preserves both arrowheads when replacing $X$ by $V$. We therefore retain every internal collider, every required parent edge into $Z$, and the first vertex's non-adjacency to $Z$.

    We now suppose, for contradiction, that the edge between $V$ and $Z$ is invisible in $\mc{P}$, including the possibility $V \cdedge Z$. We choose the MAG $\mc{M} \in [\mc{P}]$ of \Cref{lem: lem 6 in jaber2022} that introduces no new arrowhead at $V$. By \Cref{lem: lem 7 in jaber2022}, this edge becomes an invisible $V \to Z$ in $\mc{M}$. However, $\mc{M}$ preserves the marks and parent edges of the path obtained by replacing $X$ with $V$, and its skeleton preserves the required non-adjacency. By \Cref{lem: visible}, this path makes $V \to Z$ visible in $\mc M$. This contradiction proves the first condition.

    \textbf{Second condition.}
    We let $\mf{B}$ be a bucket and let $X$ lie outside it. We suppose that $X$ is a possible parent of one vertex in $\mf{B}$. By \Cref{lem: lem 14 in jaber2018}, it is a possible parent of every vertex in $\mf{B}$. We fix $B,B' \in \mf{B}$ and prove that visibility of $X \to B'$ implies visibility of $X \to B$.

    By \Cref{lem: visible}, we choose a collider path $C, \cdots , X$ in $\mc{P}$ into $X$ whose first vertex $C$ is non-adjacent to $B'$ and whose non-endpoint vertices are parents of $B'$. For each non-endpoint vertex, \Cref{lem: lem 14 in jaber2018} gives an edge to $B$ with no arrowhead at that vertex and an arrowhead at $B$. The same conclusion holds for $X$. The MAG of \Cref{lem: lem 6 in jaber2022} makes all these edges directed into $B$.

    We must also verify that $C$ is non-adjacent to $B$. We let $D$ be the first vertex after $C$ on this path. Then $C \adedge D$ and $D \to B'$; if the path has one edge, $D = X$. We first rule out $C \in \mf{B}$. Under that assumption, $D \to B'$ and \Cref{lem: lem 14 in jaber2018} give $D \adedge C$. Together with $C \adedge D$, this makes $C \bedge D$. Applying the same lemma to $C,B' \in \mf{B}$ then gives $D \bedge B'$, contradicting $D \to B'$.

    We next suppose that $C$ is adjacent to $B$. An arrowhead at $B$ would imply $C \adedge B'$ by \Cref{lem: lem 14 in jaber2018}, contradicting the choice of $C$. A circle edge would put $C$ in $\mf{B}$, which we have just excluded. The remaining edge is therefore $B \adedge C$, with no arrowhead at $B$. In the MAG described above, it becomes $B \to C$, and we also retain $D \to B$ and the arrowhead at $D$ on the edge between $C$ and $D$. If that last edge is $C \to D$, we obtain the directed cycle $D \to B \to C\to D$; if it is $C \bedge D$, we obtain an almost directed cycle. Both are forbidden in a MAG. Thus $C$ is non-adjacent to $B$. 

    We finally suppose that the edge between $X$ and $B$ is invisible in $\mc P$. We choose the MAG that introduces no new arrowhead at $X$. By \Cref{lem: lem 7 in jaber2022}, $X \to B$ remains invisible in this MAG. The collider path $C, \cdots , X$ is nevertheless preserved: all its non-endpoint vertices are now parents of $B$, and $C$ remains non-adjacent to $B$ because the skeleton is unchanged. The visibility criterion therefore makes $X\to B$ visible, a contradiction. We repeat the argument with $B'$ as the first vertex and $B$ as the second to prove the reverse implication. 

    \textbf{Third condition.}
    We use the ordered buckets in the statement and write $\mf{H}^{\leq i} = \bigcup_{j=1}^i\mf{B}_j$, with $\mf{H}^{\leq 0} = \varnothing$. We fix the compatible causal diagram $\mc{G}$ from the hypothesis. Its induced graph on $\mf{H}^{\leq i}$ contains a component $\mf{C} \in \cc_{\mc{G}[\mf{H}^{\leq i}]}$ with $V \in \mf{C}$ and $\mf{C} \cap \mf{B}_i \neq \varnothing$, and $\mc{G}$ contains $X \to V$. We will construct a collider path from $X$ to $\mf{B}_i$ in $\mc{P}[\mf{H}^{\leq i}]$ containing no visible edge.

    We choose $R \in \mf{C} \cap \mf{B}_i$ and a bidirected path from $V$ to $R$ in $\mc{G}[\mf{H}^{\leq i}]$. We let $\mc{M} \in [\mc{P}]$ be the MAG induced by $\mc{G}$. By \Cref{lem:lem 6-7 in jaber2018}, the bidirected path supplies a collider path in $\mc{M}$ with no visible edge, using only vertices of the original path. Among paths using only these vertices, we choose a shortest such path and stop when it first reaches $\mf{B}_i$. The proof of Lemma~7 in \citet{jaber:etal18-id-markov-eq} shows that this same path is a collider path in $\mc{P}$ with no visible edge. If $X$ occurs on this path, the segment from $X$ to $\mf{B}_i$ already proves the claim. Otherwise, we write its first two vertices as $V,Z$; replacing $V$ by $X$ will not repeat a vertex. 

    We first determine the mark at $Z$ on the edge between $V$ and $Z$. If $Z$ is internal to the path, both adjacent path edges have arrowheads at $Z$ in $\mc{P}$. If $Z$ is its final vertex, then $Z \in \mf{B}_i$ and $V$ lies in an earlier bucket, so the bucket order again requires an arrowhead at $Z$. In either case, $Z$ lies outside the bucket of $X,V$, since an edge within that bucket would be a circle edge.

    If the first edge also has an arrowhead at $V$, it is $V \bedge Z$. Since $X, V$ belong to the same bucket, \Cref{lem: lem 14 in jaber2018} gives $X \bedge Z$. Replacing $V$ by $X$ preserves the remaining colliders and introduces no visible edge, so the resulting path proves the claim. We may therefore restrict attention to the case $V \adedge Z$ with no arrowhead at $V$.

    We first suppose that $X$ is adjacent to $Z$ in $\mc{P}$. An arrowhead at $X$ would, by \Cref{lem: lem 14 in jaber2018}, give an arrowhead at $V$ on the edge between $V$ and $Z$, contrary to the case under consideration. The circle edge $X \cedge Z$ would place $Z$ in the bucket of $X, V$, which we have also excluded. Hence the edge has an arrowhead at $Z$ and no arrowhead at $X$. If it were visible, condition~1 would make the edge between $V$ and $Z$ visible as well, contradicting the choice of the path. We can therefore replace the first edge by the invisible edge $X \adedge Z$ and obtain the required path from $X$.

    We finally suppose that $X$ and $Z$ are non-adjacent in $\mc{P}$. They are also non-adjacent in $\mc{M}$, since the two graphs have the same skeleton. Moreover, the directed edge $X \to V$ in $\mc{G}$ remains directed in its induced MAG $\mc{M}$. The first path edge has an arrowhead at $Z$, so its two possible orientations in $\mc{M}$ are $V \to Z$ and $V \bedge Z$. 

    If it is $V \to Z$, then $X\to V$ together with the non-adjacency of $X$ and $Z$ satisfies the visibility criterion for $V \to Z$ in $\mc{M}$. This contradicts the requirement that every edge of the selected MAG path be invisible. If it is $V \bedge Z$, then $X \to V \bedge Z$ is an unshielded collider in $\mc{M}$. By \Cref{lem: MEC}, every MAG represented by $\mc P$ has this collider, so the edge between $X$ and $V$ must have an arrowhead at $V$ in $\mc{P}$. This contradicts the hypothesized circle edge $X \cedge V$. Both orientations are impossible, so the non-adjacent case cannot occur. This completes the proof of the third condition. 

    \textbf{Fourth condition.} 
    We let $\mf{J}_i = \pc(\mf{B}_i)_{\mc{P}[\mf{H}^{\leq i}]}$, with visibility inherited from $\mc{P}$. We fix $A,B \in \mf{J}_i$ in different buckets. By the definition of $\mf{J}_i$, each vertex outside $\mf{B}_i$ has a collider path to that bucket containing no visible edge. We stop each path when it first reaches $\mf{B}_i$.

    We first show that the endpoint of such a path in $\mf{B}_i$ can be replaced by any chosen $R \in \mf{B}_i$. The final edge has an arrowhead at its endpoint in $\mf{B}_i$, because its other endpoint lies in an earlier bucket. If the path has at least two edges, the other endpoint of its final edge is a collider, so this edge is bidirected. By \Cref{lem: lem 14 in jaber2018}, replacing its endpoint in $\mf{B}_i$ by $R$ preserves both arrowheads. The same argument applies to a single-edge bidirected path. For a single-edge path with no arrowhead at the outside endpoint, condition~2 preserves invisibility after the replacement. No internal path vertex lies in $\mf{B}_i$, so the replacement introduces no repeated vertex. 

    If one of $A,B$ belongs to $\mf B_i$, we choose it as $R$ and obtain the required path directly. Otherwise, we replace the endpoints of both paths by the same $R$. Starting at $A$, we follow its path until it first meets the path from $B$, and then follow the latter path in reverse to $B$. Choosing the first meeting removes any repeated segment. If the meeting vertex is internal to the resulting path, it is either a collider on both original paths or the common endpoint $R$, where both incident edges have arrowheads. Every other internal vertex retains its two collider marks. All retained edges remain invisible, so the resulting path proves that $A$ and $B$ are pc-related in $\mc P[\mf H^{\leq i}]$.

    \textbf{Fifth condition.}
    We choose a shortest collider path from $A$ to $B$ in $\mc{P}$ containing no visible edge and lying in the given union of buckets. We suppose, for contradiction, that two of its vertices $V_i,V_j$, with $i<j$, belong to the same bucket. We will replace the segment between them by a shorter segment that preserves all required collider marks.

    We first suppose that $V_j$ is not the final endpoint. If $V_j \bedge V_{j+1}$, \Cref{lem: lem 14 in jaber2018} gives $V_i \bedge V_{j+1}$, because $V_i,V_j$ belong to the same bucket. We replace the segment from $V_i$ to $V_{j+1}$ by this edge. The only other case is that $V_{j+1}$ is the final endpoint and its edge has an arrowhead at $V_j$ but no arrowhead at $V_{j+1}$. Condition~2 then permits us to replace $V_j$ by $V_i$ while retaining invisibility. In both cases, the new edge has the arrowhead at $V_i$ required if $V_i$ is internal. All later path vertices and their collider marks are unchanged. The resulting shorter path contradicts the choice of the original path.

    If $V_j$ is the final endpoint, then $V_i$ cannot be the initial endpoint, because $A$ and $B$ belong to different buckets. We apply the same argument to the reversed path, replacing the segment from $V_{i-1}$ to $V_j$ by one edge. This again gives a shorter path with the same required properties. Hence the shortest path meets each bucket at most once. 

    \textbf{Sixth condition.}
    We fix the MAG $\mc{M}$ specified in the statement: $V$ is a source of its bucket, and each bucket is oriented acyclically without unshielded colliders, as in \Cref{lem: lem 6 in jaber2022}. We fix any $\mf{X} \subseteq \mf{V} \setminus \{V\}$ and any possibly directed path from $V$ in $\mc{P} \setminus \mf{X}$. We construct a directed path in $\mc{M} \setminus \mf{X}$ to the same endpoint, using the MAG already fixed before choosing $\mf{X}$.

    We first consider the portion of the path in the bucket containing $V$. A connected DAG without an unshielded collider has a unique source: a shortest path in the skeleton between two sources would contain an unshielded collider. Removing vertices preserves the absence of unshielded colliders. After deleting $\mf{X}$, the vertex $V$ remains a source of its connected component within this bucket and is therefore its unique source. Every vertex of a finite DAG is reachable from a source. Thus every vertex in this component, including the vertex where the chosen path leaves the bucket, is reachable from $V$ in $\mc{M} \setminus \mf{X}$.

    We then follow the buckets visited by the chosen possibly directed path, in their partial topological order. Whenever the path uses an edge $A \adedge B$ between different buckets, it has no arrowhead at $A$. By \Cref{lem: lem 14 in jaber2018}, $A$ is a possible parent of every vertex in the bucket containing $B$. The chosen MAG directs all these edges away from $A$. We can therefore proceed directly from $A$ to the non-intervened vertex where the path next leaves that bucket, or to its endpoint if the path ends there. Repeating this step produces a directed path to the same endpoint without visiting $\mf{X}$. Since we have not changed $\mc{M}$, the argument applies to every allowed $\mf{X}$ in the same MAG. 
    \end{proof}

    \textbf{Successful assignment checks identify each bucket ratio.} We now suppose that the c-factor $Q[\mf{T}]$ is identified and that both assignment checks succeed. We prove that the ratio associated with each bucket $\mf{B}_i$ equals the required contribution from its retained counterfactuals. The graphical properties just proved determine which additional counterfactuals must agree with the assignment $\mf{v}^i$. 

    We fix a compatible causal diagram $\mc{G}$ and an index $i \in \{1, \cdots ,k \}$. If $\mf{C} \in \cc_{\mc{G}[\mf{H}^{\leq i}]}$ meets $\mf{B}_i$, then \Cref{lem:prop1 in jaber2019} gives $\mf{C} \subseteq \mf{J}_i$. Hence, for every $T_j \in \mf{C}$, \Cref{eq: prefix assignment agreement} makes $\mf{v}^i$ agree with the response value assigned to $T_{j[\mf{p}_j]}$ and with the intervention values in $\mf{p}_j$ for all $V \in \Poss\Pa(T_j)_{\mc{P}} \setminus \Bu(T_j)_{\mc{P}}$.

    We also check parents in the same bucket as their children. If such a parent lies in $\mf{B}_i$, then it belongs to $\mf{J}_i$ by definition. If it lies in an earlier bucket, we write its edge in $\mc{G}$ as $X \to V$, with $V \in \mf{C}$. The corresponding edge in $\mc{P}$ is $X \cedge V$, because its endpoints share a bucket. The component $\mf{C}$ meets $\mf{B}_i$, so \Cref{lem: bucket visibility and pc paths}~(3) places $X$ in $\mf{J}_i$. In either case, \Cref{eq: circle input agreement} equates the intervention value assigned to this parent with its retained response value, and \Cref{eq: prefix assignment agreement} assigns that same value in $\mf{v}^i$. We have therefore matched every response value and every actual parent intervention in the \ctf-factor $Q[\mf{C}_\star](\mf{t} \cap \mf{C}_\star)$. 

    We write $\mf{H}_\star^{\leq i} := \{V_{\mf{s}} \in \mf{T}_\star : V \in \mf{H}^{\leq i}\}$, preserving every original intervention assignment. We use $Q[\varnothing] = 1$ for both c-factors and \ctf-factors. We apply \Cref{lem: lem b.7 in raghavan2026} to each $\mf{C} \in \cc_{\mc{G}[\mf{H}^{\leq i}]}$ meeting $\mf{B}_i$. The assignment agreement established above also holds after restricting the retained counterfactuals to $\mf{C} \setminus \mf{B}_i$. Hence:
    \begin{align*}
        Q[\mf{C}_\star](\mf{t} \cap \mf{C}_\star)
        &=
        Q[\mf{C}](\mf{v}^i),\\
        Q[(\mf{C} \setminus \mf{B}_i)_\star]
        (\mf{t}\cap(\mf{C} \setminus \mf{B}_i)_\star)
        &=
        Q[\mf{C} \setminus \mf{B}_i](\mf{v}^i).
    \end{align*}
    We first justify division by these c-factors. We fix an exogenous realization with factual observed assignment $\mf{v}$. Under $do(\mf{v} \setminus \mf{A})$, each intervened variable is fixed at its factual value, while all other structural equations remain unchanged. Thus, $\mf{v}$ still satisfies every equation and, because the model is recursive, remains the unique solution. The factual event is therefore contained in the corresponding interventional event. Positivity of the observational distribution gives:
    \begin{align*}
        Q[\mf{A}](\mf{v}) \geq P(\mf{v}) > 0,
        \qquad \mf{A}\subseteq\mf{V}.
    \end{align*}
    In particular, the counterfactual denominator associated with each component meeting $\mf{B}_i$ equals the strictly positive factor $Q[\mf{C}\setminus\mf{B}_i](\mf{v}^i)$.

    We next express the ratio $\frac{Q[\mf{H}^{\leq i}](\mf{v}^i)}{Q[\mf{H}^{\leq i-1}](\mf{v}^i)}$ using these c-factors. Both $\mf{H}^{\leq i}$ and $\mf{H}^{\leq i-1}$ are ancestral in $\mc{G}[\mf{T}]$, so \Cref{lem: lemma 3 in tian} identifies their marginals from $Q[\mf{T}]$ with the corresponding c-factors. Deleting $\mf{B}_i$ may split a c-component of $\mc{G}[\mf{H}^{\leq i}]$, but cannot join distinct c-components. We therefore apply \Cref{lem: lemma 2 in tian} to both prefixes and group the denominator factors by their original component:
    \begin{align*}
    \frac{Q[\mf{H}^{\leq i}](\mf{v}^i)}
         {Q[\mf{H}^{\leq i-1}](\mf{v}^i)}
    &=
    \frac{
        \displaystyle
        \prod_{\mf{C}\in\cc_{\mc{G}[\mf{H}^{\leq i}]}}
        Q[\mf{C}](\mf{v}^i)
    }{
        \displaystyle
        \prod_{\mf{C}\in\cc_{\mc{G}[\mf{H}^{\leq i}]}}
        Q[\mf{C}\setminus\mf{B}_i](\mf{v}^i)
    }\\
    &=
    \prod_{\substack{
        \mf{C}\in\cc_{\mc{G}[\mf{H}^{\leq i}]}\\
        \mf{C}\cap\mf{B}_i\neq\varnothing
    }}
    \frac{Q[\mf{C}](\mf{v}^i)}
         {Q[\mf{C}\setminus\mf{B}_i](\mf{v}^i)}\\
    &=
    \prod_{\substack{
        \mf{C}\in\cc_{\mc{G}[\mf{H}^{\leq i}]}\\
        \mf{C}\cap\mf{B}_i\neq\varnothing
    }}
    \frac{
        Q[\mf{C}_\star](\mf{t}\cap\mf{C}_\star)
    }{
        Q[(\mf{C}\setminus\mf{B}_i)_\star]
        (\mf{t}\cap(\mf{C}\setminus\mf{B}_i)_\star)
    }.
    \end{align*}
    The second equality cancels the factors for components disjoint from $\mf{B}_i$, since $\mf{C} \setminus \mf{B}_i = \mf{C}$. The third equality uses the two component identities established above.

    We now factor $Q[\mf{H}_\star^{\leq i}] (\mf{t}\cap\mf{H}_\star^{\leq i})$ and $Q[\mf{H}_\star^{\leq i-1}] (\mf{t}\cap\mf{H}_\star^{\leq i-1})$ into their component \ctf-factors. By \Cref{lem: thm 2 in correa2021} and the same grouping of components after deleting $\mf{B}_i$, we have:
    \begin{align*}
        Q[\mf{H}_\star^{\leq i}]
        (\mf{t}\cap\mf{H}_\star^{\leq i})
        &=
        \prod_{\mf{C}\in\cc_{\mc{G}[\mf{H}^{\leq i}]}}
        Q[\mf{C}_\star](\mf{t}\cap\mf{C}_\star),\\
        Q[\mf{H}_\star^{\leq i-1}]
        (\mf{t}\cap\mf{H}_\star^{\leq i-1})
        &=
        \prod_{\mf{C}\in\cc_{\mc{G}[\mf{H}^{\leq i}]}}
        Q[(\mf{C}\setminus\mf{B}_i)_\star]
        (\mf{t}\cap(\mf{C}\setminus\mf{B}_i)_\star).
    \end{align*}
    We multiply the second identity by the ratio $\frac{Q[\mf{H}^{\leq i}](\mf{v}^i)}{Q[\mf{H}^{\leq i-1}](\mf{v}^i)}$ derived above. For every component meeting $\mf{B}_i$, its strictly positive denominator cancels the corresponding factor in this product. For a component disjoint from $\mf{B}_i$, the factor is already $Q[\mf{C}_\star](\mf{t}\cap\mf{C}_\star)$ and remains unchanged. Consequently:
    \begin{align*}
        Q[\mf{H}_\star^{\leq i-1}]
        (\mf{t}\cap\mf{H}_\star^{\leq i-1})
        \frac{Q[\mf{H}^{\leq i}](\mf{v}^i)}
             {Q[\mf{H}^{\leq i-1}](\mf{v}^i)}
        &=
        \prod_{\mf{C}\in\cc_{\mc{G}[\mf{H}^{\leq i}]}}
        Q[\mf{C}_\star](\mf{t}\cap\mf{C}_\star)
        \\
        &=
        Q[\mf{H}_\star^{\leq i}]
        (\mf{t}\cap\mf{H}_\star^{\leq i}).
    \end{align*}
    We obtain this recurrence without assuming positivity of the counterfactual probability on $\mf{H}_\star^{\leq i-1}$. 
    
    We apply this recurrence successively, starting from $\mf{H}_\star^{\leq 0}=\varnothing$ and $Q[\varnothing] = 1$. For every $i=1,\cdots,k$, we obtain:
    \begin{align*}
        Q[\mf{H}_\star^{\leq i}]
        (\mf{t}\cap\mf{H}_\star^{\leq i})
        =
        \prod_{j=1}^{i}
        \frac{Q[\mf{H}^{\leq j}](\mf{v}^j)}
             {Q[\mf{H}^{\leq j-1}](\mf{v}^j)}.
    \end{align*}
    Finally, $\mf{H}_\star^{\leq k}=\mf{T}_\star$, so
    setting $i=k$ gives
    \Cref{eq: counterfactual factor identification}
    in every compatible SCM.

    \textbf{Necessity.} 
    In the next three lemmas, we fix the intervention assignments and response values of each \ctf-factor and the observed domains $\Omega_V$ with $\lvert \Omega_V \rvert \geq 2$ for every $V \in \mf{V}$. 

    \begin{lemma}\label{lem: positive witness for assignment conflicts}
        Let $Q[\mf{T}_\star](\mf{t})$ have one counterfactual $V_{\mf{p}_V}$ per $V \in \mf{T}$. Each condition gives two SCMs on the same causal diagram with equal, strictly positive observational distributions and different probabilities for $Q[\mf{T}_\star](\mf{t})$.
        \begin{itemize}
            \item[1.] In a fixed causal diagram $\mc{G}$, $\mc{G}$ contains $X \to V$, and $X,V$ lie in one c-component of $\mc{G}[\mf{T}]$, and $\mf{p}_V \cap \{X\} \neq \mf{t} \cap \{X_{\mf{p}_X}\}$. Both SCMs have causal diagram $\mc{G}$.

            \item[2.] A causal diagram $\mc{G}$ contains $Z \to A$, $Z \to B$ and a bidirected path from $A$ to $B$ in $\mc{G}[\mf{T}]$ avoiding $Z$, and $\mf{p}_A \cap \{Z\} \neq \mf{p}_B \cap \{Z\}$. Both SCMs have causal diagram $\mc{G}$.

            \item[3.] A bucket $\mf{B}$ of $\mc{P}$ is contained in $\mf{T}$. Either \Cref{eq: circle input agreement} fails on a circle edge in $\mf{B}$, or two counterfactuals with underlying variables in $\mf{B}$ assign different intervention values to a common possible parent outside $\mf{B}$. The causal diagram is compatible with $\mc{P}$. 

            \item[4.] The subgraph $\mc{P}[\mf{T}]$ contains a collider path $p$ with no visible edge and at most one vertex from each bucket of $\mc{P}$. Name its endpoints $A,B$ so that either $A \in \Poss\Pa(B)_{\mc{P}}$ and $\mf{p}_B \cap \{A\} \neq \mf{t} \cap \{A_{\mf{p}_A}\}$, or there exists $X \in \Poss\Pa(A)_{\mc{P}}\cap\Poss\Pa(B)_{\mc{P}}$ outside both endpoint buckets with $\mf{p}_A \cap \{X\} \neq \mf{p}_B\cap\{X\}$. We obtain a compatible causal diagram that retains every directed edge of a MAG $\mc{M} \in [\mc{P}]$ as in \Cref{lem: lem 6 in jaber2022} and adds at most one additional latent common parent at the endpoints of an invisible directed edge. 
        \end{itemize}
    \end{lemma}    
    \begin{proof}[Proof of \Cref{lem: positive witness for assignment conflicts}]
        In both SCMs, we retain every listed argument of the structural functions for the chosen causal diagram. 
        
        \textbf{First condition.}
        We write $x$ for the response value of $X$ and $a \neq x$ for its intervention value at $V$. We choose a bidirected path from $X$ to $V$ in $\mc{G}[\mf{T}]$, write $\mf{N}$ for its vertex set, and put $\mf{M} = \mf{N} \setminus \{X\}$. 

        We first use binary observed variables, taking $x$ and $a$ to be distinct bits. We assign an independent fair bit to each bidirected edge on the path. In $\mc{S}_1$, each variable on the path sums the bits on its incident path edges modulo two. We also add the parent value of $X$ and an independent $N \sim \Bern(\epsilon)$ to the equation for $V$, where $0 < \epsilon < \frac{1}{2}$. In $\mc{S}_2$, we keep the equation for $X$, remove its incident edge bit from the equations on $\mf{M}$, and omit the parent value of $X$ from the equation for $V$. We use the same distribution of $N$ and give every variable outside $\mf{N}$ independent private noise with the same positive distribution in both SCMs. 
        
        We add the equations for the variables in $\mf{M}$ modulo two. In $\mc{S}_1$, the bit on the first edge equals the factual value of $X$, and these two terms cancel. In $\mc{S}_2$, neither term occurs in the sum. The remaining edge bits appear twice and cancel, so the sum equals $N$ in both SCMs. Given a path assignment with that sum, we recover the first edge bit from $X$ and the remaining bits from the equations along the path. Thus each such assignment has conditional probability $\frac{1}{2^{\lvert \mf{N} \rvert - 1}}$ given $N$. We obtain the same joint observational distribution on $\mf{N}$ in both SCMs:
        \begin{align*}
            P(\mf{N} = \mf{n}) = \frac{1}{2^{\lvert \mf{N} \rvert - 1}} \cdot
            \begin{cases}
                1-\epsilon &\text{if~}\displaystyle\bigoplus_{Z\in\mf{M}} (\mf{n} \cap \{Z\}) = 0,\\
                \epsilon&\text{if~}\displaystyle\bigoplus_{Z\in\mf{M}} (\mf{n} \cap \{Z\}) = 1.
            \end{cases}
        \end{align*}
        Together with the independent variables outside $\mf{N}$, this gives equal, strictly positive observational distributions.
        
        We now require the retained counterfactual for $X$ to equal $x$ and evaluate the equation for $V$ with its parent $X$ fixed to $a$. The sum on $\mf{M}$ is $N \oplus x \oplus a$ in $\mc{S}_1$ and $N$ in $\mc{S}_2$. The two binary values of $X$ differ, so $x \oplus a = 1$. The edge bits give the same uniform multiplier as above, and the required value of $N$ differs between the SCMs. Thus $\epsilon$ and $1 -\epsilon$ give different probabilities for the joint counterfactual event along the path. All other retained counterfactuals contribute the same positive \ctf-factors, so the two SCMs give different probabilities for the \ctf-factor $Q[\mf{T}_\star](\mf{t})$.

        We extend the equations to the domains $\Omega_V$ by mapping each $\Omega_V$ onto $\{0,1\}$, with $x$ and $a$ mapped to different bits for $X$. Each structural equation maps its parent values to bits, evaluates the binary equation, and uses independent private noise to select a value that maps to the resulting bit. We give each such value positive probability with the same probabilities in both SCMs.

        We obtain each observational probability by multiplying its binary probability by the same positive selection probabilities in both SCMs. Since $\lvert \mf{T}_\star \rvert = \lvert\mf{T}\rvert$, we likewise multiply the binary difference for $Q[\mf{T}_\star](\mf{t})$ by one positive selection probability per variable. This preserves the difference at the specified values. 

        \textbf{Second condition.}
        We write $a \neq b$ for the intervention values of $Z$ at $A,B$ and first treat them as distinct bits. In $\mc{S}_1$, we assign independent fair bits to the bidirected edges on the path avoiding $Z$. Each path variable sums its incident bits modulo two, and one also adds $N \sim \Bern(\epsilon)$ as in condition~1. We give all variables outside the path, including $Z$, independent private noise with full support. In $\mc{S}_2$, we add the same binary function of $Z$ to both endpoint equations, choosing different function values at $a$ and $b$. 
        
        Both endpoints use the same factual value of $Z$, so the two additions cancel in the sum modulo two. Given $Z$ and $N$, each assignment with that sum determines the edge bits, which are independent and fair. The two SCMs therefore give the same conditional joint distribution along the path. Both values of $N$ have positive probability, and the variables outside the path have the same positive distribution in both SCMs. At the intervention values $a,b$, the function changes exactly one endpoint value and exchanges the weights $\epsilon$ and $1-\epsilon$. The other retained counterfactuals contribute the same positive \ctf-factors. We extend the equations to $\Omega_V$ as in condition~1, mapping $a,b$ to different bits for $Z$.

        \textbf{Third condition.}
        If \Cref{eq: circle input agreement} fails on a circle edge $X \cedge V$ for the intervention on $X$ at $V$, we choose $\mc{M} \in [\mc{P}]$ as in \Cref{lem: lem 6 in jaber2022}, with $X$ a source of its bucket. By \Cref{lem: lem 7 in jaber2022}, the edge becomes invisible $X \to V$. We add a latent common parent of $X,V$ as in \Cref{lem: lem 10 in jaber2022}. The resulting causal diagram contains $X \to V$ and $X\bedge V$, so we apply condition~1.

        If two counterfactuals assign different values to a common possible parent $Z \notin \mf{B}$, \Cref{lem: lem 14 in jaber2018} makes $Z$ a possible parent of every vertex of $\mf{B}$. Along a circle path connecting the two underlying variables, we choose an edge $A \cedge B$ with $\mf{p}_A \cap \{Z\} \neq \mf{p}_B \cap \{Z\}$. The MAG with $A$ a source of its bucket contains $Z\to A,Z\to B$ and invisible $A\to B$ by \Cref{lem: lem 6 in jaber2022,lem: lem 7 in jaber2022}. We add a latent common parent of $A,B$ as in \Cref{lem: lem 10 in jaber2022} and apply condition~2 to $A\bedge B$. 

        \textbf{Fourth condition.}
        Since $p$ meets each bucket at most once, we choose a MAG $\mc{M}$ with each path vertex a source of its bucket by \Cref{lem: lem 6 in jaber2022}. Every partially directed edge becomes directed toward its arrowhead. Edges between internal vertices of $p$ are bidirected in $\mc{P}$, and both endpoint edges remain invisible by \Cref{lem: lem 7 in jaber2022}.

        We first suppose that $p$ has at most one directed edge in $\mc{M}$. We retain all directed edges and use a latent common parent for each bidirected edge. If an endpoint edge is directed, we add a latent common parent of its two vertices by \Cref{lem: lem 10 in jaber2022}. This gives a bidirected path along $p$ in the causal diagram. For a disagreement between a parent's retained response value and its intervention value at the other endpoint, we apply condition~1. For a common parent outside $p$ with different intervention values, we apply condition~2. If that parent lies on $p$, one intervention value disagrees with its retained response value, so we apply condition~1 to the corresponding retained subpath.

        We now suppose that both endpoint edges are directed, so in $\mc{M}$ the path is $A \to R \bedge \cdots \bedge S \gets B$, allowing $R = S$. We first consider a common possible parent $X$ of $A,B$ outside both buckets. Let $a \neq b$ be its intervention values at $A$ and $B$. We first establish $X \to R$. If $X,R$ were non-adjacent, $X\to A$ would certify visibility of $A\to R$ by \Cref{lem: visible}, a contradiction. The path $X\to A\to R$ then excludes an arrowhead at $X$ on their edge, giving $X\to R$. We also exclude a shared original bucket for $X,R$: the edges through $A$ would force that bucket both to precede and to follow $A$'s bucket.

        We let $c$ be the intervention value assigned to $X$ at the retained counterfactual for $R$. If $c \neq a$, we add a latent common parent at the endpoints of the invisible edge $A\to R$. The resulting bidirected path $A\bedge R$ avoids $X$ and its endpoints assign different values to $X$, so condition~2 applies. 

        If $c=a$, then $c \neq b$. We instead add a latent common parent at the endpoints of the invisible edge $B\to S$. This makes the subpath from $R$ to $B$ bidirected, and its endpoints assign the different values $c,b$ to $X$. If $X$ is outside this subpath, condition~2 applies. If $X$ lies on it, at least one of $c,b$ differs from the retained response value of $X$, so condition~1 applies to the corresponding shorter subpath. Each case adds a common parent at only one invisible edge, and \Cref{lem: lem 10 in jaber2022} preserves compatibility.

        Finally, suppose both endpoint edges are directed and $\mf{p}_B \cap \{A\} \neq \mf{t} \cap \{A_{\mf{p}_A}\}$. Write $x = \mf{t} \cap \{A_{\mf{p}_A}\}$ and $c = \mf{p}_R\cap\{A\}$. If $c \neq x$, we add a latent common parent at the endpoints of $A\to R$ and apply condition~1 to $A\bedge R$. If $c=x$, then $\mf{p}_R \cap \{A\} \neq \mf{p}_B \cap \{A\}$. We add a latent common parent at the endpoints of $B\to S$ and apply condition~2 to the bidirected subpath from $R$ to $B$, which excludes $A$.

        In each case, every other retained counterfactual contributes an equal positive \ctf-factor as in conditions~1--2.
    \end{proof}

    We next show how a hedge gives two SCMs that disagree on a \ctf-factor. 

    \begin{lemma}
    \label{lem: positive hedge witnesses}
        Fix $\mc{G}$ and let each \ctf-factor below retain one counterfactual per underlying variable.
        \begin{itemize}
        \item[1.] If some $\mf{C} \in \cc_{\mc{G}[\mf{T}]}$ has a c-factor $Q[\mf{C}]$ that is not identifiable from $P(\mf{V})$ in $\mc{G}$, then there exist two SCMs on $\mc{G}$ and these domains with equal strictly positive observational distributions and different values of $Q[\mf{T}_\star](\mf{t})$.

        \item[2.]
        Suppose $\mc{H}' \subsetneq \mc{H} \subseteq \mc{G}$ are two $\mf{R}$-rooted c-forests with vertex sets $\mf{C}$ and $\mf{F}$, respectively. If $\mf{C} \subseteq \mf{S}$ and $\mf{F} \setminus \mf{S} \neq \varnothing$, then there exist two SCMs with causal diagram $\mc{G}$ on these domains that have the same strictly positive observational distribution and give different probabilities for $Q[\mf{S}_\star](\mf{s})$.
        \end{itemize}
    \end{lemma}
    \begin{proof}[Proof of \Cref{lem: positive hedge witnesses}]
    \textbf{First condition.}
    We start the ordinary {\Identify} procedure from the c-component of $\mc{G}$ containing $\mf{C}$, whose c-factor is identified by \Cref{lem: lemma 2 in tian}. Since $Q[\mf{C}]$ is not identifiable, the call fails. By \Cref{lem:background-c-factor-failure}, some bidirected-connected $\mf{F} \supsetneq \mf{C}$ satisfies $\An(\mf{C})_{\mc{G}[\mf{F}]} = \mf{F}$. For each vertex in $\mf{F}\setminus\mf{C}$, we retain the first edge of a shortest directed path into $\mf{C}$. We keep no outgoing edge at vertices in $\mf{C}$. We extend a bidirected spanning tree on $\mf{C}$ to one on $\mf{F}$. These choices give c-forests $\mc{H}' \subsetneq \mc{H}$ on $\mf{C}$ and $\mf{F}$ with common root set $\mf{C}$. Since $\mf{C}$ is a c-component of $\mc{G}[\mf{T}]$, the larger bidirected-connected set $\mf{F}$ cannot be contained in $\mf{T}$. Hence the second condition below applies with $\mf{S}=\mf{T}$.

    \textbf{Second condition.}
    For binary variables, we use $\mc{H}$ in $\mc{S}_1$ and $\mc{H}'$ in $\mc{S}_2$, retaining all listed arguments of $\mc{G}$ in both SCMs. In each forest, we choose a bidirected spanning tree and assign an independent fair bit to each tree edge. Each vertex sums its parent values in the forest and its incident tree bits modulo two. One root also adds an independent $N\sim\Bern(\epsilon)$, with $0 < \epsilon< \frac{1}{2}$. Every vertex outside the respective forest uses an independent fair private bit.

    The sums of incident tree bits are uniform over all binary vectors with even parity. Indeed, each bit occurs twice, and the sums determine all edge bits by successively removing leaves. On any proper subset, every assignment to the sums admits the same number of extensions, since we may choose all but one omitted sum freely. Thus the sums on that subset are jointly uniform.

    For a factual assignment $\mf{v}$ and fixed $N$, the equations determine the required sum of incident bits at each vertex. Adding these sums modulo two cancels each non-root value against its single appearance as a parent value. The required sums therefore have even parity exactly when the root values sum to $N$ modulo two. Both forests have root set $\mf{R}$, so including the independent variables outside each forest gives:
    \begin{align*}
        P^{\mc{S}_1}(\mf{v}) = P^{\mc{S}_2}(\mf{v})
        =2^{1-\lvert\mf{V}\rvert}
        P\big(N=\bigoplus_{R\in\mf{R}}(\mf{v}\cap\{R\})\big) > 0.    
    \end{align*}
    
    In $Q[\mf{S}_\star](\mf{s})$, all parent values are fixed by the interventions. In $\mc{S}_1$, $\mf{S}\cap\mf{F}\subsetneq\mf{F}$, so the retained counterfactuals are jointly uniform even given $N$. In $\mc{S}_2$, all vertices in $\mf{C}$ are retained. We let $s$ be the sum modulo two of their response values and the intervention values for the directed edges of $\mc{H}'$. The required sums on $\mf{C}$ have even parity exactly when $N=s$. Hence, we have: 
    \begin{align*}
        Q^{\mc{S}_1}[\mf{S}_\star](\mf{s})
        = 2^{-\lvert\mf{S}\rvert}
        \neq 2^{1 - \lvert\mf{S}\rvert}P(N=s)
        =Q^{\mc{S}_2}[\mf{S}_\star](\mf{s}),    
    \end{align*}
    since $P(N=s) \neq 1/2$. We extend the equations to the given domains as in \Cref{lem: positive witness for assignment conflicts}~(1), preserving positivity and the difference at the specified values.
    \end{proof}

    We now use the two SCMs constructed from a hedge to prove necessity of the c-factor.

    \begin{lemma}\label{lem: necessity of the ordinary c-factor}
    Let $Q[\mf{T}_\star](\mf{t})$ satisfy $\lvert \mf{T}_\star \rvert = \lvert \mf{T} \rvert$. Then the following conditions hold:
    \begin{itemize}
        \item[1.] If $\Identify(\mf{T},\mf{V},P(\mf{V}))$ returns {\FAIL}, then $Q[\mf{T}_\star](\mf{t})$ is not identifiable from $P(\mf{V})$ and $\mc{P}$.
    
        \item[2.] If the c-factor $Q[\mf{T}]$ is identifiable, then $\mf{T}$ is a union of buckets of $\mc{P}$ and every edge between $A \notin \mf{T}$ and $B \in \mf{T}$ with no arrowhead at $A$ and no tail at $B$ is $A \to B$ and visible. 
    \end{itemize}
    \end{lemma}
    \begin{proof}[Proof of \Cref{lem: necessity of the ordinary c-factor}]
    We first suppose that $\Identify(\mf{T},\mf{V},P(\mf{V}))$ returns {\FAIL} and apply the causal effect identification results to the intervention set $\mf{X} = \mf{V} \setminus \mf{T}$ and outcome set $\mf{Y} = \mf{T}$. For these sets, the possible ancestor set in \Cref{alg:idp} is $\mf{T}$, so its subroutine call is exactly $\Identify(\mf{T},\mf{V},P(\mf{V}))$ and its final sum ranges over no variables. 

    By the proof of \Cref{prop: complexity of ctfIDP}, which shows that the cache does not change whether the outermost call succeeds, this call also fails in the procedure of \citet{jaber2022causal}. Since $\mf{X}\cup\mf{Y}=\mf{V}$, the first edge of every proper possibly directed path from $\mf{X}$ to $\mf{Y}$ joins some $A\notin\mf{T}$ to some $B\in\mf{T}$ with no arrowhead at $A$ and no tail at $B$. If such an edge is invisible, we choose a MAG of the form in \Cref{lem: lem 6 in jaber2022} with no new arrowhead at $A$; by \Cref{lem: lem 7 in jaber2022}, $A\to B$ is invisible, and we add a latent common parent of $A,B$. Otherwise \Cref{lem: background-idp-failure-structure} applies to this failure, and we build c-forests $\mc{H}'\subsetneq\mc{H}$ exactly as in the second condition of the proof of \Cref{lem: failures after tool processing}. In either case, \Cref{lem: positive hedge witnesses}~(2) with $\mf{S}=\mf{T}$ gives non-identifiability of $Q[\mf{T}_\star](\mf{t})$.

    We finally suppose that $Q[\mf{T}]$ is identifiable. If $\mf T$ cut an original bucket, a circle edge would connect some $A \notin \mf{T}$ to some $B \in \mf{T}$. Viewed as a path from the intervention set $\mf{V} \setminus \mf{T}$ to the outcome set $\mf{T}$, this single-edge path is proper and possibly directed, and its edge is invisible. By \Cref{thm: thm3 in jaber2019}, $Q[\mf{T}]$ would then be non-identifiable, a contradiction. Thus $\mf{T}$ is a union of buckets. The same single-edge argument applies to any edge from $A \notin \mf{T}$ to $B \in \mf{T}$ with no arrowhead at $A$ and no tail at $B$. Each such edge must therefore be visible. 
    \end{proof}

    By \Cref{lem: necessity of the ordinary c-factor}~(1), identification of $Q[\mf{T}_\star](\mf{t})$ requires a successful call to $\Identify(\mf{T},\mf{V},P(\mf{V}))$; by \Cref{lem: necessity of the ordinary c-factor}~(2), $\mf{T}$ is a union of buckets. We therefore consider the two assignment checks when $Q[\mf{T}]$ is identifiable. 
    
    If \Cref{eq: circle input agreement} fails, or if two counterfactuals in one bucket assign different values to a common possible parent outside the bucket, we apply \Cref{lem: positive witness for assignment conflicts}~(3). Otherwise, a failure of \Cref{eq: prefix assignment agreement} compares values required by counterfactuals in different buckets. There is only one retained counterfactual per variable, so the conflict is either between a response value and an intervention value or between two intervention values. In the second case, the common possible parent lies outside both buckets by \Cref{eq: prefix assignment agreement}. By \Cref{lem: bucket visibility and pc paths}~(4)--(5), their underlying variables are joined in $\mc{P}[\mf{H}^{\leq i}]$ by a collider path with no visible edge and at most one vertex per bucket. We apply \Cref{lem: positive witness for assignment conflicts}~(4) to the path and the conflicting values to obtain non-identifiability. 
    \end{proof}

    \subsection{Proof of Theorem~\ref{thm: completeness of ctfIDP}}\label[appendix]{sec: proof of completeness of ctfIDP}
    \begin{proof}[Proof of \Cref{thm: completeness of ctfIDP}]
    We prove soundness and completeness of {\ctfIDP} for finite unnested joint queries. We first apply effectiveness and minimization. For a normalized query that remains, \Cref{eq: past result2} gives $P(\mf{y}_\star) = \sum_{\mf{w}\setminus\mf{Y}_\star}P(\mf{W}_\star=\mf{w})$ with $\mf{w}\cap\mf{Y}_\star=\mf{y}$. 
    
    In the non-identifiability constructions, we may enlarge the finite observed domains while preserving all specified values, as in \Cref{sec:preliminaries}. When applying the witness constructions from the proof of \Cref{thm: identification of a counterfactual factor}, we take $\lvert\Omega_V\rvert\geq 2$ for every $V\in\mf{V}$.

    For a compatible causal diagram $\mc{G}$, we use actual ancestors in place of possible ancestors in \Cref{eq: possan counterfactual affecting target}. We write $\mf{W}_\star^{\mc{G}} =\bigcup_{Y_{\mf{x}}\in\mf{Y}_\star} \{W_{\mf{x}}: W \in \An(Y)_{\mc{G}\setminus\mf{X}}\}$ where $\mf{X}$ is the set of variables intervened on by $\mf{x}$. For an assignment $\mf{w}=\langle w_1, \cdots, w_m\rangle$ to $\mf{W}_\star^{\mc{G}}=\{W_{i[\mf{t}_i]}\}_{i=1}^m$, we form $\mf{p}_i$ as in \Cref{eq: past parent assignment}, using the actual parents $\Pa(W_i)_{\mc{G}}$ and taking the value of each non-intervened parent $X$ from $X_{\mf{t}_i}$. 

    \begin{lemma}\label{lem: from ancestral events to the original query}
    We fix the actual counterfactual ancestors $\mf{W}_\star^{\mc{G}}$. Then the following two conditions hold:
    \begin{itemize}
    \item[1.] For every complete assignment $\mf{w}$, the event $\{\mf{W}_\star^{\mc{G}}=\mf{w}\}$ equals $\{\bigwedge_i W_{i[\mf{p}_i]} = w_i\}$.

    \item[2.] Suppose SCMs $\mc{S}_1,\mc{S}_2$ on common observed domains with causal diagram $\mc{G}$ satisfy: 
    \begin{align*}
        P^{\mc{S}_1}(\mf{V}) = P^{\mc{S}_2}(\mf{V}) > 0,
        \qquad
        P^{\mc{S}_1}(\mf{W}_\star^{\mc{G}} = \mf w) \neq P^{\mc{S}_2}(\mf{W}_\star^{\mc{G}} = \mf{w})
    \end{align*}
    for some $\mf{w}$ with $\mf{w} \cap \mf{Y}_\star = \mf{y}$. There then exist $\mc{S}_1',\mc{S}_2'$ in the same diagram on finite domain extensions preserving every originally specified value such that:
    \begin{align*}
        P^{\mc{S}_1'}(\mf{V})=P^{\mc{S}_2'}(\mf{V}) > 0, 
        \qquad
        P^{\mc{S}_1'}(\mf{y}_\star) \neq P^{\mc{S}_2'}(\mf{y}_\star).    
    \end{align*}
    \end{itemize}
    The construction at most doubles each observed domain. 
    \end{lemma}
    \begin{proof}[Proof of \Cref{lem: from ancestral events to the original query}]
    \textbf{First condition.}
    We follow the proof of \Cref{lem: past} with actual parents in place of possible parents. At each exogenous realization, fixing the parent values attained in the original event leaves every counterfactual value unchanged. Conversely, we evaluate the counterfactuals in a topological order. Each non-intervened parent takes the value already obtained for its counterfactual in $\mf{W}_\star^{\mc{G}}$, so the original and transformed events agree. 

    \textbf{Second condition.} We adapt the constructions of Lemma~4 in \citet{correa2021nested} and Lemmas~E.2--E.3 in \citet{raghavan2026counterfactual}. For each assignment $\mf{w}$ to $\mf{W}_\star^{\mc{G}}$, we use the first condition to obtain the actual parent interventions. For each $V$, we record the distinct pairs $\langle \mf{a},b \rangle$ of actual parent intervention and response value. If one structural function is assigned two values at the same parent assignment, the event has probability zero in both SCMs. 

    We recover the complete assignment $\mf{w}$ from these function values in a topological order whenever it has positive probability in at least one of the two SCMs. Each counterfactual's specified values are fixed and the values of its non-intervened parents have already been recovered, so its recorded function value determines its response value. Thus distinct such assignments have different sets of recorded evaluations, including when one variable has repeated counterfactuals.

    For each $v \in \Omega_V$, we denote the original value by $[v,0]$ and add the value $[v,1]$. The enlarged domain $\Omega_V'$ therefore has size $2\lvert \Omega_V \rvert$. The first entry gives the original value and the second entry is an added bit.

    We use the original equations to compute the first entries and retain their parent arguments and exogenous variables. For each $V \in \mf{V}$, $\mf{a} \in \Omega_{\Pa(V)_{\mc G}}$, and $b \in \Omega_V$, we add an independent private Bernoulli variable $K_{\langle V,\mf a,b \rangle}$ satisfying:
    \begin{align*}
        P(K_{\langle V,\mf a,b \rangle} = 0) = \epsilon_{\langle V,\mf a,b \rangle},
        \qquad 0 < \epsilon_{\langle V,\mf a,b \rangle} <1.  
    \end{align*}
    For each nonzero assignment $\mf{k}$ to the parents' added bits, we also add an independent private Bernoulli variable $L_{\langle V,\mf{a},b,\mf{k} \rangle}$ with probability $\delta$ of taking value zero. All new variables are mutually independent and independent of the original exogenous variables. We use the same exogenous realization when evaluating every counterfactual. 

    We compute the original response value $b$ from the original parent values $\mf{a}$. The new equation returns $[b,K_{\langle V,\mf{a},b \rangle}]$ when the parents' added bits are all zero and $[b,L_{\langle V,\mf{a},b,\mf{k} \rangle}]$ otherwise. We use the same rule and distributions for the new exogenous variables in both SCMs, retaining $\mc{G}$. Interventions at an original value set its added bit to zero. By induction in a topological order, the first entry of every counterfactual in the extended model equals the original counterfactual value.

    For an original observed assignment $\mf{v}$ and binary vector $\mf{k}$ of added bits, the extended observational distribution is:
    \begin{align}
        P^{\mc{S}_i'}\big(
        \bigwedge_{V\in\mf V}
        V=[\mf{v}\cap\{V\},\mf{k}\cap\{V\}]\big)
        &= P^{\mc{S}_i}(\mf{V} = \mf{v})\notag
        \\
        &\quad\times\prod_{V\in\mf V} P\bigl(\mf k\cap\{V\}\mid
        \mf v\cap(\Pa(V)_{\mc G}\cup\{V\}),
        \mf k\cap\Pa(V)_{\mc G}\bigr). \label{eq: extended observational law}
    \end{align}
    We condition on $\mf{v}$, which is independent of the new private variables, and evaluate the added bits in a topological order. Each factor gives the probability of $V$'s added bit given the original values of $V$ and its parents and the parents' added bits. Each added bit uses the private variables of its own vertex, so the product is the same in both SCMs. Hence the observational distributions agree and are strictly positive for $0< \delta < 1$.
    
    We set $\delta = 0$ to compare the query probabilities. Each counterfactual with a non-intervened parent whose added bit is one also has added bit one. Thus specifying the original queried values forces zero bits for all counterfactuals in $\mf{W}_\star^{\mc{G}}$. Conditional on the original counterfactuals taking the response values $\mf{w}$ of positive probability in the SCM under consideration, the probability that all these bits are zero is $\prod_{V\in\mf V}\prod_{\langle \mf{a},b \rangle} \epsilon_{\langle V,\mf{a},b \rangle}$, where the inner product ranges over the distinct pairs evaluated by counterfactuals of $V$ in $\mf w$. Repeated evaluations at the same pair use the same $K_{\langle V,\mf{a},b\rangle}$, so its probability appears only once. The private variables for distinct pairs are independent. Summing over all ancestral assignments that extend the queried values gives the following difference in query probabilities at $\delta=0$: 
    \begin{align}
        \sum_{\mf{w}: \mf{w} \cap \mf{Y}_\star = \mf{y}}
        \{ P^{\mc{S}_1}(\mf{W}_\star^{\mc{G}} = \mf{w})
          - P^{\mc{S}_2}(\mf{W}_\star^{\mc{G}} = \mf{w})\}
        \prod_V\prod_{\langle \mf{a},b\rangle} \epsilon_{\langle V,\mf a,b \rangle}.
                 \label{eq: original query contrast after domain extension}
    \end{align}
    Only assignments with positive probability in at least one of the two SCMs can contribute, and distinct such assignments give distinct monomials. At least one coefficient is nonzero by the assumed difference in ancestral probabilities. A nonzero polynomial cannot vanish throughout an open cube, so we choose the probabilities $0<\epsilon_{\langle V,\mf{a},b \rangle}<1$ such that \Cref{eq: original query contrast after domain extension} is nonzero. The extended query probabilities are polynomials in $\delta$ because only finitely many new Bernoulli variables depend on $\delta$. We take $\delta > 0$ sufficiently small to preserve the difference and obtain positivity by \Cref{eq: extended observational law}. 
    \end{proof}
    We next vary two evaluations of one structural function while preserving its observational distribution. 
    \begin{lemma}\label{lem: distinct structural evaluations}
    Fix a compatible causal diagram $\mc{G}$. Then the following two conditions hold:
    \begin{itemize}
        \item[1.] Fix the intervention and response values of a parent-fixed \ctf-factor $Q[\mf{T}_\star](\mf{t})$ and domains $\Omega_V$ with $\lvert \Omega_V \rvert \geq 2$. If the requirements are jointly satisfiable in $\mc{G}$ and two counterfactuals of one variable have different actual parent interventions, then two SCMs on $\mc{G}$ have the same strictly positive uniform observational distribution and give different values of $Q[\mf{T}_\star](\mf{t})$.

        \item[2.] Suppose a jointly satisfiable assignment $\mf{w}$ to $\mf{W}_\star^{\mc{G}}$ with $\mf{w} \cap \mf{Y}_\star = \mf{y}$ requires evaluating one variable at two distinct actual parent interventions. Then there exist SCMs $\mc{S}_1,\mc{S}_2$ in $\mc{G}$ on permitted finite domain extensions satisfying:
        \begin{align*}
            P^{\mc{S}_1}(\mf{V}) = P^{\mc{S}_2}(\mf{V}) > 0,\qquad
            P^{\mc{S}_1}(\mf{y}_\star) \neq P^{\mc{S}_2}(\mf{y}_\star).    
        \end{align*}
    \end{itemize}
    The extensions preserve every originally specified value. 
    \end{lemma}
    \begin{proof}[Proof of \Cref{lem: distinct structural evaluations}]
    \textbf{First condition.}
    We restrict the intervention assignments in $Q[\mf{T}_\star](\mf{t})$ to actual parents in $\mc{G}$. Joint satisfiability lets us remove duplicate requirements without conflicting values at one parent assignment.

    We use the private random functions $\eta_V$ from the proof of \Cref{prop: zero}. In $\mc{S}_1$, their values at distinct actual parent interventions are independent and uniform on $\Omega_V$. The observational distribution is uniform by the same topological argument.

    At a variable $V$, we select two distinct actual parent interventions required by the \ctf-factor, with response values $a,b$. We put $d = \lvert \Omega_V \rvert$. Since this domain has at least two possible values, we can choose functions $h_a, h_b$ on it, each summing to zero, with $h_a(a) h_b(b) \neq 0$. In $\mc{S}_2$, we replace only the joint distribution of the values of $\eta_V$ at these actual parent interventions by $\frac{1}{d^2}+\epsilon h_a(s)h_b(t)$ with $s, t \in \Omega_V$. 
     
    Because the domain is finite, $\epsilon$ can be chosen nonzero and small enough that every displayed probability is positive. We sum over either function value to see that both marginal distributions are still uniform. All other function values remain independent of these two and of one another. Observational evaluation uses one value of each $\eta_V$, so the observational distributions still agree. The joint probability of the two specified function values changes by $\epsilon h_a(a)h_b(b) \neq 0$ and the other requirements contribute the same positive factors in both SCMs.

    \textbf{Second condition.}
    We add a value to any domain containing only one value. By \Cref{lem: from ancestral events to the original query}~(1), the event $\{\mf{W}_\star^{\mc{G}}=\mf{w}\}$ equals the conjunction with the actual parent interventions fixed. We fix the remaining possible parents arbitrarily and apply the first condition to obtain two SCMs with different probabilities for that conjunction. We then apply \Cref{lem: from ancestral events to the original query}~(2) to obtain different probabilities for the original query.
    \end{proof}

    We next relate each final block of \textsc{merge} to the interventions in the normalized query, before minimizing the added counterfactuals. For $Y_{\mf{z}} \in \mf{Y}_\star$ and $V\in\Poss\An(Y)_{\mc{P}\setminus\mf{Z}}$, we say that $V_{\mf{z}}$ belongs to a block if the index of $\lVert V_{\mf{z}}\rVert_{\mc{P}}$ in $\mf{W}_\star$ belongs to that block.

    \begin{lemma}\label{lem: ancestral expansion and retained responses}
    Suppose \textsc{merge} returns a tuple. Then the following conditions hold.
    \begin{itemize}
        \item[1.] Every final block contains some $V_{\mf{z}}$ with a possibly directed path from $V$ to $Y$ in $\mc{P}\setminus\mf{Z}$ for a queried $Y_{\mf{z}}$. Every counterfactual in $\mf{W}_\star^{\mc{G}}$ belongs to a final block for every compatible $\mc{G}$.
        
        \item[2.] Suppose all queried counterfactuals of each variable have a common queried value. If an underlying variable occurs in two final blocks, then some variable $V$ has two final blocks that differ at a possible parent $X$. Every counterfactual in one block intervenes on $X=x$, where $x$ is not a queried value of $X$. After substitution, the other block assigns a different specified value or a summation index to $X$.
    \end{itemize}
    \end{lemma}
    \begin{proof}[Proof of \Cref{lem: ancestral expansion and retained responses}]
    
    \textbf{First condition.}
    We choose any index in the block. By \Cref{eq: possan counterfactual affecting target}, its counterfactual is $\lVert V_{\mf{z}}\rVert_{\mc{P}}$ for some $Y_{\mf{z}} \in \mf{Y}_\star$ and $V\in\Poss\An(Y)_{\mc{P} \setminus \mf{Z}}$. Conversely, every actual ancestor under this intervention is included before minimization, since $\An(Y)_{\mc{G}\setminus\mf{Z}}\subseteq\Poss\An(Y)_{\mc{P}\setminus\mf{Z}}$.

    We also record how each such $V_{\mf{z}}$ contributes to its block's intervention assignment. For $X\in\Poss\Pa(V)_{\mc{P}}$, minimization preserves the intervention on $X$ if $X \in \mf{Z}$, by the single-edge path from $X$ to $V$. Otherwise, the proof of \Cref{lem: past} shows that $\lVert X_{\mf{z}}\rVert_{\mc{P}}$ supplies the value of $X$. Thus, after \Cref{eq: merging representatives}, the value at $X$ is respectively $\mf{z}\cap\{X\}$ or the response value retained for the block of $X_{\mf{z}}$. By stability, this holds whichever index we retain in the block of $V_{\mf{z}}$.

    \textbf{Second condition.}
    We must have $\Pi^1 \neq \Pi^0$, since otherwise \textsc{merge} would stop with one block per variable.
    By \Cref{eq: merging refinement}, we can choose $i,j$ with $W_i = W_j=V$ such that
    $\mf{p}_i^{\Pi^0} \cap \{X\} \neq \mf{p}_j^{\Pi^0} \cap \{X\}$ for some $X\in\Poss\Pa(V)_{\mc{P}}$. Since $\Pi^0$ groups indices by variable, any supplied values of $X$ are temporarily treated as equal to one another and to its queried value, if any. Thus one of the two assignments, say $\mf{p}_i$, specifies a value $x$ that is not a queried value of $X$.

    Further refinement preserves the difference at $X$ by the proof of \Cref{prop: merging}. No block of $X$ can supply the specified value $x$ by substitution, since this would require a queried counterfactual of $X$ with that value. By the first condition and stability, every counterfactual in $\Pi_i^\ast$ therefore intervenes on $X=x$. The other block assigns a different specified value or a remaining summation index to $X$.
    \end{proof}

    We use these properties to treat distinct queried values of one variable and interventions on invisible edges. 

    \begin{lemma}\label{lem: original query obstructions}
    We consider the normalized query $P(\mf{y}_\star)$. Then the following two conditions hold:
    \begin{itemize}
        \item[1.] If two original queried counterfactuals of one underlying variable have distinct queried values, then the query is either structurally zero or non-identifiable. Furthermore, {\zero}~(\Cref{alg:zero}) distinguishes these alternatives.

        \item[2.] Suppose that the queried counterfactuals of each underlying variable have one common queried value. Let $V_{\mf{z}}$ belong to a final block as in \Cref{lem: ancestral expansion and retained responses}. Suppose $\mc{P} \setminus \mf{Z}$ contains a possibly directed path from $V$ to the underlying variable of some queried $Y_{\mf{z}}$. If $X \in \mf{Z} \cap \Poss\Pa(V)_{\mc{P}}$, the edge from $X$ to $V$ is invisible, and $x = \mf{z} \cap \{X\}$ is not a queried response value of $X$, then $P(\mf{y}_\star)$ is non-identifiable.
    \end{itemize}
    \end{lemma}
    \begin{proof}[Proof of \Cref{lem: original query obstructions}]
    \textbf{First condition.}
    We suppose two queried counterfactuals of one variable specify $y \neq y'$. If the query is feasible, we fix a compatible SCM and an exogenous realization at which it holds. We also record the values of its actual ancestral counterfactuals at that realization. The two queried counterfactuals must then have distinct actual parent interventions: at a fixed exogenous realization, one structural function evaluated at the same assignment cannot return both $y$ and $y'$. These are two distinct structural evaluations among actual queried ancestors, so \Cref{lem: distinct structural evaluations}~(2) gives non-identifiability of the original query. If no consistent realization exists, \Cref{prop: zero} makes {\zero} return {\True} and identifies the query with zero.

    \textbf{Second condition.}
    We use the counterfactual $V_{\mf{z}}$ and the intervention $X = x$ stated to choose a compatible causal diagram.

    If $X,V$ are in different buckets, we choose them as sources in their respective buckets and apply \Cref{lem: lem 6 in jaber2022}. By \Cref{lem: lem 7 in jaber2022}, the resulting arrow $X \to V$ remains invisible. In the same MAG, \Cref{lem: bucket visibility and pc paths}~(6) gives a directed path from $V$ to the underlying variable of the queried counterfactual avoiding the variables in its intervention subscript. 

    If $X,V$ lie in one bucket, we choose $X$ as its source. We temporarily delete the vertices in that intervention subscript other than $X$. The initial circle portion of the chosen possible path is connected to $X$. The unique source argument used in \Cref{lem: bucket visibility and pc paths}~(6) then gives a directed path from $X$ to the vertex where the chosen path leaves that bucket, or to the queried vertex if the path stays within the bucket. We traverse any later buckets using the same argument in \Cref{lem: bucket visibility and pc paths}~(6). We let $V'$ be the first child on this path. The rest of the path avoids the variables in the original intervention subscript, and this child is evaluated under $X=x$.

    We write $V' = V$ in the different bucket case. In both cases, the MAG introduces no new arrowhead at $X$, so \Cref{lem: lem 7 in jaber2022} ensures that $X \to V'$ is invisible. We add a latent common parent of $X,V'$ as permitted by \Cref{lem: lem 10 in jaber2022}, obtaining $X \bedge V'$ while retaining every directed edge of the MAG. Thus one compatible diagram contains both $X \to V'$ and $X\bedge V'$, together with a directed path from $V'$ to the underlying variable of an original queried counterfactual. The path avoids the variables in the counterfactual's intervention subscript.

    We assign all non-intervened counterfactuals of each variable the same value, choosing its queried value when specified. Since $x$ is not a queried value of $X$, we may take $x'\neq x$ as its response value. Constant functions realize the resulting assignment $\mf{w}$ to $\mf{W}_\star^{\mc{G}}$.

    If these ancestors require distinct actual parent interventions for one variable, \Cref{lem: distinct structural evaluations}~(2) already proves non-identifiability. Otherwise, all counterfactuals of the same variable evaluate its structural function at the same actual parent assignment. We keep one parent-fixed counterfactual $V_{\mf{p}_V}$ per underlying variable in $\mf{S}=\mf{V}(\mf{W}_\star^{\mc{G}})$, as in \Cref{thm: identification of a counterfactual factor}. We assign arbitrary values to possible parents that are absent in $\mc{G}$. We let $\mf{s}$ denote the response values. \Cref{lem: from ancestral events to the original query}~(1) gives $P(\mf{W}_\star^{\mc{G}}=\mf{w})=Q[\mf{S}_\star](\mf{s})$.

    If $X \notin \mf{S}$, the forests on $\{X,V'\}$ and $\{V'\}$ form a hedge rooted at $V' \in\mf S$. We apply \Cref{lem: positive hedge witnesses}~(2) with $\mf{F} = \{X, V'\}$ and $\mf{C}=\{V'\}$ to obtain two SCMs with the same strictly positive observational distribution and different values of $Q[\mf{S}_\star](\mf{s})$. If $X \in \mf{S}$, its response value $x' \neq x$ differs from its intervention value at $V'$, so \Cref{lem: positive witness for assignment conflicts}~(1) gives the same conclusion. Finally, \Cref{lem: from ancestral events to the original query}~(2) transfers this difference from the complete ancestral assignment to the original query without changing any specified value. 
    \end{proof}

    We let $P(\mf{y}_\star) = \sum_{\mf{b}}Q[\mf{T}_\star](\mf{t})$ be the expression produced by tools \ding{182}--\ding{186} for a query with positive probability in some compatible SCM, and let $\mf T=\mf V(\mf T_\star)$.

    \begin{lemma}\label{lem: failures after tool processing} The original query is non-identifiable in each case below.
    \begin{itemize}
    \item[1.] $\lvert \mf{T}_\star \rvert > \lvert \mf{T}\rvert$.
    
    \item[2.] $\lvert \mf{T}_\star\rvert = \lvert \mf{T}\rvert$ and $\Identify(\mf{T},\mf{V},P(\mf{V}))$ returns $\FAIL$.
    
    \item[3.] $\lvert \mf{T}_\star\rvert = \lvert \mf{T}\rvert$, $\Identify(\mf{T},\mf{V}, P(\mf{V}))$ succeeds, and either assignment check fails when specified values and remaining summation indices are compared without assigning values to the indices.
    \end{itemize}
    \end{lemma}
    \begin{proof}[Proof of \Cref{lem: failures after tool processing}]
    We use the original interventions associated with each block as in \Cref{lem: ancestral expansion and retained responses}. A block has a queried value precisely when it contains a queried counterfactual. 
    
    \textbf{First condition.} 
    We suppose a variable has two retained counterfactuals after \textsc{merge}. If one variable has two different queried values, the positive query hypothesis and \Cref{lem: original query obstructions}~(1) give non-identifiability. Otherwise each queried variable has a common queried value. We use \Cref{lem: ancestral expansion and retained responses}~(2) to choose two blocks for $V$ that differ at $X$, with the first intervening on $X=x$ for a value $x$ not queried for $X$. By condition~1 of the same lemma, we choose a representative $V_{\mf{z}}$ in each block with a possibly directed path from $V$ to a queried $Y_{\mf{z}}$ in $\mc{P}\setminus\mf{Z}$. 

    The edge between $X$ and $V$ has no arrowhead at $X$ and no tail at $V$. If it is invisible, we apply \Cref{lem: original query obstructions}~(2). Otherwise, it is a visible directed edge $X\to V$ between different buckets. We choose a MAG of the form in \Cref{lem: lem 6 in jaber2022} with $V$ a source of its bucket. This MAG retains $X\to V$. Because the chosen $V$ is a source, \Cref{lem: bucket visibility and pc paths}~(6) applies to each representative's intervention subscript in this same MAG. Thus both selected $V$ counterfactuals are actual ancestors of their respective queried counterfactuals.

    We assign all non-intervened counterfactuals of $X$ a common value $x' \neq x$. We use its queried value if any, and choose another value in $\Omega_X$ otherwise. We give the other variables constant functions agreeing with their queried values. The second counterfactual of $V$ uses either $x'$ or a different specified value for $X$. These two actual parent interventions therefore differ, and \Cref{lem: distinct structural evaluations}~(2) proves non-identifiability. 

    For the second and third conditions, we use $\mf{T}_\star=\{T_{j[\mf{p}_j]}\}_{j=1}^{\lvert \mf{T} \rvert}$, as in \Cref{thm: identification of a counterfactual factor}. We may assume a common queried value for each variable by \Cref{lem: original query obstructions}~(1). For a compatible diagram $\mc{G}$, let $\mf{S} = \mf{V}(\mf{W}_\star^{\mc{G}})$. We use $\mf{S}_\star \subseteq \mf{T}_\star$ and $\mf{s} = \mf{t} \cap \mf{S}_\star$ as in \Cref{sec: ctf factors and possible confounding}. 
    
    We verify that $Q[\mf{S}_\star](\mf{s})$ is the probability of the corresponding actual ancestor assignment. By \Cref{lem: ancestral expansion and retained responses}~(1), every actual ancestral counterfactual belongs to its variable's unique retained block, so $\mf{S} \subseteq \mf{T}$. For each assignment to $\mf{b}$, let $\mf{w}$ assign to every counterfactual in $\mf{W}_\star^{\mc{G}}$ the value of its retained block. Then $\mf{w} \cap \mf{Y}_\star = \mf{y}$. Stability makes the substituted values and intervention assignments agree within each block. These agreements persist after restriction to actual parents. By \Cref{lem: from ancestral events to the original query}~(1), the remaining parent-fixed requirements in $\mf{S}_\star$ give $P(\mf{W}_\star^{\mc{G}}=\mf{w}) = Q[\mf{S}_\star](\mf{s})$ in every SCM on $\mc{G}$. We use this equality to apply the constructions for fixed \ctf-factors to a complete ancestral assignment before comparing the original query probabilities.

    \textit{Interventions on invisible edges.} 
    Suppose $X$ is a possible parent of $T_j$ and their edge is invisible. We show non-identifiability if $X \notin \mf{T}$ or if $X = T_l$ and $\mf{p}_j \cap \{X\} \neq \mf{t} \cap \{T_{l[\mf{p}_l]}\}$. 
    
    If a non-intervened counterfactual supplies a summation index to $\mf{p}_j$, then $X \in \mf{T}$ and this index is its retained response value, contrary to both cases above. Thus the value assigned to $X$ at $T_j$ is a specified value $x$. A non-intervened counterfactual could supply this value only if its block contained a queried counterfactual of $X$ with value $x$. Such a block would be retained and specify the same value at $X$ as the intervention at $T_j$. Hence every counterfactual in the block for $T_j$ intervenes on $X = x$, and $x$ is not a queried response value of $X$. We choose a counterfactual in the block with the path from \Cref{lem: ancestral expansion and retained responses}~(1) and apply \Cref{lem: original query obstructions}~(2).

    From this point, every possible parent outside $\mf{T}$ has a visible edge to each variable in $\mf{T}$ for which it is a possible parent. In particular, $\mf{T}$ contains whole buckets. Applying the same argument in both directions of each circle edge within $\mf T$ gives \Cref{eq: circle input agreement}. 

    \textit{Different intervention values within one bucket.} 
    Suppose the intervention assignment at one retained counterfactual uses the summation index for the counterfactual of another variable. Then every original intervention represented in the first block also occurs in the second. Indeed, the index comes from that variable's non-intervened counterfactual under the same intervention.

    For a circle edge $X \cedge V$, the intervention value in each direction agrees with the corresponding response value. If either response value is a summation index, the two blocks share an original intervention. Under that intervention, both counterfactuals assign the same value to an outside possible parent $Z$, determined either by the intervention itself or by the counterfactual of $Z$.

    By \Cref{lem: lem 14 in jaber2018}, every vertex in the bucket has $Z$ as a possible parent if one does. We choose a circle path between the underlying variables of two counterfactuals with different values assigned to $Z$. At least one edge on this path joins vertices whose counterfactuals assign different values to $Z$. The preceding argument gives a queried value at both endpoints, hence both blocks contain queried counterfactuals.

    \textit{Colliders and ancestors in one compatible causal diagram.} 
    We use $\mf{H}^{\leq i}$ and $\mf{J}_i$ as in \Cref{eq: bucket prefix sets}. Suppose two counterfactuals with underlying variables $A,B \in \mf{J}_i$ in different buckets have conflicting assignments in \Cref{eq: prefix assignment agreement}.

    \Cref{lem: bucket visibility and pc paths}~(4)--(5) give a collider path $p$ from $A$ to $B$ in $\mc{P}[\mf{H}^{\leq i}]$ with no visible edge and at most one vertex per bucket. We use the MAG $\mc{M}$ in the proof of \Cref{lem: positive witness for assignment conflicts}~(4), choosing each vertex of $p$ as a source of its bucket. For each vertex on $p$, we choose a counterfactual in its retained block with a possibly directed path from that vertex to the underlying variable of a queried counterfactual, as in \Cref{lem: ancestral expansion and retained responses}~(1). \Cref{lem: bucket visibility and pc paths}~(6) supplies the corresponding directed paths in the same $\mc{M}$.

    The same construction gives a bidirected path on $p$ or a subpath of $p$ satisfying \Cref{lem: positive witness for assignment conflicts}~(1) or~(2). It adds at most one latent common parent and retains every directed edge of $\mc{M}$. Thus every selected counterfactual on that path remains an actual ancestor of a queried counterfactual in the resulting $\mc{G}$.

    \textbf{Second condition.} 
    We suppose that $\Identify(\mf{T},\mf{V},P(\mf{V}))$ returns {\FAIL}. By the argument for invisible edges, we may assume that $\mf{T}$ is a union of buckets and that every edge from $X\notin\mf T$ to $V\in\mf T$ with no arrowhead at $X$ and no tail at $V$ is visible.

    The ordinary target $Q[\mf{T}]$ has intervention set $\mf{X} = \mf{V} \setminus \mf{T}$ and outcome set $\mf{Y} = \mf{T}$. As in the proof of \Cref{lem: necessity of the ordinary c-factor}, the failed {\Identify} call is precisely the failure of \Cref{alg:idp} for this effect. The first edge of every proper possibly directed path from $\mf{X}$ to $\mf{Y}$ enters $\mf{T}$ from outside it, so the preceding visibility argument gives the hypothesis of \Cref{lem: background-idp-failure-structure}.

    We apply that lemma and denote its inner and outer vertex sets by $\mf{C}$ and $\mf{F}$. We have $\mf{C}\subseteq \mf{T}$ and $\mf{F} \setminus \mf{T} \neq \varnothing$. The construction chooses one source in each relevant original bucket. Its later restrictions delete vertices from the selected sets without deleting directed edges from the full compatible causal diagram.

    For every vertex of $\mf{F}\setminus\mf{C}$, we keep one edge to a child in its own c-component, as guaranteed by \Cref{lem: background-idp-failure-structure}~(3). We keep no outgoing edge at vertices in $\mf{C}$. By acyclicity, following the chosen edges must lead into $\mf{C}$ without leaving the c-component. Since $\mc{M}[\mf{C}]$ is bidirected-connected, so is $\mc{M}[\mf{F}]$. We extend a bidirected spanning tree on $\mf{C}$ to one on $\mf{F}$, obtaining c-forests $\mc{H}'\subsetneq\mc{H}$ with common root set $\mf{C}$.
    
    We now relate this hedge to the queried counterfactuals. \Cref{lem: ancestral expansion and retained responses}~(1) provides a possibly directed path from the underlying variable of each selected counterfactual in the inner forest to that of a queried counterfactual. Since $\mc{M}$ has the form in \Cref{lem: lem 6 in jaber2022} and each selected vertex is a source of its bucket, \Cref{lem: bucket visibility and pc paths}~(6) makes the corresponding ancestry hold in this same diagram. 

    Thus $\mf{C} \subseteq \mf{S} \subseteq \mf{T}$ and $\mf{F} \setminus \mf{S} \neq \varnothing$. We fix an assignment to $\mf{b}$ and apply \Cref{lem: positive hedge witnesses}~(2) to $Q[\mf{S}_\star](\mf{s})$. The two SCMs differ on this probability, which is $P(\mf{W}_\star^{\mc{G}}=\mf{w})$ by the preceding reduction. Finally, \Cref{lem: from ancestral events to the original query}~(2) turns its difference into a difference for the original query.

    \textbf{Third condition.}
    We suppose that an assignment check fails. A disagreement on an invisible edge, including a failed internal circle equality, is already covered by the argument for invisible edges. We therefore assume no such disagreement and consider failure of the assignment check on $\mf{J}_i$.

    The failed check compares either a response value with an intervention value or two intervention values assigned to the same parent variable. In the reduced \ctf-factor, each underlying variable has at most one free summation index. Thus a disagreement is between distinct specified values or between a specified value and a free index. In the latter case, we give that index a value different from the specified value. We choose the remaining free values arbitrarily. Since there is only one counterfactual per variable, the resulting requirements can all hold under deterministic structural functions.

    If the conflicting counterfactuals lie in different buckets, the collider-path construction above gives the compatible diagram $\mc{G}$ and a bidirected path with the required disagreement. Every vertex of the resulting path belongs to $\mf{S}$ by the directed paths to the underlying variables of queried counterfactuals.

    If the conflicting parent values belong to counterfactuals in one bucket, we take a circle path between their underlying variables. At the chosen assignment to $\mf{b}$, some edge on this path still has different intervention values for that parent. Both endpoint blocks contain queried counterfactuals. We use the construction for that edge in \Cref{lem: positive witness for assignment conflicts}~(3) to obtain the bidirected edge in a compatible $\mc{G}$ while retaining the outside parent arrows. Both endpoints therefore belong to $\mf{S}$.

    In either construction, the chosen path and the disagreement satisfy \Cref{lem: positive witness for assignment conflicts}~(1) or~(2) applied to $Q[\mf{S}_\star](\mf{s})$. The two SCMs agree on the observational distribution and disagree on this \ctf-factor. By the earlier reduction, they disagree on $P(\mf{W}_\star^{\mc{G}} = \mf{w})$. We apply \Cref{lem: from ancestral events to the original query}~(2) once more to obtain different probabilities for the original query.
    \end{proof}

    \textbf{Soundness and completeness of \ctfIDP.}
    We combine these arguments in the order of {\ctfIDP}~(\Cref{alg: ctfIDP}) to prove \Cref{thm: completeness of ctfIDP}. Effectiveness and minimization justify the immediate constant returns, and PAST gives \Cref{eq: past result2}. If an underlying variable repeats in $\mf W_\star$, \Cref{prop: zero} justifies returning zero on {\True} and gives a compatible SCM with positive query probability on {\False}. Otherwise each queried variable has one queried value, and the random functions from the proof of \Cref{prop: zero} select the corresponding constant functions with positive probability.

    We apply \Cref{prop: merging} to justify a zero return from \textsc{merge} or obtain the retained sum. By \Cref{prop: necessary conditions after tool processing}, either failure in line~8 implies non-identifiability.

    If the call to {\Identify} for $Q[\mf{T}]$ and the assignment checks succeed, \Cref{thm: identification of a counterfactual factor} identifies the retained \ctf-factor at every assignment. We preserve each shared summation index throughout this expression and sum over $\mf{b}$. The identity from \textsc{merge} then gives an identifying expression for the original query.

    For the remaining failures, we apply \Cref{lem: failures after tool processing}~(2)--(3) when the call to {\Identify} for $Q[\mf{T}]$ or an assignment check fails. These constructions give equal observational distributions and different probabilities for the original query. 

    The proofs of \Cref{prop: zero,prop: merging} give termination of {\zero} and \textsc{merge}. The finite bound on the remaining steps is established in \Cref{prop: complexity of ctfIDP}. 
\end{proof}
    
\subsection{Proof of Corollary~\ref{cor: ctfIDPc}}
\begin{proof}[Proof of \Cref{cor: ctfIDPc}]
    We apply \Cref{thm: completeness of ctfIDP} to identify the joint numerator in \Cref{eq: factual conditioning}. For any two compatible SCMs with equal observational distributions, the denominator $P(\mf{z})$ is equal and positive. The conditional probabilities therefore agree exactly when the joint probabilities in the numerator agree.
\end{proof}

\subsection{Proof of Theorem~\ref{thm: completeness of unnesting}}

We first consider the MAGs $\mc{M}\in[\mc{P}]$ obtained as in \Cref{lem: lem 6 in jaber2022}. We fix a bucket $\mf{B}$ of $\mc{P}$. By \Cref{lem: wang2023 thm 1 and 2} applied without local transformations, $\mc{P}[\mf{B}]$ is chordal. We show that the test in line~5 of {\cutReduce}~(\Cref{alg: unnesting}) finds exactly the required pairs. 

\begin{lemma}\label{lem: nested contribution by buckets}
Suppose that, for every later bucket, $\textsf{Pa}$ contains exactly the pairs characterized below. For $W_i\in\mf{B}$ and each $\mf{P}$ considered in line~4, line~5 adds $[W_{i[\mf{t}_i]},\mf{P}]$ to $\textsf{Pa}$ if and only if some such MAG $\mc{M}$ satisfies $W_{i[\mf{t}_i]}\in\mf{W}_\star^{\mc{M}}$ and $\mf{P}\subseteq\Pa(W_i)_{\mc{M}}$.
\end{lemma}
\begin{proof}[Proof of \Cref{lem: nested contribution by buckets}]
    We write $\mf{E}_{\mf{B}}$ for the counterfactuals in $\mf{W}_\star$ whose underlying variables lie in $\mf{B}$ and that are queried or supply a counterfactual $W_{j[\mf{t}_j]}$ in a later bucket with $[W_{j[\mf{t}_j]},\varnothing]\in\textsf{Pa}$.

    \textbf{Reduction to one bucket.} 
    We first show that such an $\mc{M}$ exists exactly when some acyclic orientation of $\mc{P}[\mf{B}]$ without unshielded colliders has $X\to W_i$ for every $X\in\mf{P}$ and contains a directed path $W_i = V_0 \to \cdots \to V_\ell$ with corresponding counterfactuals $V_{0[\mf{s}_0]},\cdots,V_{\ell[\mf{s}_\ell]} \in \mf{W}_\star$. Here $\mf{s}_h$ is the intervention assignment of the counterfactual at $V_h$. The first and last counterfactuals satisfy $V_{0[\mf{s}_0]} = W_{i[\mf{t}_i]}$ and $V_{\ell[\mf{s}_\ell]} \in \mf{E}_{\mf{B}}$, respectively. For $1\leq h\leq\ell$, $V_{h-1[\mf{s}_{h-1}]}$ supplies $V_{h[\mf{s}_h]}$. 

    We first take a witnessing $\mc{M}$. Starting at $W_{i[\mf{t}_i]}$, we follow the counterfactuals that supply one another along directed edges until we reach a queried counterfactual. By \Cref{lem:lem 1 in jaber2018}, the path cannot return to $\mf{B}$ after leaving it. If it leaves, the counterfactual just before the crossing belongs to $\mf{E}_{\mf{B}}$ by the induction hypothesis for the later bucket. Otherwise the queried counterfactual belongs to $\mf{E}_{\mf{B}}$. We stop at the first $V_{\ell[\mf{s}_\ell]}\in\mf{E}_{\mf{B}}$, obtaining the required path within $\mf{B}$.

    Conversely, we extend the chosen orientation of $\mf{B}$ to a MAG by \Cref{lem: lem 6 in jaber2022}. If $V_{\ell[\mf{s}_\ell]}$ is queried, any such MAG suffices. Otherwise it supplies $W_{j[\mf{t}_j]}$ in a later bucket. We keep the other buckets as in a MAG witnessing $[W_{j[\mf{t}_j]},\varnothing]\in\textsf{Pa}$. The path from $W_j$ to a queried variable lies entirely in later buckets, and every such MAG contains $V_\ell\to W_j$. Thus $V_{\ell[\mf{s}_\ell]}\in\mf{W}_\star^{\mc{M}}$ in either case. Following the path backward gives $W_{i[\mf{t}_i]}\in\mf{W}_\star^{\mc{M}}$, with $\mf{P}\subseteq\Pa(W_i)_{\mc{M}}$ by construction.
    
    If $W_{i[\mf{t}_i]}\in\mf{E}_{\mf{B}}$, we may take the path of length zero. For $\mf{P}=\{X\}$, we choose $X$ as a source of its bucket by \Cref{lem: lem 6 in jaber2022}. Since $X$ is adjacent to $W_i$, we obtain $X\to W_i$. This justifies the first two tests in line~5 for every allowed $\mf{P}$.

    \textbf{Directed paths within a bucket.} 
    We let $\sigma$ be a topological order of an acyclic orientation of $\mc{P}[\mf{B}]$ without unshielded colliders. The parents of each vertex are its neighbors preceding it in $\sigma$, and they are pairwise adjacent. We take $V_0,V_{\ell}\in\mf{B}$ and suppose a path joins them in $\mc{P}[\mf{B}]$ such that every vertex except $V_0$ follows $V_0$ in $\sigma$. A shortest path from $V_0$ to $V_\ell$ in the subgraph induced by the vertices of the given path has no chord. An internal vertex cannot follow both of its neighbors on this path, since they would be two non-adjacent parents. The first edge points away from $V_0$, so each subsequent edge must point forward as well.

    \textbf{Counterfactuals under a common intervention assignment.}
    We consider $O_{j[\mf{c}_j]}\in\mf{W}_\star$ with $O_j \in \mf{B}$ and let $V_0, \cdots, V_\ell = O_j$ be a path of length $\ell \geq 1$ in $\mc{P}[\mf{B}]$ whose vertices other than $V_0$ are not intervened on by $\mf{c}_j$. For $1\leq h\leq\ell$, we write $V_{h[\mf{s}_h]}=\lVert V_{h[\mf{c}_j]}\rVert_{\mc{P}}$.
    
    Since $O_{j[\mf{c}_j]}$ is normalized, $V_{\ell[\mf{s}_\ell]}=O_{j[\mf{c}_j]}$. Each $V_{h-1}$ is a possible parent of $V_h$ through a circle edge. By the proof of \Cref{lem: past}, $\mf{s}_h$ intervenes on $V_{h-1}$ exactly when $\mf{c}_j$ does, with the same value. That argument uses only possibly directed paths, so it also applies when an intervention value is supplied. If $\mf{c}_j$ does not intervene on $V_{h-1}$, then $V_{h[\mf{s}_h]}$ receives the value of $V_{h-1}$ from $\lVert V_{h-1[\mf{c}_j]}\rVert_{\mc{P}}$, which PAST adds to $\mf{W}_\star$ whenever $V_{h[\mf{s}_h]}\in\mf{W}_\star$. Starting from $O_{j[\mf{c}_j]}$ and proceeding backward, we thus obtain $V_{h[\mf{s}_h]}\in\mf{W}_\star$ for $1\leq h\leq\ell$, with $V_{h-1[\mf{s}_{h-1}]}$ supplying $V_{h[\mf{s}_h]}$ for $2\leq h\leq\ell$. If $\mf{c}_j$ does not intervene on $V_0$, then $\lVert V_{0[\mf{c}_j]}\rVert_{\mc{P}}$ supplies $V_{1[\mf{s}_1]}$. If $\mf{c}_j$ sets $V_0$ to the value of a counterfactual, that counterfactual supplies $V_{1[\mf{s}_1]}$.

    Conversely, we take a path as in the reduction above with $W_{i[\mf{t}_i]}\notin\mf{E}_{\mf{B}}$, stopping at the first $V_{\ell[\mf{s}_\ell]}\in\mf{E}_{\mf{B}}$. Every value supplied by the consistency rule of \textsc{merge} comes from a queried counterfactual, which would itself lie in $\mf{E}_{\mf{B}}$. Thus, for $1\leq h\leq\ell$, $V_{h-1[\mf{s}_{h-1}]}$ supplies $V_{h[\mf{s}_h]}$ either through PAST or through an intervention in the normalized query.

    We set $O_{k[\mf{c}_k]} = V_{\ell[\mf{s}_\ell]}$ and follow the path backward. As long as the values come from PAST, the preceding argument gives $V_{h[\mf{s}_h]}=\lVert V_{h[\mf{c}_k]}\rVert_{\mc{P}}$, with $V_h$ not intervened on by $\mf{c}_k$. Suppose we first encounter an intervention on $V_{h-1}$ supplied by $V_{h-1[\mf{s}_{h-1}]}$, with $h \geq 2$. Both $\mf{s}_h$ and $\mf{c}_k$ set $V_{h-1}$ to the value of $V_{h-1[\mf{s}_{h-1}]}$. We set $O_{k-1[\mf{c}_{k-1}]}=V_{h-1[\mf{s}_{h-1}]}$ and repeat the argument from there. At $V_0 = W_i$, if $W_{i[\mf{t}_i]}$ supplies $V_{1[\mf{s}_1]}$ through PAST, then $\mf{c}_1$ does not intervene on $W_i$ and $W_{i[\mf{t}_i]}=\lVert W_{i[\mf{c}_1]}\rVert_{\mc{P}}$. Otherwise, $\mf{c}_1$ sets $W_i$ to the value of $W_{i[\mf{t}_i]}$.

    The path visits distinct vertices, $X$ precedes $W_i$ if $X\in\mf{P}$, and only $O_{k[\mf{c}_k]}$ lies in $\mf{E}_{\mf{B}}$. Thus $O_{1[\mf{c}_1]}, \cdots, O_{k[\mf{c}_k]}$ satisfy the four conditions given under \hyperref[sec: checking a sequence]{\textbf{Checking a sequence}} in \Cref{sec: unnesting and counterfactual identification}. With $O_0 = W_i$, the $j$th part of the path runs from $O_{j-1}$ to $O_j$, and $\mf{c}_j$ does not intervene on any vertex of this part except possibly $O_{j-1}$. 

    For $k>1$, $O_{k-1[\mf{c}_{k-1}]}$ supplies an intervention value in the normalized query. From that position, condition~3 lets us trace the nested interventions inward to $O_{1[\mf{c}_1]}$. The outward search from this position therefore recovers the first $k-1$ counterfactuals, and line~5 then tests $O_{k[\mf{c}_k]}$ as the last one. For $k=1$, we test it directly. 
        
    \textbf{The orientation determined by $\mf{A}$.} 
    When a vertex has pairwise adjacent neighbors in $\mf{B}\setminus\mf{A}$, its remaining neighbors are still pairwise adjacent after we enlarge $\mf{A}$. Consequently, the first step of each iteration adds every vertex that could be added in some order while excluding $\mf{P} \cup \{O_0,\cdots,O_{j-1}\}$. Otherwise we could still add the first vertex in such an order that is missing from $\mf{A}$.

    We suppose that the requirements in \hyperref[sec: checking a sequence]{\textbf{Checking a sequence}} hold for a sequence $O_{1[\mf{c}_1]},\cdots,O_{k[\mf{c}_k]}$. We list the vertices never added to $\mf{A}$ in a topological order of an acyclic orientation without unshielded colliders of the chordal subgraph they induce, followed by the vertices of $\mf{A}$ in reverse order of addition. In this order $\sigma$, the preceding neighbors of each added vertex are exactly its neighbors outside $\mf{A}$ at the time of its addition, which are pairwise adjacent. The preceding neighbors of each vertex never added are its parents in the chosen orientation, which are also pairwise adjacent. Orienting every edge along $\sigma$ thus gives an acyclic orientation without unshielded colliders. If $\mf{P} = \{X\}$, we add $W_i$ to $\mf{A}$ and leave $X$ outside it, so $X\to W_i$. The vertices following $O_{j-1}$ in $\sigma$ are those added before $O_{j-1}$, and they include $O_j$. By the path requirement and the argument for directed paths, a directed path leads from $O_{j-1}$ to $O_j$ through vertices that are not intervened on by $\mf{c}_j$ and lie between $O_{j-1}$ and $O_j$ in $\sigma$. These parts form a directed path from $W_i$ to $O_k$. Along the $j$th part, each internal vertex $V$ uses the counterfactual $\lVert V_{\mf{c}_j}\rVert_{\mc{P}}$. Thus we can follow the supplied intervention values to $O_{j[\mf{c}_j]}$ starting from $W_{i[\mf{t}_i]}$ for $j=1$ and from $O_{j-1[\mf{c}_{j-1}]}$ for $j > 1$. The reduction above then gives the required MAG.

    Conversely, we take an orientation and a path as in the reduction, with a topological order $\sigma$, and obtain $O_{1[\mf{c}_1]},\cdots,O_{k[\mf{c}_k]}$ as above. The vertices $W_i = O_0, O_1, \cdots, O_k$ appear in this order in $\sigma$, and $X \in \mf{P}$ precedes $W_i$ when present. In iteration $j$, we can add the vertices following $O_{j-1}$ in reverse order, skipping those already in $\mf{A}$. Each such vertex has only parents among its remaining neighbors, and the additions avoid $\mf{P}\cup\{O_0, \cdots, O_{j-1}\}$. Thus all these vertices lie in $\mf{A}$ after the first step of iteration $j$. The path from $O_{j-1}$ to $O_j$ then meets the path requirement. All neighbors of $O_{j-1}$ outside $\mf{A}$ precede it in $\sigma$ and are therefore pairwise adjacent. Hence the sequence passes every check, so line~5 adds $[W_{i[\mf{t}_i]},\mf{P}]$ to $\textsf{Pa}$.
\end{proof}

\begin{proof}[Proof of \Cref{thm: completeness of unnesting}]
    \textbf{CUT preserves the query probability.} Whenever a counterfactual supplies an intervention value, we replace that value by a new summation index and equate the response value of the supplying counterfactual to the index. We repeat this step within each added equality. We keep the original queried values fixed and write $\mf{a}$ for the new indices. At a fixed exogenous realization $\mf{u}$, the added equalities determine a unique assignment to $\mf{a}$ from the innermost counterfactuals outward. At this assignment the queried equalities hold exactly when the original nested event holds. Thus:
    \begin{align*}
        \sum_{\mf{a}} \indicate\{\text{the CUT equalities hold at $\mf{u}$ for $\mf{a}$}\}
        =
        \indicate\{\mf{Y}_\star(\mf{u})=\mf{y}\}.        
    \end{align*}
    We integrate to obtain the CUT expansion for $P(\mf{y}_\star)$.

    \textbf{Tools \ding{182}--\ding{184} on the CUT expansion.}
    We process the innermost counterfactuals first and work outward. If a counterfactual intervenes on its own variable, effectiveness lets us replace its response value by the intervention value. We make this replacement wherever its index appears and impose any queried equality on the replacement. For minimization, we fix $\mf{u}$. The supplied values then give an ordinary intervention assignment, so \Cref{lem: minimization over pag} applies. After deleting an intervention, we keep the counterfactual that supplied its value only if it is still queried or supplies another intervention needed by the query.

    We use a common index for identical normalized counterfactuals. When comparing intervention assignments at this step, we keep track of which counterfactual supplies each intervention value, even if its response value is fixed by the query. Conflicting queried values for the same normalized counterfactual give zero. Otherwise we fix the index of each queried counterfactual at its queried value. By uniqueness of the assignment to $\mf{a}$, summing over the remaining indices recovers the original query probability. We record each position where a counterfactual supplies an intervention value in the normalized query for line~5 of \Cref{alg: unnesting}. If no counterfactual still supplies an intervention value after normalization, \Cref{thm: completeness of ctfIDP} applies to the resulting unnested query. We next apply PAST. When adding a counterfactual of a non-intervened parent, we use the same intervention assignment and normalize it for that parent. The proof of \Cref{lem: past} uses only possibly directed paths to determine which interventions remain, so it applies equally to specified and supplied intervention values. Whenever one counterfactual supplies an intervention value to another, we use its response value both in its own equality and in the intervention assignment. We fix a compatible SCM with causal diagram $\mc{G}$ and an exogenous realization $\mf{u}$. We write $\mf{W}_\star(\mf{u})$ for the response values obtained by evaluating each supplied intervention value at $\mf{u}$. For $i=1,\cdots,m$, we evaluate the equations:
    \begin{align}
        w_i=f_{W_i}(\mf{p}_i\cap\Pa(W_i)_{\mc{G}},\mf{u}_{W_i})
    \label{eq: nested response equations}
    \end{align}
    in a topological order of $\mc{G}$. For each actual parent, $\mf{p}_i$ uses either a specified intervention value or the response value of a counterfactual of that parent, evaluated earlier in the order. Thus, as in the proof of \Cref{lem: past}, every assignment $\mf{w}$ to $\mf{W}_\star$ satisfies:
    \begin{align}
        \indicate\{\mf{W}_\star(\mf{u})=\mf{w}\}
        =\prod_i\indicate\{W_{i[\mf{p}_i]}(\mf{u})=w_i\}.
        \label{eq: nested pointwise expansion}
    \end{align}
    We integrate over $\mf{u}$ and sum over the indices in $\mf{w}$, keeping the queried values fixed as in \Cref{eq: past result2}.

    \textbf{Tool \ding{185} on the CUT expansion.} 
    When all queried counterfactuals of each variable share a queried value, we can realize them with constant structural functions after applying effectiveness. Giving these functions positive probability as in the proof of \Cref{prop: zero} makes the query feasible with a strictly positive observational distribution. For distinct queried values of one variable, we instead apply the argument of \Cref{prop: zero} to \Cref{eq: nested response equations}, fixing only the queried values. The sum is positive exactly when some assignment to the remaining indices gives a positive summand. Once we fix $\mf{w}$, every $\mf{p}_i$ assigns a value to each actual parent, so the same forced equalities apply. A compatible SCM with positive query probability gives a satisfying assignment on a branch that follows its MAG. Conversely, at a terminal PMG without a conflict, the deterministic functions constructed in that proof realize the assigned response values by topological evaluation. Thus we return zero when {\zero} returns {\True}. We justify returning {\FAIL} when {\zero} returns {\False} below.

    \textbf{Consistency before {\cutReduce}.}
    We suppose that each variable with queried counterfactuals has a single queried value. For such a variable $X$ with queried value $x$, we use one of its queried counterfactuals to supply the intervention value wherever $X=x$ was specified. We retain all previously supplied values. The two systems of equations before and after this replacement coincide on every assignment satisfying the queried equalities. At fixed $\mf{u}$, each system has a unique solution in topological order, since every supplied value used by a structural function comes from an actual parent. Thus a solution satisfying the query in either system is also the solution in the other. This argument applies on every finite domain extension preserving the original values.

    \textbf{A difference in the ancestral event gives a difference in the query.}
    For the non-identifiability constructions, we enlarge singleton domains when needed, preserving all specified values. Here we redefine $\mf{W}_\star^{\mc{G}}$ as the smallest collection containing the queried counterfactuals and closed under the rule for $\mf{W}_\star^{\mc{M}}$ in \Cref{sec: unnesting and counterfactual identification}, with $\Pa(W_i)_{\mc{G}}$ in place of $\Pa(W_i)_{\mc{M}}$. For either system of equations, we include every counterfactual supplying an actual parent value recursively. We suppose two SCMs on $\mc{G}$ agree on a strictly positive observational distribution and disagree on $P(\mf{W}_\star^{\mc{G}}=\mf{w})$ for some $\mf{w}$ extending the queried values.

    We apply the construction in \Cref{lem: from ancestral events to the original query}~(2), using $[v,0]$ for a specified intervention value and the entire value $[v,b]$ for a supplied one. In topological order, the first entries still give the original counterfactual values. At $\delta=0$, a zero bit at a queried counterfactual forces zero bits at all counterfactuals that supply it along actual parent edges. Thus, given the original queried values, the extended query holds exactly when all bits in $\mf{W}_\star^{\mc{G}}$ are zero. The recorded parent assignments and response values still determine $\mf{w}$ in topological order. Distinct feasible assignments therefore give distinct products in \Cref{eq: original query contrast after domain extension}. As in that proof, we choose the probabilities $\epsilon_{\langle V,\mf{a},b\rangle}$ and then a sufficiently small $\delta>0$ to preserve the difference and strict positivity. The consistency step preserves the query on these extended domains as well.

    For a fixed assignment to $\mf{W}_\star^{\mc{G}}$, we obtain a \ctf-factor by fixing each actual parent at its intervention value in \Cref{eq: nested response equations}. We can assign arbitrary intervention values to the remaining possible parents since all actual parents are fixed. Thus, if a jointly satisfiable assignment extending the queried values requires two distinct actual parent assignments for one variable, \Cref{lem: distinct structural evaluations}~(1) and the domain extension above give different query probabilities. In particular, when two queried counterfactuals of one variable have distinct queried values and {\zero} returns {\False}, feasibility gives such an assignment. The two evaluations must use different actual parent assignments, since the structural function and exogenous realization are the same. This justifies returning {\FAIL} during preparation of the CUT expansion.

    For the remaining cases, we let $a_X$ be the common queried value of $X$ if any counterfactual of $X$ is queried. Otherwise we choose $a_X$ distinct from every specified intervention value of $X$, extending $\Omega_X$ if needed. We assign the response value $a_X$ to every counterfactual of $X$. Constant structural functions realize this assignment. After the consistency step, all supplied intervention values for $X$ equal $a_X$ at this assignment, and no remaining specified intervention value for $X$ equals $a_X$. Thus two assignments to $X$ give the same value here exactly when both specify the same intervention value or both use supplied values. This is precisely the comparison in line~10 of \Cref{alg: unnesting}.

    \textbf{The MAGs of \Cref{lem: lem 6 in jaber2022} suffice for both tests.} 
    To keep the directed edges of a compatible causal diagram $\mc{G}$, we first take its induced MAG, which retains those edges. We apply Proposition~2 in \citet{zhangSpirtes2005Transformational} to obtain an equivalent MAG retaining them and containing only invariant bidirected edges. Each $\cdedge$ in $\mc{P}$ is directed toward its arrowhead in this MAG. Each circle edge becomes directed, and no bucket contains an unshielded collider, since its arrowheads would have been invariant. The resulting MAG therefore has the form of \Cref{lem: lem 6 in jaber2022}. The same argument applies to any $\mc{M}\in[\mc{P}]$. Preserving its directed edges preserves each parent relation used to construct $\mf{W}_\star^{\mc{M}}$, so all counterfactuals in $\mf{W}_\star^{\mc{M}}$ remain counterfactual ancestors. The intervention assignments and visibility in $\mc{P}$ are unchanged. Thus either condition of \Cref{sec:nested} holds in some represented MAG if and only if it holds in some MAG of this form.

    For any such MAG and any $X$, we make $X$ a source of its bucket by reorienting only its ancestors in that bucket, including $X$. Their induced subgraph is chordal. The reverse of a perfect elimination order ending at $X$ puts $X$ first and gives an acyclic orientation without unshielded colliders. All edges from these ancestors to the rest of the bucket already point outward. Thus the orientation inside the bucket remains acyclic. The parents of each vertex outside the reordered set are unchanged, and the parents of each vertex in the set within the bucket remain pairwise adjacent. By \Cref{lem: lem 6 in jaber2022}, this orientation gives such a MAG. A directed path starting at $X$ cannot contain another of its original ancestors, so we keep every such path.

    \textbf{The first condition implies non-identifiability.} 
    We suppose that $W_{i[\mf{t}_i]}\in\mf{W}_\star^{\mc{M}}$ for such a MAG $\mc{M}$ and that some $X\in\Pa(W_i)_{\mc{M}}$ receives a specified intervention value $x$ in $\mf{p}_i$, where $X\to W_i$ is not visible in $\mc{P}$. We make $X$ a source of its bucket, keeping $X\to W_i$ and the path from $W_i$ to the underlying variable of a queried counterfactual along which the intervention values are supplied. By \Cref{lem: lem 7 in jaber2022}, $X\to W_i$ is invisible in the resulting MAG. We apply \Cref{lem: lem 10 in jaber2022} to add a latent common parent of $X$ and $W_i$ while retaining the directed edges. We let $\mc{G}$ be the resulting compatible causal diagram.

    We assign the response value $a_V$ to each counterfactual of $V$ in $\mf{W}_\star^{\mc{G}}$. If two counterfactuals of one variable use different actual parent assignments, we apply \Cref{lem: distinct structural evaluations}~(1). Otherwise we keep one counterfactual per variable and let $\mf{S}=\mf{V}(\mf{W}_\star^{\mc{G}})$. The ancestral event equals the event of the resulting \ctf-factor, since repeated evaluations with the same actual parent assignment and response value impose the same equality. The specified intervention value $x$ differs from $a_X$ by construction. If $X\in\mf{S}$, the edges $X\to W_i$ and $X\bedge W_i$ and this disagreement give \Cref{lem: positive witness for assignment conflicts}~(1). If $X\notin\mf{S}$, the c-forests on $\{W_i\}$ and $\{X,W_i\}$ with common root $W_i$ give \Cref{lem: positive hedge witnesses}~(2). In every case the domain extension above gives different probabilities for the original query.

    \textbf{The second condition implies non-identifiability.} 
    We suppose that no MAG of the specified form satisfies condition~1. We choose such a MAG $\mc{M}$ in which condition~2 holds for two counterfactuals in $\mf{W}_\star^{\mc{M}}$ in one bucket. The two counterfactuals have the same possible parents outside the bucket by \Cref{lem: lem 14 in jaber2018}. We use the compatible causal diagram with all the directed and bidirected edges of $\mc{M}$. The bucket has a unique source reaching every vertex, since a shortest path between two sources would contain an unshielded collider.

    We choose a directed path in the bucket from its source to each of the two underlying variables and follow these paths backward. Since condition~1 is absent, every parent in the same bucket receives a supplied intervention value. Hence each path gives a counterfactual of the source in $\mf{W}_\star^{\mc{M}}$. At the assignment given by $\{a_V\}_{V\in\mf{V}}$, the two original counterfactuals use different intervention values for a parent $X$ outside the bucket. If the counterfactuals at the source also use different intervention values for $X$, we apply \Cref{lem: distinct structural evaluations}~(1) and the domain extension above. Otherwise some edge $A\to B$ on one of the two paths joins counterfactuals using different intervention values for $X$. We make $A$ a source while keeping its directed paths to the underlying variables of the queried counterfactuals. By \Cref{lem: lem 7 in jaber2022,lem: lem 10 in jaber2022}, the edge $A\to B$ is invisible in the new MAG, and we add a latent common parent of $A$ and $B$. We let $\mc{G}$ be the resulting causal diagram. It retains $X\to A$ and $X\to B$ because $X$ is outside their bucket. We assign $a_V$ to each additional counterfactual of $V$.

    If two counterfactuals of one variable now use different actual parent assignments, we again use \Cref{lem: distinct structural evaluations}~(1). Otherwise, we fix one actual parent assignment per variable in the event for $\mf{W}_\star^{\mc{G}}$ as above. The edges $A\bedge B$, $X\to A$, $X\to B$ and the disagreement on $X$ give \Cref{lem: positive witness for assignment conflicts}~(2). In both cases, we apply the domain extension above to obtain different probabilities for the original query.

    \textbf{The returned tuple preserves the query probability.} 
    We suppose that neither condition~1 nor condition~2 holds in any such MAG. In partial topological order, we construct $V_{\mf{p}_{\mf{B}}}$ for every $V$ in each selected bucket $\mf{B}$. Every supplied value in $\mf{p}_{\mf{B}}$ comes from a counterfactual already constructed in an earlier bucket. For each $V\in\mf{B}$, PAST retains the intervention assignment $\mf{p}_{\mf{B}}$ outside $\mf{B}$ and uses the response values of the constructed counterfactuals of its possible parents in $\mf{B}$ to complete the assignment in \Cref{eq: past parent assignment}.

    We fix a compatible SCM and $\mf{u}$, and choose a MAG $\mc{M}$ of the stated form retaining the directed edges of $\mc{G}$. We let the structural functions ignore the extra parents in $\mc{M}$. Starting from the queried counterfactuals, we follow the counterfactuals that supply parent values in $\mc{M}$. We show that every $W_{i[\mf{t}_i]}\in\mf{W}_\star^{\mc{M}}$ reached this way lies in a selected bucket.

    Line~1 visits all queried buckets. Suppose we reach $W_{i[\mf{t}_i]}$ in a selected bucket $\mf{B}$. The selected $W_{s[\mf{t}_s]}$ also belongs to $\mf{W}_\star^{\mc{M}}$, since line~1 follows only edges directed in every such MAG. As condition~2 is absent, $\mf{p}_i$ and $\mf{p}_{\mf{B}}$ agree at each outside parent in the sense of line~10. In particular, if $W_{i[\mf{t}_i]}$ receives a supplied value from outside $\mf{B}$, line~1 also visits that parent's bucket. This proves the claim by induction.

    We now compare $W_{i[\mf{t}_i]}$ with the constructed $W_{i[\mf{p}_{\mf{B}}]}$ in topological order of $\mc{M}$. Within $\mf{B}$ every parent value is supplied because condition~1 is absent. Outside $\mf{B}$ both counterfactuals specify the same value or both use supplied values. In the latter case the supplying counterfactuals can differ, but by induction each evaluates to the value of the constructed counterfactual of that parent. Hence the two evaluations agree at $\mf{u}$. 

    After the consistency step, all queried counterfactuals therefore agree with their constructed counterparts. When the query holds, the remaining constructed counterfactuals determine a unique assignment to $\mf{b}$. By \Cref{eq: nested pointwise expansion}, $\indicate\{\mf{Y}_\star(\mf{u})=\mf{y}\} =\sum_{\mf{b}}\indicate\{\mf{T}_\star(\mf{u})=\mf{t}\}$. We integrate to obtain the probability identity in \Cref{thm: completeness of unnesting}.
    
    \textbf{{\cutReduce} decides both conditions.}
    We process the buckets in reverse partial topological order. By induction, \Cref{lem: nested contribution by buckets} shows that {\cutReduce} finds exactly the required pairs. For a possible parent $X\in\Bu(W_i)_{\mc{P}}$, the circle edge joining $X$ and $W_i$ is invisible. When $\mf{p}_i$ specifies an intervention value for $X$, condition~1 at this edge holds in some such MAG exactly when $[W_{i[\mf{t}_i]},\{X\}]\in\textsf{Pa}$, as tested in line~6. For a possible parent $X$ outside $\Bu(W_i)_{\mc{P}}$, the edge has no arrowhead at $X$, so $X$ is a parent of $W_i$ in every such MAG. Hence line~9 detects condition~1 at this edge by checking $\mf{p}_i$ and visibility in $\mc{P}$ whenever $[W_{i[\mf{t}_i]},\varnothing]\in\textsf{Pa}$.

    For line~10, we use that the selected counterfactual of $\mf{B}$ belongs to every such $\mf{W}_\star^{\mc{M}}$. Thus a disagreement with $\mf{p}_{\mf{B}}$ detected in line~10 witnesses condition~2 in a MAG witnessing the pair in $\textsf{Pa}$. Conversely, if line~10 finds no disagreement, the induction above applies directly. Indeed, every $W_{i[\mf{t}_i]}\in\mf{W}_\star^{\mc{M}}$ is recorded with $\mf{P}=\varnothing$, so in each selected bucket it agrees with $\mf{p}_{\mf{B}}$ at every outside parent. Starting from the queried buckets, we therefore reach only selected buckets. Any two counterfactuals reached in one bucket then agree at each outside parent, since both specify the same value or both use supplied values. This excludes condition~2. Hence {\cutReduce} returns {\FAIL} exactly when at least one condition holds. Termination follows from the finite searches bounded in \Cref{prop: complexity of cutReduce}.
\end{proof}

\subsection{Proof of Corollary~\ref{cor: completeness of unnesting}}
\begin{proof}[Proof of \Cref{cor: completeness of unnesting}]
    The proof of \Cref{thm: completeness of unnesting} justifies every constant and every {\FAIL} returned while preparing the CUT expansion, and \Cref{thm: completeness of ctfIDP} applies when normalization removes all nesting. By \Cref{thm: completeness of unnesting}, a {\FAIL} returned by {\cutReduce} implies non-identifiability. It remains to consider the returned tuple.

    \textbf{Identification after \cutReduce.}
    We pass $(\mf{T}_\star,\mf{t},\mf{b})$ to \Cref{alg: ctfIDP} at line~7. The construction gives one counterfactual per variable, and $\mf{T}$ is a union of buckets of $\mc{P}$. If {\Identify} succeeds and both assignment checks hold when we compare the specified values and the remaining indices without assigning values to those indices, \Cref{thm: identification of a counterfactual factor} identifies the \ctf-factor for every assignment to $\mf{b}$. We use the same index wherever a response value is shared across factors and sum their product over $\mf{b}$ to identify the nested query.

    For the converse, we fix a MAG $\mc{M}$ of the form in \Cref{lem: lem 6 in jaber2022}. We consider the query obtained by imposing the queried values on the constructed counterfactuals. The source of a selected bucket reaches the underlying variable of its selected counterfactual along a directed path in the bucket. Along each edge on this path, the constructed counterfactual at the tail supplies an intervention value to the constructed counterfactual at the head. The selected counterfactual was either queried or selected because it supplied an intervention value to a selected counterfactual in a later bucket. Each such edge is directed in every such MAG, and the constructed counterfactual at its tail still supplies that intervention value. Thus the constructed counterfactual of the source of every selected bucket is a counterfactual ancestor of the constructed query.

    We next show that an edge between $X\notin\mf{T}$ and $W\in\mf{T}$ with no arrowhead at $X$ and no tail at $W$ must be visible. Since $X$ lies outside the selected buckets, the intervention value for $X$ at $W$ must be specified. If the edge were invisible, \Cref{lem: bucket visibility and pc paths}~(2) would also make the edge from $X$ to the variable of the selected counterfactual in $\Bu(W)_{\mc{P}}$ invisible. The selected counterfactual uses the same specified intervention value for $X$, so condition~1 would hold, a contradiction. The same reasoning excludes specified intervention values on invisible edges from retained parents outside the bucket of a counterfactual. Assignments across circle edges agree by construction.

    \textbf{Failure of \Identify.} 
    We suppose $\Identify(\mf{T},\mf{V},P(\mf{V}))$ returns {\FAIL}. For the effect $Q[\mf{T}]$, every proper possibly directed path from $\mf{V}\setminus\mf{T}$ to $\mf{T}$ starts with a visible edge, as just shown. With $\mf{X}=\mf{V}\setminus\mf{T}$ and $\mf{Y}=\mf{T}$, the set $\Poss\An(\mf{Y})_{\mc{P}\setminus\mf{X}}$ is $\mf{T}$, so this failure is also an {\IDP} failure for $Q[\mf{T}]$. We apply \Cref{lem: background-idp-failure-structure} to this effect. The MAG in that lemma has the form in \Cref{lem: lem 6 in jaber2022}. Thus the source argument above applies to this MAG. We construct the c-forests $\mc{H}'\subsetneq\mc{H}$ from its three properties as in the proof of \Cref{lem: failures after tool processing}~(2). The vertices of the inner c-forest are sources in their buckets in the MAG used by that construction. The compatible causal diagram retains their directed paths to the variables of queried counterfactuals, so they belong to the set $\mf{S}\subseteq\mf{T}$ of variables whose constructed counterfactuals are counterfactual ancestors of the constructed query in that diagram. The outer c-forest has a vertex outside $\mf{T}$. We let $\mf{S}_\star$ consist of the counterfactuals in $\mf{T}_\star$ whose underlying variables lie in $\mf{S}$. We choose an assignment to $\mf{b}$ and put $\mf{s}=\mf{t}\cap\mf{S}_\star$. We apply \Cref{lem: positive hedge witnesses}~(2) to $Q[\mf{S}_\star](\mf{s})$. Every supplied intervention value for an actual parent comes from a counterfactual ancestor and is therefore fixed by $\mf{s}$. By topological evaluation, this \ctf-factor equals the probability that these counterfactual ancestors take the assigned response values. We then use the domain extension in the proof of \Cref{thm: completeness of unnesting} on the constructed query. The pointwise equivalence holds also on the enlarged domains, so the resulting SCMs disagree on the original query as well.

    \textbf{Failure of an assignment check.}
    We suppose that \Cref{eq: prefix assignment agreement} fails. All constructed counterfactuals in a bucket share one intervention assignment to possible parents outside that bucket, and \Cref{eq: circle input agreement} holds by construction. Thus two counterfactuals with underlying variables $A,B\in\mf{J}_i$ in different buckets disagree in one of two ways. The response value of $A$ disagrees with its intervention value at $B$ (after naming the variables accordingly), or the two intervention values for a common possible parent outside both buckets differ.

    For each retained variable, all supplied intervention values use its single retained response value. Thus a disagreement involves either two distinct specified values or a specified value and a summation index. In the latter case we assign the index a different value, extending the finite domain if needed. We complete the assignment to $\mf{b}$ arbitrarily.

    By \Cref{lem: bucket visibility and pc paths}~(4)--(5), we obtain a collider path from $A$ to $B$ with no visible edge and at most one vertex from each bucket. As in the proof of \Cref{lem: positive witness for assignment conflicts}~(4), we choose every vertex on this path as a source of its bucket in a single MAG. Thus the constructed counterfactuals of these vertices are all counterfactual ancestors of the constructed query. The addition of a latent common parent in that proof preserves both the directed paths to the queried counterfactuals and the parent relations responsible for the disagreement.

    In the resulting causal diagram, we again let $\mf{S}$ contain the variables whose constructed counterfactuals are counterfactual ancestors of the constructed query. The path or subpath used in that proof lies in $\mf{S}$. We restrict the assignment to $\mf{S}_\star$ as above and apply \Cref{lem: positive witness for assignment conflicts}~(1) or~(2) to $Q[\mf{S}_\star](\mf{s})$. We then apply the domain extension to the constructed query. Its equivalence to the original query at every exogenous realization gives different probabilities for the original query as well.

    The CUT expansion and the preparation in \Cref{sec: unnesting and counterfactual identification} terminate for finite queries by the construction and \Cref{prop: zero}. The remaining steps terminate by \Cref{prop: complexity of cutReduce,prop: complexity of ctfIDP}. 
\end{proof}

\end{document}